\pdfoutput=1
\documentclass[letterpaper]{article} 
\usepackage[preprint]{aaai2027}  
\usepackage[hyphens]{url}  
\usepackage{graphicx} 
\usepackage{amsmath}
\usepackage{amssymb} 
\usepackage{natbib}  
\usepackage{caption} 
\usepackage{booktabs}
\usepackage{array} 
\newcommand{\ext}[1]{App.~#1}
\newcommand{\AppProtocol}{A} 
\newcommand{\AppAnchor}{B}   
\newcommand{\AppData}{C}     
\newcommand{\AppModel}{D}    
\newcommand{\AppResults}{F}  
\newcommand{\AppEthics}{G}   
\newcommand{\AppRepro}{H}    

\title{A Bayesian-Neural Small Area Estimation Framework for Food Crisis Forecasting with High-Frequency Household Surveys}
\author{
    William Ogallo\textsuperscript{\rm 1}\corresponding,
    Kevin Mo\textsuperscript{\rm 2},
    Duccio Piovani\textsuperscript{\rm 3},
    John Wamburu\textsuperscript{\rm 1},
    Anthony Gyan\textsuperscript{\rm 1},
    Henok Kebede\textsuperscript{\rm 1},
    Rouslan Solomakhin\textsuperscript{\rm 1},
    Aaron Bell\textsuperscript{\rm 1},
    Grey Nearing\textsuperscript{\rm 1},
    Phil Nelson\textsuperscript{\rm 1},
    Milind Tambe\textsuperscript{\rm 1},
    Aisha~Walcott-Bryant\textsuperscript{\rm 1}
}
\affiliations{
    \textsuperscript{\rm 1}Google Research\\
    \textsuperscript{\rm 2}Google DeepMind\\
    \textsuperscript{\rm 3}World Food Programme\\
    williamogallo@google.com
}

\begin{document}

\maketitle

\begin{abstract}
High-frequency household phone surveys promise timely early warning of food crises, but at the district (Admin-2) level they are sparse and unrepresentative. With the World Food Programme (WFP), we forecast Admin-2 crisis prevalence three months ahead with a Beta-Binomial likelihood and flag deteriorations whose projected change exceeds an operational threshold. We propose BYM-N, a Bayesian-neural model combining BYM2 spatial priors, a domain-informed neural encoder, a small-area anchor that borrows surveyed neighbors' current crisis levels, and a crisis-weighted under-prediction penalty. Across 957 Admin-2 locations in Cameroon, Nigeria, and Yemen, BYM-N achieves the highest median-trigger F1 (43.3\%) and a lower missed population than any non-BYM comparator. Relative to a historical baseline, it misses about 9.3M fewer food-insecure people per average holdout month (95\% CI 8.3--10.5M, a retrospective proxy rather than people reached), at the cost of more alerts and over-prediction. BayesNF matches it on average precision. BYM-N's accuracy holds for districts withheld from model fitting, and sharing neighbors' current levels, unlike static spatial effects, improves risk ranking. BYM-N is being developed for prospective integration into WFP's early warning systems.
\end{abstract}

\section{Introduction}
\label{sec:introduction}
Acute food insecurity remains one of the most pressing humanitarian challenges of our time, with over 295 million people across 53 countries affected in 2024, the sixth consecutive annual increase \cite{fsin_gnafc_grfc_2025}. As climate shocks, conflict, and economic instability compound across fragile states, the gap between needs and response capacity keeps widening. Yet only 3.6\% of AI projects for the Sustainable Development Goals address the ``Zero Hunger'' goal \cite{jure2026feeding}. In response, we partner with the World Food Programme (WFP), a humanitarian organization active in over 100 countries, to develop AI-driven early warning tools that operate subnationally and scale globally.

Governments and humanitarian agencies increasingly monitor conditions via high-frequency phone surveys \cite{machefer2025monthly, brubaker2021representativeness}. Because frequent large surveys are costly \cite{headey2024food}, high-frequency phone collection trades representativeness \cite{brubaker2021representativeness} and, for long modules, accuracy \cite{abate2023measuring} for timeliness. Finer-resolution data are thus often limited to selected locations or collected less often \cite{lentz2026inside, machefer2025monthly}.

We aim to develop models that reliably forecast food insecurity outcomes at the granularity at which operational aid allocation decisions are most practical and impactful. This is typically the Admin-2 level, a country's second-level administrative unit (e.g., districts). An Admin-2 level forecast issued even one month before crisis onset enables organizations to preposition food stocks and initiate cash-based transfers. Every dollar invested in anticipatory action can yield up to seven dollars in avoided losses and added benefits \cite{unocha_saving_lives_2025}. However, three aspects of this problem remain largely unsolved: (i) denoising sparse, irregularly sampled survey data, (ii) producing calibrated predictive distributions that quantify aleatoric and epistemic uncertainty and capture nonlinear covariate effects, and (iii) translating probabilistic forecasts into operational decisions.

We introduce BYM-N, a hybrid Bayesian-neural framework for small-area food security forecasting that targets these challenges. Our contributions are threefold:
\begin{itemize}
    \item \textbf{Primary Methodological Contribution:} A unified architecture couples BYM2 conditional autoregressive priors \cite{riebler2016intuitive} over Admin-2 adjacency graphs with a Bayesian neural network encoder structured as a directed acyclic graph (DAG). A small-area anchor with linear level features shrinks each Admin-2's recent level toward its neighbors' current levels. These parts are established; our contribution is integrating them for sparse Admin-2 surveys and showing neighbors help via current levels, not static regularized spatial effects.
    \item \textbf{Secondary Operational Contribution:} To translate probabilistic forecasts into actionable early warning, we train BYM-N with a crisis-weighted generalized Bayesian objective that penalizes population-weighted under-prediction near the crisis threshold. We evaluate it by the decisions it supports, using exceedance probabilities for any operational threshold and the food-insecure population missed relative to a historical baseline.
    \item \textbf{Empirical Validation:} We retrospectively evaluate BYM-N on 957 districts in Cameroon, Nigeria, and Yemen. It achieves the highest median-trigger F1 and, among comparators, the lowest missed population. Relative to a historical baseline, it misses about 9.3M fewer people per average holdout month (95\% CI 8.3--10.5M, a retrospective proxy rather than people reached). Its accuracy holds for districts withheld from fitting, and we report its recall, over-prediction, and calibration trade-offs.
\end{itemize}

\section{Related Work}
\label{sec:related_work}

\paragraph{Machine Learning Methods.}
In practice, acute food insecurity is monitored through institutional frameworks \cite{ipc_overview_classification, ipc_cadre_harmonise, fewsnet_home, WFP_mVAM_2016}. Machine learning approaches have been applied to forecast outcomes derived from these baselines \cite{balashankar2023predicting, westerveld2021forecasting, machefer2025potential}, while a growing body of work targets high-frequency household indicators from phone or sentinel-site surveys \cite{gholami2022food, martini2022machine, foini2023forecastability_published, herteux2024forecasting}. However, institutional assessments offer Admin-2 granularity but are infrequent, whereas high-frequency phone surveys are timely but, in most countries, have limited Admin-2 representativeness. Studies of these surveys therefore aggregate them to Admin-1 or Admin-0 levels, where samples are adequate.

\paragraph{Bayesian Small Area Estimation.}
Forecasting acute food insecurity at the Admin-2 level with high-frequency household surveys is a classic Small Area Estimation (SAE) problem \cite{rao2015small}. Model-based SAE stabilizes small-area estimates by ``borrowing strength'' from related areas \cite{datta2009model}, and food security researchers have begun to adopt it. For example, \citet{ishida2025real} developed a Bayesian joint multilevel regression and post-stratification framework that fuses biased phone surveys with representative face-to-face surveys. In malaria surveillance, \citet{posada2025time} modeled area-specific Gaussian process trends with well-calibrated predictive uncertainty. These models motivate our approach but omit complex covariate effects and deterioration-detection evaluation.

\paragraph{Deep Learning \& Foundation Models.}
Bayesian Neural Fields (BayesNF) \cite{saad2024scalable} combine deep neural networks over space--time coordinates with hierarchical Bayesian inference for continuous spatiotemporal prediction. Foundation models like TimesFM \cite{das2023decoder} and Chronos \cite{ansari2024chronos} enable zero-shot temporal forecasting by transferring knowledge from large-scale pre-training. Yet the value of these and other deep time-series and spatiotemporal models \cite{das2023long, liu2023itransformer, shao2022spatial} for food crises remains untested.

\paragraph{Decision-Focused Learning (DFL).}
DFL \cite{elmachtoub2022smart, shah2022decision, wilder2019melding, mandi2024dfl} offers a complementary paradigm by training models to minimize downstream decision regret rather than prediction error. BYM-N shares DFL's operational goals via an asymmetric under-prediction penalty in a generalized Bayesian posterior \cite{bissiri2016general}; unlike strictly proper threshold-weighted rules \cite{gneiting2011comparing}, it trades probability calibration for recall.

\paragraph{Positioning of Our Contribution.}
Prior phone-survey forecasting studies are mostly retrospective, lack a deployment pathway, and fit separate models per country or unit. BYM-N, co-developed with WFP for prospective early warning, fits one model across over 950 Admin-2 locations in three countries, combines Bayesian spatial priors with neural encoders, and is evaluated on deterioration detection.

\section{Problem Setting}
\label{sec:problem_setting}

\subsection{Food Crisis Definition}
\label{subsec:food_crisis_def}
We model $y_{dt}$, the monthly food-crisis prevalence in Admin-2 $d$ at month $t$. At the household level, we define a binary crisis indicator $y_h$ using two standardized measures of acute food insecurity, the Food Consumption Score (FCS) and the Reduced Coping Strategies Index (rCSI). FCS measures dietary diversity and consumption frequency, where lower values mean poorer food access~\cite{wiesmann2009validation}. rCSI measures behavioral responses to food shortages, where higher values mean greater food stress~\cite{maxwell_caldwell_2008}. We define an operational proxy $y_h = 1$ if $\text{FCS} \leq 42$ (WFP's 28/42 cut-off, \citealt{wfp_cari}) and $\text{rCSI} \geq 19$ (IPC Phase~3+, \citealt{ipc_global_partners_2021}), and $y_h = 0$ otherwise (distinct from full CARI or IPC classification). Responses are aggregated into unweighted counts $(k_{dt},\, n_{dt})$, where $n_{dt}$ is the number of surveyed households and $k_{dt} = \sum_{h} y_h$ is the number in crisis. We model $k_{dt}$ directly with a Beta-Binomial likelihood, which accounts for extra-binomial variation from small samples, rather than treating the empirical prevalence $\hat{y}_{dt} = k_{dt}/n_{dt}$ as a continuous outcome. Phone surveys miss households without phones, and respondents are not representative \cite{brubaker2021representativeness}. Our target is therefore prevalence \emph{as measured by} WFP's phone surveys, a proxy biased by phone coverage and survey mode \cite{ishida2025real}. We forecast it because WFP uses it, and bias correction is complementary.

\subsection{Forecasting Task}
We forecast the distribution of Admin-2 crisis prevalence about $T$ months ahead. At forecast time $t$, the model receives a covariate vector $\mathbf{Z}_{d,t}$ of climate, conflict, and economic indicators observed up to time $t$ and the Admin-2 adjacency graph $\mathbf{W}$. We adopt a direct $T$-step approach with horizon $T{=}3$ survey rounds. Rounds are irregular, and three rounds span exactly three months for 88\% of test rows. We model $p(k_{d,t+T} \mid n_{d,t+T}, \mathbf{Z}_{d,t}, \mathbf{W}, \mathcal{D}_{\mathrm{train}})$, with crisis count $k_{d,t+T}$, sample size $n_{d,t+T}$ (training/evaluation only; deployment targets latent $\mu_{d,t+T}$), and training data $\mathcal{D}_{\mathrm{train}}$.

\section{The BYM-N Algorithm}
\label{sec:bymn_algorithm}

\subsection{Hierarchical Partial Pooling}
\label{subsec:hierarchical}
The fundamental challenge for Admin-2 level food crisis forecasting is that survey sample sizes are extremely small. In the dataset we analyzed, the median Admin-2--month survey size is only $\tilde{n} = 10$ households (IQR 4--24), making the empirical prevalence $\hat{y}_{dt} = k_{dt}/n_{dt}$ a noisy estimator of the true underlying crisis rate. Partial pooling, the foundation of Bayesian hierarchical models \cite{mcelreath2018statistical}, addresses this by allowing each Admin-2's estimate to borrow strength from others while retaining its own signal. We model the crisis count $Y_{dt}$ in Admin-2 $d$ at month $t$ as:
\begin{equation}
\label{eq:baseline}
\begin{aligned}
Y_{dt} &\sim \operatorname{BetaBinomial}\bigl(N_{dt},\, \mu_{dt}\kappa_d,\,
  (1{-}\mu_{dt})\kappa_d\bigr) \\
\operatorname{logit}(\mu_{dt}) &= \alpha_0 + \alpha_{c(d)}
  + \sigma_p\,\alpha_{p(d)}
\end{aligned}
\end{equation}
where $N_{dt}$ is the number of surveyed households and $\kappa_d$ is a district-specific concentration parameter (hierarchical log-normal prior) governing overdispersion.

The linear predictor has a global intercept $\alpha_0$ centered on the logit of the pooled training crisis rate, zero-sum-constrained country effects $\alpha_{c(d)}$, and non-centered province effects $\sigma_p \alpha_{p(d)}$. The scales for country ($\sigma_{\alpha_c}$), province ($\sigma_p$), and spatial effects ($\tau_c$, Sec.~\ref{subsec:spatial}) receive Penalized Complexity (PC) priors \cite{simpson2017penalising} with $P(\sigma > 1) = 0.05$, which favor simpler models unless the data support heterogeneity.

\subsection{The BYM2 Spatial Prior}
\label{subsec:spatial}
Administrative hierarchies borrow strength \emph{vertically} (Admin-2 $\to$ province $\to$ country) but ignore \emph{horizontal} geographic proximity. In practice, food crises rarely respect administrative boundaries, because droughts, conflict, and price shocks spill over to neighboring areas. This motivates an explicit spatial prior that encodes the Admin-2 adjacency graph $\mathbf{W}$, the first-order contiguity within each country. We augment the linear predictor with a spatial random effect $s_d$ that follows the BYM2 prior \cite{riebler2016intuitive}, a reparameterization of the classical Besag--York--Molli\'{e} disease-mapping model \cite{besag1991bayesian}. BYM2 decomposes $s_d$ into two components:
\begin{equation}
\label{eq:bym2}
s_d = \tau_{c(d)} \Bigl(
  \sqrt{\lambda_{c(d)}}\,\tilde{\phi}_d
  + \sqrt{1 - \lambda_{c(d)}}\,\theta_d
\Bigr)
\end{equation}
The first component, $\tilde{\phi}_d$, is a scaled Intrinsic Conditional Autoregressive (ICAR) random effect drawn from $\phi_d \sim \operatorname{ICAR}(\mathbf{W})$ and scaled to roughly unit variance under a proper soft-ICAR prior. It shrinks adjacent Admin-2 effects toward each other, so that data-sparse areas borrow from neighbors. The second component, $\theta_d \sim \operatorname{Normal}(0, 1)$, captures heterogeneity not explained by proximity. The mixing parameter $\lambda_c \in (0, 1)$ (prior near 0.5) balances the two, and $\tau_c$ is each country's spatial standard deviation.

\subsection{Temporal Dynamics}
\label{subsec:temporal}
Food insecurity is persistent, seasonal, and sensitive to price and rainfall shocks \cite{lentz2019data}. Instead of a latent random walk, we model time three ways.

First, we include target prevalence lags $p_{d,t}, p_{d,t{-}1}, \ldots, p_{d,t{-}5}$ (the last six survey rounds) in $\mathbf{Z}_{d,t}$. These lags enter only through the encoder (Sec.~\ref{subsec:dag_bnn}).

Second, a small-area anchor $a_{d,t}$ enters on the logit scale:
\begin{equation}
\label{eq:anchor}
a_{d,t} = \frac{m_{d,t}\,\bar{p}_{d,t} + k_{\mathrm{sae}}\,\bar{p}^{\mathcal{N}}_{d,t}}{m_{d,t} + k_{\mathrm{sae}}}
\end{equation}
Here $\bar{p}_{d,t}$ is the Admin-2's recent crisis share (an exponentially weighted moving average [EWMA] with a half-life of two rounds) based on $m_{d,t}$ discounted households. $\bar{p}^{\mathcal{N}}_{d,t}$ is its neighbors' household-weighted share (the province's if no neighbor has data), and $k_{\mathrm{sae}}{\approx}$56 households, fitted on training rows, sets how much weight the neighbors get. The anchor is recomputed at every origin, test origins included, from data up to that origin. It lets a well-surveyed Admin-2 keep its own level and a sparsely surveyed one borrow its neighbors'. Unlike static $s_d$, it shares \emph{current} levels. The level features $\mathbf{L}_{d,t}$ are the own level and the deviations of the neighbor, province, and small-area levels from it (logit scale). They enter the encoder and linear skip terms.

Third, first-order harmonic terms of the origin month ($\cos\frac{2\pi t}{12}$ and $\sin\frac{2\pi t}{12}$, with global coefficients) capture annual seasonal cycles driven by regional agricultural calendars.

\subsection{Nonlinear Covariate Encoding}
\label{subsec:dag_bnn}
Food crises are also driven by exogenous climate shocks, conflict, and economic stress factors that interact in complex, nonlinear ways. For example, a drought matters little where markets function but can be devastating where conflict disrupts market access. Linear terms cannot capture such interactions. We therefore add a DAG-structured Bayesian Neural Network (BNN) encoder $f_{\mathrm{DAG}}(\mathbf{Z}_{d,t})$ to the linear predictor.

Rather than passing all covariates through one fully connected network, the encoder splits them into three thematic sub-networks that follow domain-informed pathways among crisis drivers. This structure is a modular design prior, not a causal model, and we claim no causal effects. \textbf{NN1 (Climate $\to$ embedding $\mathbf{C}$)} maps climate features and their lags to a 2-dimensional embedding. \textbf{NN2 (Climate + Economics $\to$ embedding $\mathbf{E}$)} maps $\mathbf{C}$ and economic features to a 2-dimensional embedding, encoding how climate shocks propagate through markets. \textbf{NN3 (All $\to$ scalar $f_{\mathrm{DAG}}$)} combines $\mathbf{C}$, $\mathbf{E}$, conflict indicators (log-fatalities, internally displaced persons [IDP] share), log population, four cross-domain interactions, the level features $\mathbf{L}_{d,t}$, and target prevalence lags to produce a scalar. Because inputs precede the outcome, feedback (e.g., food crisis $\to$ conflict) acts only forward in time, keeping the time-indexed graph acyclic.

Each sub-network has one ReLU hidden layer (width 64) and non-centered weights with a log-normal per-network scale to avoid Neal's funnel \cite{betancourt2015hamiltonian}. $f_{\mathrm{DAG}}$ enters additively with zero prior mean ($E[f_{\mathrm{DAG}}] = 0$), though its log-normal scale does not shrink unused sub-networks strictly to zero (\ext{\AppModel}).

\subsection{Full Model and Inference}
\label{subsec:full_model}
BYM-N combines all components (origin-indexed $t$; $Y_{dt},N_{dt}$ are counts three rounds ahead; inputs known at $t$; skip $\mathbf{L}_{d,t}$ standardized; $\operatorname{logit}\,a_{d,t}\in[-6,2]$):
\begin{equation}
\label{eq:bmm}
\begin{aligned}
Y_{dt} &\sim \operatorname{BetaBinomial}\bigl(N_{dt}, \mu_{dt}\kappa_{dt}, (1{-}\mu_{dt})\kappa_{dt}\bigr) \\
\operatorname{logit}(\mu_{dt}) &= \alpha_0 + \alpha_{c(d)} + \sigma_p\,\alpha_{p(d)} + g_{dt}\, s_d \\
  &\quad + \beta_{\cos}\cos\!\tfrac{2\pi t}{12} + \beta_{\sin}\sin\!\tfrac{2\pi t}{12} \\
  &\quad + f_{\mathrm{DAG}}(\mathbf{Z}_{d,t}, \mathbf{L}_{d,t}) + \boldsymbol{\beta}^{\top}\mathbf{L}_{d,t} \\
  &\quad + \operatorname{logit}(a_{d,t})
\end{aligned}
\end{equation}

\paragraph{Crisis-sensitive components.}
Because a missed crisis is costlier than a false alarm, BYM-N includes three components acting near a crisis threshold $c^{*}{=}0.20$ (at least 20\% of households in crisis). It resembles the 20\% rule of the Integrated Food Security Phase Classification (IPC) for Phase~3+ areas \cite{ipc_global_partners_2021}. First, threshold-weighted Bayesian inference (twBI) penalizes the Beta-Binomial log-likelihood, as in generalized Bayesian updating \cite{bissiri2016general}:
\begin{equation}
\label{eq:twbi}
\begin{aligned}
\ell_{\mathrm{tw}} = \sum_{(d,t)\in\mathcal{D}_{\mathrm{train}}} \Bigl[&\log p\bigl(Y_{dt} \mid \mu_{dt}, \kappa_{dt}\bigr) \\
 &- \lambda_{\mathrm{tw}}\, \omega_{dt}\, \psi\bigl(\hat{y}_{dt} - \mu_{dt}\bigr)\, \gamma\bigl(\hat{y}_{dt}\bigr)\Bigr],
\end{aligned}
\end{equation}
where $\psi(x)=\log(1{+}e^{20x})/20$ smoothly approximates $\max(x,0)$ (acting mainly on under-prediction), $\gamma(\hat{y})=\operatorname{sigmoid}(50(\hat{y}-c^{*}+0.05))$ activates within 5pp of $c^{*}$ or above, $\omega_{dt}$ is the district's population over the training mean, and $\lambda_{\mathrm{tw}}{=}5$ ($\lambda_{\mathrm{tw}}{=}0$ is the standard posterior). Second, $\kappa_{dt}$ is modulated near $c^{*}$ (rising there in the fitted model). Third, $g_{dt}\le 1$ damps $s_d$ near $c^{*}$. A threshold-independent two-hop ICAR penalty is also included, but its unnormalized weight shrinks near zero (\ext{\AppModel}). After the recency anchor, twBI drives most missed-population (MP) reduction (Sec.~\ref{subsec:drivers}).

We fit BYM-N in NumPyro \cite{phan2019composable, bingham2019pyro} via Stochastic Variational Inference (SVI) with an AutoLowRankMultivariateNormal guide capturing spatial--encoder correlations (Adam, $\text{lr}{=}0.001$, 10{,}000 steps, 4 ELBO particles, full batch; 34--61 min on 16 vCPUs). We summarize 4{,}000 $\mu$ draws into 19 quantiles ($q_{0.05}$--$q_{0.95}$; median as point forecast); exceedance probabilities interpolate 19 observation-scale quantiles (Sec.~\ref{subsec:metrics}), and PIT uses Beta-Binomial draws.

\section{Experiments}
\label{sec:experiments}

\begin{table*}[t]
\centering
\caption{Global results at $\theta{=}15$pp ($N{=}5{,}278$, 957 districts, 935 events). $\pm$: 95\% country-stratified district-block bootstrap CI half-width (shared resamples). Alerts\%: median-trigger alert rate. Missed (MP) and over-predicted (EP) population use the median; MPSS is relative to Historical. Best in \textbf{bold}.}
\label{tab:results}
\footnotesize
\begin{tabular}{lcccccc}
\toprule
 & \multicolumn{3}{c}{\textbf{Detection}} & \multicolumn{3}{c}{\textbf{Population per 100k}} \\
\cmidrule(lr){2-4}\cmidrule(lr){5-7}
\textbf{Model} & \textbf{F1\% $\uparrow$} & \textbf{Alerts\%} & \textbf{AP $\uparrow$} & \textbf{MP $\downarrow$} & \textbf{EP $\downarrow$} & \textbf{MPSS $\uparrow$} \\
\midrule
BYM-N (proposed) & \textbf{43.3}{\scriptsize$\,\pm\,$2.7} & 23.3 & 0.399{\scriptsize$\,\pm\,$0.034} & 4{,}630{\scriptsize$\,\pm\,$566} & 11{,}365 & 0.440 \\
\quad BYM-0 (no covariates) & 41.9{\scriptsize$\,\pm\,$2.8} & 22.8 & 0.399{\scriptsize$\,\pm\,$0.033} & \textbf{4{,}428}{\scriptsize$\,\pm\,$528} & 12{,}009 & \textbf{0.464} \\
\quad BYM-L (linear covariates) & 39.5{\scriptsize$\,\pm\,$3.1} & 15.0 & 0.399{\scriptsize$\,\pm\,$0.032} & 5{,}977{\scriptsize$\,\pm\,$659} & 7{,}997 & 0.277 \\
\midrule
BayesNF & 39.1{\scriptsize$\,\pm\,$3.1} & 14.8 & \textbf{0.409}{\scriptsize$\,\pm\,$0.035} & 6{,}675{\scriptsize$\,\pm\,$688} & 6{,}596 & 0.193 \\
TimesFM & 33.6{\scriptsize$\,\pm\,$3.1} & 12.5 & 0.339{\scriptsize$\,\pm\,$0.031} & 6{,}996{\scriptsize$\,\pm\,$686} & 6{,}480 & 0.154 \\
LightGBM & 25.9{\scriptsize$\,\pm\,$3.4} & 7.3 & 0.377{\scriptsize$\,\pm\,$0.032} & 7{,}858{\scriptsize$\,\pm\,$735} & \textbf{4{,}877} & 0.050 \\
EWMA-S (own-EWMA recency) & 41.0{\scriptsize$\,\pm\,$2.8} & 19.2 & 0.371{\scriptsize$\,\pm\,$0.032} & 5{,}768{\scriptsize$\,\pm\,$641} & 8{,}510 & 0.302 \\
Historical & 31.4{\scriptsize$\,\pm\,$3.2} & 12.8 & 0.330{\scriptsize$\,\pm\,$0.031} & 8{,}268{\scriptsize$\,\pm\,$843} & 5{,}284 & 0 \\
\bottomrule
\end{tabular}
\end{table*}

\subsection{Experimental Setup}
\label{subsec:setup}

\paragraph{Dataset.}
WFP's monthly phone surveys (CATI) record FCS and rCSI. Each wave is a stratified random phone sample, drawn by random digit dialing or from subscriber lists, with a rotating panel. Waves are designed for Admin-1 (about 100--300 households per region-month) or national estimates, so Admin-2 samples are small and shift between waves. Respondents give informed consent before each interview, and we received anonymized household records under a data-sharing agreement. We analyze 609{,}510 surveys conducted across Cameroon, Nigeria, and Yemen between July~2022 and February~2026. Responses are aggregated to the \emph{Admin-2--month} level, the unit at which WFP triggers anticipatory action. The resulting panel covers 967 Admin-2 locations (Cameroon 58, Nigeria 577, Yemen 332) and 35{,}269 forecast origins (of 38{,}170 district-months). Surveys cover priority areas (e.g., 577 of Nigeria's 774 districts), so results describe monitored districts. Each Admin-2--month also carries covariates in four groups. Conflict exposure combines fatalities from the Armed Conflict Location \& Event Data project \citep[ACLED;][]{raleigh2010acled} with the share of surveyed households reporting displacement (IDP share). Climate is captured by 3-month standardized precipitation anomalies (SPI-3) computed from CHIRPS rainfall \cite{funk2015chirps} and by the MODIS Vegetation Condition Index (VCI). Food markets are captured by the World Bank Real-Time Food Prices index and its inflation \cite{andree2021estimating}, and population comes from WorldPop \cite{tatem2017worldpop}. Time-varying covariates also enter with their values at the previous two survey rounds. Before imputation (last value, then province-month mean), climate covariates are observed in 96.4\% and prices in 99.6\% of the 38{,}170 district-months. Months without ACLED events count as zero fatalities. Nigeria's IDP share is zero because the survey field our pipeline used for displacement is blank there (\ext{\AppData}).

\paragraph{Train/Test Split.}
For each Admin-2, we hold out the forecast origins in the last six calendar months with an observed target. Their outcomes typically fall in July--December 2025 in Nigeria, whose surveys end in December 2025, and in September 2025--February 2026 in Cameroon and Yemen. All preceding origins from July 2022 form the training set. This yields 29{,}757 training and 5{,}512 holdout observations. Change-based metrics need a baseline $y_{d,t-3}$, normally the origin-month share (93\% of evaluated rows; \ext{\AppModel}). The 5{,}278 test rows that have one form the evaluation cohort, the same for all models. It spans 957 districts (Cameroon 310 rows, Nigeria 3{,}027, Yemen 1{,}941) and contains 935 deterioration events at the 15-percentage-point threshold of Sec.~\ref{subsec:metrics}. We apply no prevalence filter. Keeping only baseline prevalence in [0.05, 0.95] (3{,}510 rows), BYM-N still leads F1 (30.4\%, \ext{\AppResults}).

\paragraph{Models Evaluated.}
We compare BYM-N with two ablations, three comparators, and two baselines (Table~\ref{tab:results}). \textbf{BYM-N} is the full model of Sec.~\ref{sec:bymn_algorithm}. Both ablations keep its intercepts, BYM2 effect, small-area anchor, harmonics, and crisis-sensitive components. \textbf{BYM-0} drops the encoder, covariates, lags, and level features, and \textbf{BYM-L} replaces the encoder with linear terms on the same inputs. The comparators are one strong, applicable model per family (deep spatiotemporal, foundation model, gradient boosting), and all receive the covariates and level features $\mathbf{L}_{d,t}$. \textbf{BayesNF} \cite{saad2024scalable} is a Bayesian neural field over location, time, and covariates, fitted by ensemble variational inference with a Normal likelihood. \textbf{TimesFM} \cite{das2023decoder} is a pretrained time-series foundation model used zero-shot. It forecasts each test row from that row's origin, using the Admin-2's logit-scale survey history up to that origin plus a linear covariate term fitted on training rows. \textbf{LightGBM} \cite{ke2017lightgbm} fits one gradient-boosted tree ensemble per quantile, without explicit spatiotemporal structure. \textbf{EWMA-S}, the recency baseline, is a Beta-Binomial model whose only inputs are the Admin-2's origin-updated EWMA (half-life six rounds), country intercepts, and harmonics. \textbf{Historical}, the operational reference, forecasts each Admin-2's median monthly training share, with bootstrap quantiles.

\paragraph{Model Selection.}
Our reference model, \emph{frozen-anchor BYM-N}, has no level features, and its anchor is the Admin-2's own EWMA (half-life six rounds), frozen at the end of training. Before looking at the test window, we compared ten BYM-N variants that differ in anchor type, half-life, level features, and crisis weight. We scored them on three \emph{earlier windows}, in which each Admin-2's six-month test window is shifted back by 6, 12, or 18 months and every model is refit on earlier data. We kept variants not significantly worse (two-sided 95\% CI) than frozen-anchor BYM-N in alert F1, precision--recall area, or missed population (Sec.~\ref{subsec:metrics}, \ext{\AppProtocol}), and picked the highest step-wise average precision (\ext{\AppAnchor}).

\subsection{Evaluation Metrics}
\label{subsec:metrics}
Deterioration events are rare, so regression error (MAE) does not measure event detection, and AUROC can be overly optimistic under class imbalance \cite{davis2006relationship, saito2015precision}. Following binary crisis-prediction studies \cite{andree2020predicting}, we evaluate threshold-based deterioration detection. Here $t$ indexes the target month, $y_{dt}=k_{dt}/n_{dt}$, and for threshold $\theta \in [0, 1]$ (reported in percentage points, pp), an event is
\begin{equation}
E_{dt}(\theta) = \mathbf{1}(y_{dt} - y_{d,t-3} > \theta)
\end{equation}

\paragraph{Operational F1-Score (F1\%).}
Crisis forecasts often target binary thresholds such as IPC Phase~3+~\cite{andree2020predicting}, so we convert each forecast into a binary alert. We raise an alert, $\hat{E}_{dt}(\theta) = \mathbf{1}(q_{0.50,dt} - y_{d,t-3} > \theta)$, when the posterior median forecast $q_{0.50,dt}$ exceeds the baseline $y_{d,t-3}$ by more than $\theta$. We compare alerts with events $E_{dt}(\theta)$ and report F1, the harmonic mean of precision (true-event share of alerts) and recall (alerted share of events). F1 rewards catching deteriorations while penalizing false alarms.

\paragraph{Step-Wise Average Precision (AP).} We also evaluate how well models rank deterioration risk. We score the exceedance probability $P_{dt}(\theta) = P(y_{dt} - y_{d,t-3} > \theta \mid n_{dt},\, \mathcal{D}_{1:t-3})$ of the observed share with step-wise average precision (AP). Every model interpolates the predictive CDF from 19 observed-share quantiles and clips it to $[0.05, 0.95]$: Beta-Binomial predictive quantiles for BYM and EWMA-S, network-mean draws with Binomial noise for BayesNF, and native quantiles for TimesFM, LightGBM, and Historical. Step-wise AP avoids the tie inflation of trapezoidal PR-AUC (precision--recall area from latent quantiles, Sec.~\ref{subsec:data}).

\paragraph{Missed Population per 100k (MP/100k).}
With $\text{pop}_d$ the Admin-2's mean population over its holdout months, population-weighted under-prediction is
\begin{equation}
\text{MP}_{100k} = \frac{\sum_{d,t} \max(y_{dt} - q_{0.50,dt},\, 0) \cdot \text{pop}_d}{\sum_{d,t} \text{pop}_d} \times 100{,}000
\label{eq:mp}
\end{equation}
Because MP counts only under-prediction, Table~\ref{tab:results} also reports the over-predicted population (EP), which uses $\max(q_{0.50,dt}-y_{dt},0)$ in Eq.~(\ref{eq:mp}). The Missed Population Skill Score, $\text{MPSS} = {1 - \text{MP}_{\text{model}}/\text{MP}_{\text{Historical}}}$, is 0 for no gain over Historical and, like MP, should be read with EP.

\section{Results}
\label{subsec:results_analysis}

\subsection{Detection Performance}
\label{subsec:data}
\begin{figure*}[t]
    \centering
    \begin{minipage}[t]{\columnwidth}
        \centering
        \includegraphics[width=\linewidth]{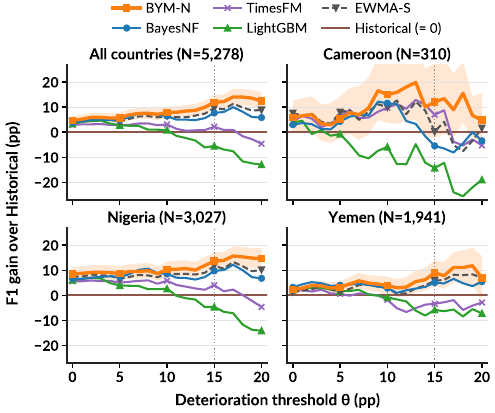}
        \caption{F1 gain over Historical (pp) by threshold $\theta$. Shading is BYM-N's 95\% CI. The dotted line marks $\theta{=}15$pp.}
        \label{fig:f1grid}
    \end{minipage}\hfill
    \begin{minipage}[t]{\columnwidth}
        \centering
        \includegraphics[width=\linewidth]{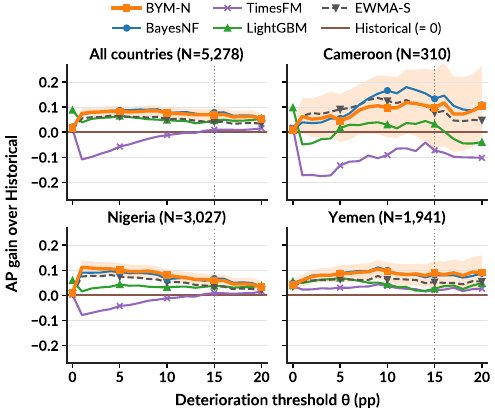}
        \caption{AP gain over Historical by threshold $\theta$. Shading is BYM-N's 95\% CI. The dotted line marks $\theta{=}15$pp.}
        \label{fig:apgrid}
    \end{minipage}
\end{figure*}

\paragraph{Operational F1-scores.} BYM-N has the highest global median-trigger F1 at $\theta{=}15$pp, 11.9pp above Historical (Table~\ref{tab:results}). Across 0--20pp, it has a higher F1 than the three comparators and Historical at 19 of 21 thresholds, significantly in 77 of 84 one-sided paired tests (Figure~\ref{fig:f1grid}). This gain partly reflects alert volume. When each model flags its top 23.3\% of rows by exceedance probability, BayesNF (45.3\%), LightGBM (44.0\%), and BYM-L (44.0\%) edge BYM-N (43.2\%). By country (Figure~\ref{fig:f1grid}), BYM-N leads F1 at 15pp among comparators in all three countries. Its largest lead is in Cameroon (47.1\% vs.\ 42.1\%, TimesFM), resting on 41 events (not significant).

\paragraph{Step-wise exceedance AP.} Across thresholds, BYM-N's global step-wise AP gain over Historical is $+0.02$ to $+0.09$ (Figure~\ref{fig:apgrid}). At $\theta{=}15$pp, BYM-N and BayesNF tie within noise ($-0.010$ [$-$0.025, 0.005]), and by country they differ by at most 0.036 (BayesNF ahead in Cameroon and Nigeria, BYM-N in Yemen). BayesNF also leads on the earlier windows (0.525 vs.\ 0.497), and a BayesNF variant with half-life-2 level features, worse in validation, has the highest test AP (0.427). If the predictive noise uses the origin's sample size instead of the realized $n_{d,t+3}$, AP drops for models scored with (Beta-)Binomial noise (BYM-N 0.362, BayesNF 0.373), and LightGBM (0.377) ranks first. Trapezoidal PR-AUC from latent quantiles still favors BYM-N (0.452 vs.\ 0.436 for BayesNF) but credits tied scores with optimistic area (64\% of BYM-N's rows tie at its minimum).

\subsection{What Drives the Gains?}
\label{subsec:drivers}
\textbf{Ablations.} EWMA-S alone raises F1 over Historical by 9.6pp. BYM-N adds 2.3pp [0.4, 4.3] and cuts MP by 1{,}138/100k while raising EP. Compared with frozen-anchor BYM-N, the origin-updated small-area anchor (half-life 2) with level features raises AP by 0.028 [0.015, 0.043] and cuts EP by 864 [265, 1{,}356]/100k, with F1 up 1.3pp (not significant) and MP unchanged. Static BYM2 effects add little over independent (IID) district effects (F1 $+0.1$pp, AP $+0.004$). Under the frozen anchor, this holds even for held-out districts, whose effects come only from neighbors. BYM-N beats BYM-0 on F1 ($+1.4$pp [0.1, 2.8]), mainly through the linear skip $\boldsymbol{\beta}^{\top}\mathbf{L}_{d,t}$ (F1 41.7\% without it), with similar AP but 202 [122, 287] more people missed per 100k. BYM-L trails here but leads F1 in the earlier windows. Without the crisis weight ($\lambda_{\mathrm{tw}}{=}0$, no linear skip), F1 is 40.7\%, AP 0.419, MP 6{,}005/100k (5.8M fewer missed than Historical), and expected calibration error (ECE) 0.041 vs.\ 0.109.

\textbf{Spatial generalization.} Because surveys cover only priority areas, we also test districts withheld from fitting, using 5-fold spatial cross-validation within each country. Each fold holds out a fifth of the districts or whole provinces. Their past surveys feed the anchor in warm start but not in cold start, giving four settings. In all four, BYM-N keeps F1 at 41.4--44.6\%, misses 7.9--9.4M fewer people than Historical in the same setting, and significantly beats frozen-anchor BYM-N on AP in all four and on F1 in three. Historical, which needs a district's own history, falls to an F1 of about 16\% in cold start. In cold start, sharing neighbor levels raises AP by 0.031--0.036 and cuts EP by about 2{,}000 per 100k relative to an own-only anchor with country fallback, but misses about 600 more per 100k. In the frozen-anchor configuration, run with every comparator, BYM-N had the highest or tied-highest F1 (40.3--42.2\%) and the lowest MP in all four settings. Under leave-one-country-out (LOCO) testing, BYM-N's F1 is 41.1\% (2.2pp lower, 7.0M fewer missed than Historical), 10.0pp [7.5, 12.5] above frozen-anchor BayesNF without level features. It misses 734 [539, 923] fewer per 100k than BYM-0, though Yemen F1 drops to 30.7\% vs.\ 47.7\% (\ext{\AppResults}).

\textbf{Robustness.} Across 5 SVI seeds, F1 varies by 0.5pp and MP by 42 per 100k. In the three earlier windows, BYM-N again has a higher F1 than every comparator and misses fewer people. Dropping the 752 outcomes after December 2025 changes little (\ext{\AppResults}).

Labels are noisy. For 488 of the 935 events, the change is not significantly different from zero (one-sided 5\% test). Events after a zero origin share ($y_{d,t-3}{=}0$) make up 53\% of all events and draw 67.5\% of BYM-N's alerts. After a positive origin share, LightGBM (AP 0.280) and BayesNF (0.277) rank events better than BYM-N (0.255). BYM-N stays ahead of Historical when events use empirical-Bayes-smoothed shares and when origin and target both have at least 20 households (F1 22.8\% vs.\ 17.3\% and 33.0\% vs.\ 28.0\%).

\textbf{Calibration.} Nominal 90\% intervals cover 89\% of shares, or 80\% by randomized probability integral transform (PIT). Deterioration probabilities average too high (0.29 vs.\ an event rate of 0.18, ECE 0.109), most likely because of twBI (ECE 0.041 at $\lambda_{\mathrm{tw}}{=}0$, no linear skip). The probabilities should therefore be read as risk rankings unless recalibrated. Earlier-window isotonic recalibration lowers ECE to 0.026. Under spatial holdout, 90\% PIT coverage is 80--83\% and ECE is 0.10--0.14 (\ext{\AppResults}).

\subsection{Decision-Theoretic Metrics}
\label{subsec:decision}
BYM-N cuts Historical's missed population by 44\% (MPSS 0.440, Table~\ref{tab:results}) to 4{,}630 per 100k. This is within the 4{,}400--4{,}900 that Binomial survey noise alone would cause for a forecaster knowing the true prevalence. Because BYM-N over-predicts more, its MP$\,+\,w\,$EP is below Historical's only if $w<0.60$ [0.52, 0.69], that is, if a missed food-insecure person counts for at least ${\approx}1.7$ over-predicted ones. Across the 257M people in evaluated districts, the MP gap equals 9.3M fewer missed per average holdout month (95\% CI 8.3--10.5M; 15.6M [13.9--17.6M] more over-predicted), a retrospective proxy rather than people reached. With the posterior mean, the gap is 5.8M [5.1--6.5M]. In a cost--loss analysis \cite{richardson2000skill} at the value-maximizing cost--loss ratio (0.18, the event rate), BYM-N's median-trigger alerts have the highest relative economic value (0.32 vs.\ 0.17 for Historical). BayesNF and LightGBM lead when their probabilities are used as triggers (0.39 and 0.35 vs.\ 0.33). By country, BYM-N's MPSS is 0.50 in Cameroon, 0.44 in Nigeria, and 0.42 in Yemen, the highest Table~\ref{tab:results} model in Cameroon and Yemen. With a single-origin protocol that forecasts all six test rows from the last training origin, TimesFM has the lowest MP in Cameroon (775 per 100k). It over-predicts (alerts on 52\% of rows). Per-origin forecasting raises its MP to 2{,}713, above BYM-N's 1{,}916. Cameroon has only 310 test rows (median 11 households).

\textbf{Alert burden.} No single alert-burden cap applies across WFP operations, because acceptable burdens and deterioration thresholds vary by country. We therefore report all thresholds (Figures~\ref{fig:f1grid} and~\ref{fig:apgrid}) and use $\theta{=}15$pp as a design choice. At 15pp, BYM-N flags 23.3\% of holdout district-months (precision 38.1\%, recall 50.2\%) vs.\ 12.8\% for Historical (37.4\%, 27.1\%). This is about 220 vs.\ 120 alerts a month if all 957 districts were forecast monthly (burden by country and threshold in \ext{\AppResults}).

\subsection{Case Study of Emerging Crises}
\label{subsec:case_study}
In Gwale (Nigeria), BYM-N detected three of the four events above 15pp, BayesNF one, and TimesFM, LightGBM, and Historical none. In Logone-et-Chari (Cameroon), prevalence rose 18.9pp, but no model alerted. In Sa'dah (Yemen), prevalence jumped 33.7pp, and BYM-N, BayesNF, LightGBM, and EWMA-S detected it. BYM-0 matches BYM-N in Gwale and Sa'dah. Forecasts also expose hotspots that regional averages hide. In November 2025, Mb\'er\'e (Cameroon) was forecast at 25\%, above the 18\% national forecast while its region averaged 14\% (forecast). Its sparse surveys swung 0--50\%, yet its forecast moved a median of 1.6pp a month. District rankings were stable month to month (median Spearman $\rho$ 0.98--0.99, vs.\ 0.26--0.35 for raw shares; \ext{\AppResults}).

\subsection{Path to Deployment}
\label{subsec:deployment}
We aim to start a prospective feasibility study in January 2027, primarily in Cameroon, with retrospective evaluations and qualitative assessments in all three countries. A shadow pilot will first run alongside WFP's signals without triggering decisions, followed by a rollout with human oversight, out-of-sample recalibration, intervention logging, drift monitoring, and equity auditing. No forecast informs funding until the pilot is reported.

\section{Conclusions and Limitations}
\label{sec:conclusions}
In retrospective tests, a crisis-weighted hierarchical model improves median-trigger crisis-deterioration detection from sparse phone surveys in monitored districts, including those withheld from fitting. Most gains over Historical come from a seasonal recency anchor. Sharing neighbors' \emph{current} levels via a small-area anchor raises AP and cuts over-prediction, also in cold-start districts, though there it misses more people. Static BYM2 effects add little. BYM-N's F1 edge over BYM-0 comes largely from the linear level skip and costs more missed people. Phone-survey bias affects all forecasts. BYM-N leads median-trigger F1 and, among comparators, MP. However, BayesNF matches it on AP and edges it on F1 at a matched alert rate, and rare crisis spikes remain hard to anticipate from noisy surveys. Future work should validate against IPC/Cadre Harmonis\'e, parse Nigeria's \texttt{IDPstatus}, and test dynamic spatiotemporal CAR priors, upper-quantile triggers, HMC, and calendar-date splits.

\paragraph{Reproducibility.} Code, configurations, hyperparameters, and evaluation scripts for all models are available from the authors (\ext{\AppRepro}). All covariates are public except the survey-derived IDP share. WFP surveys are available on reasonable request, and we will release an aggregated Admin-2 input table, both subject to WFP approval.

\section*{Ethical Statement}
Like any humanitarian AI system, BYM-N carries risks. False negatives delay aid, and false alarms, about three in five of BYM-N's alerts at 15pp, divert resources. Its recall is higher in the most populous quartile of district-months than in the least populous (52.2\% vs.\ 44.1\%), consistent with population-weighted training. Effective aid can turn prevented crises into apparent false alarms, and forecasts inherit phone-survey coverage gaps. As safeguards, full predictive distributions let analysts tune thresholds locally, and analysts review all outputs, so no forecast alone cuts an area's aid. All inputs and outputs are Admin-2 aggregates of anonymized, consented surveys (\ext{\AppEthics}).

\section*{Acknowledgments}
We thank Thomas Colthurst, Tavonga Siyavora, Lorna Omondi, Abdoulaye Diack, Charles Ngom, Jules Kuperminc, Taylor Roper, and Sekou Remy at Google Research, and Ananth Balashankar at Google DeepMind for their contributions to this work. We also thank our WFP collaborators, including Jonas Demeyer, Alice Giorgio, and the WFP country offices in Cameroon, Yemen, and Nigeria.

\bibliography{aaai27_camera_ready}

\appendix
\onecolumn

\counterwithin{table}{section}
\counterwithin{figure}{section}
\counterwithin{equation}{section}
\renewcommand{\thetable}{\thesection\arabic{table}}
\renewcommand{\thefigure}{\thesection\arabic{figure}}
\renewcommand{\theequation}{\thesection\arabic{equation}}
\newcolumntype{L}[1]{>{\raggedright\arraybackslash}p{#1}}
\renewcommand{\topfraction}{0.92}
\renewcommand{\bottomfraction}{0.8}
\renewcommand{\textfraction}{0.06}
\renewcommand{\floatpagefraction}{0.85}
\setcounter{topnumber}{3}
\setcounter{bottomnumber}{2}
\setcounter{totalnumber}{5}
\raggedbottom
\newcommand{\appci}[1]{{\scriptsize[#1]}}
\newcommand{\apphead}[2]{\begin{tabular}[b]{@{}c@{}}#1\\#2\end{tabular}}

\ifdefined\AppStandalone\else
\begin{center}
{\Large\bfseries Technical Appendix}
\end{center}
\fi

\noindent This appendix complements the main paper. Appendix~\ref{sec:app_protocol} gives the evaluation protocol, and Appendix~\ref{sec:app_anchor} describes the small-area anchor and how the reported configuration was selected. Appendices~\ref{sec:app_data} and~\ref{sec:app_model} describe the data and the model, and Appendix~\ref{sec:app_dag} describes the domain-inspired graph behind the encoder. Appendix~\ref{sec:app_results} reports additional results. Appendices~\ref{sec:app_ethics} and~\ref{sec:app_repro} cover ethics and reproducibility. Sec., Eq., and Table~\ref{tab:results} refer to the main paper.

\section{Evaluation Protocol}
\label{sec:app_protocol}

\paragraph{Cohort.} All models are scored on the same 5{,}278 test rows. They are the forecast origins in each district's last six calendar months with an observed target three survey rounds ahead, restricted to the rows that also have a change baseline $y_{d,t-3}$ (Appendix~\ref{app:subsec:impl} and Table~\ref{app:tab:dataflow}). They span 957 districts and contain 935 deterioration events at $\theta{=}15$ percentage points (pp). No baseline-prevalence filter is applied. Appendix~\ref{app:subsec:robust} reports a filtered cohort as a sensitivity analysis.

\paragraph{Uncertainty.} Unless stated otherwise, 95\% intervals come from a paired, country-stratified district-block bootstrap with 2{,}000 resamples (seed 20261026). Within each country, districts are resampled with replacement, and all their test rows enter together. Every model is scored on the same resamples, so differences are paired. All intervals are two-sided 95\% percentile intervals. We call BYM-N significantly better than another model when it is better in at least 95\% of the paired resamples. This is a one-sided test at the 5\% level, and the same rule applies in the other direction. The selection rule of Appendix~\ref{app:subsec:selection} is the exception. It is stated through the two-sided 95\% intervals. Results by country resample districts within the country. The earlier windows of Appendix~\ref{sec:app_anchor} use district-and-window blocks, and calibration intervals use the first 500 resamples.

\paragraph{Metrics.} F1 uses the median trigger of Sec.~\ref{subsec:metrics}. AP is the step-wise average precision (as in scikit-learn), $\mathrm{AP}=\sum_k (R_k-R_{k-1})P_k$ over distinct score thresholds, of the exceedance probability of the observed share, $\hat{P}_{dt}(\theta) = 1-\operatorname{clip}_{[0.05,0.95]}\hat{F}_{dt}(y_{d,t-3}+\theta)$, where $\hat{F}_{dt}$ linearly interpolates each model's 19 predictive quantiles of the observed share. The clip ties 17\% of BYM-N's rows (38\% of BayesNF's) at 0.05. The mean probability, ECE, Brier score, isotonic recalibration, and probability-trigger value use the same $\hat{P}_{dt}(\theta)$. Events and alerts are evaluated in floating point; four of the 935 events have a change of exactly 15pp (e.g., $6/15-2/8$) and count as events through rounding. PR-AUC is the trapezoidal area under the precision--recall curve, with exceedance probabilities interpolated from each model's 19 predicted quantiles (latent for the Bayesian models, observation-scale for TimesFM, LightGBM, and Historical). We report it only as a secondary summary, because tied scores inflate it (Appendix~\ref{app:subsec:ranking}). MP and EP are the missed and over-predicted population per 100k of Eq.~(\ref{eq:mp}). The missed-population skill score (MPSS) compares MP with Historical. MP and EP use the posterior median unless stated.

\paragraph{People-equivalents.} An MP difference converts into people as $\Delta\text{MP}/10^5 \times 257.0$M. Here 257.0M is the population of the 957 evaluated districts, each counted at its mean over its holdout months (Cameroon 30.1M, Nigeria 185.1M, Yemen 41.8M). MP averages the population-weighted shortfall over district-months, so the converted value is a retrospective gap per average holdout month. It is not a count of people reached, and it is not summed over months. It should be read together with the matching increase in over-predicted people (Appendix~\ref{app:subsec:pop}).

\paragraph{Runs.} All results come from one codebase, and all Bayesian models are fitted with stochastic variational inference (SVI). Every candidate configuration of Appendix~\ref{sec:app_anchor} has three validation windows and one test run. The selected configuration also has four more inference seeds for BYM-N, variants with independent district effects, four spatial-holdout settings, and leave-one-country-out fits. Runs of the frozen-anchor reference model give the crisis-component ablations, the spatial holdout with every comparator, and the temporal and spatial refits with independent district effects.

\FloatBarrier
\section{Small-Area Anchor and Model Selection}
\label{sec:app_anchor}

The reference model for selection is frozen-anchor BYM-N (Sec.~\ref{subsec:setup}). Its anchor is the district's own exponentially weighted moving average (EWMA) of training outcomes, with a half-life of six survey rounds, frozen at the end of training. It has no level features, so it shares information between neighbors only through the static BYM2 effect $s_d$ and the shared province effect. Replacing that effect with independent district effects changes its F1 by at most 0.5pp in the temporal holdout and by at most 0.3pp under spatial holdout (Table~\ref{app:tab:adjacency}). This appendix explains why, defines the small-area anchor, and documents how the reported configuration was selected without using the test window.

\subsection{Why static sharing adds little}
\label{app:subsec:why_static}
The frozen anchor enters as a logit offset with coefficient one and is held at its last training value over the test window. Its median training district-month rests on nine households, so it is noisy, and the model must trust it fully. The BYM2 effect is constant over time. It can shift a district's level only by a fixed amount, which the own anchor already absorbs. Neighbors nevertheless carry information about a district's current level. On training rows, a linear model of the three-month change gives the neighbors' recent level a coefficient of 0.46 next to the district's own level, and $R^2$ rises from 0.437 to 0.455 (partial correlation 0.18 controlling for own level). The bivariate correlation between the future change and the neighbor-minus-own level is 0.63 (reflecting both neighbor signal and shared $-y_{d,t}$ regression to the mean). In contrast, the neighbors' recent changes carry no signal (correlation $-0.02$), and same-month shocks co-move only weakly (0.12). Neighbors therefore help by denoising a district's current level, which a static effect cannot do.

\subsection{Small-area anchor and level features}
\label{app:subsec:sae}
For district $d$ at forecast origin $t$, let $\bar{p}_{d,t}$ be the EWMA, with a half-life of $h$ survey rounds, of its observed shares $k_{d,j}/n_{d,j}$ for $j\le t$. Its surveyed households are discounted in the same way:
\begin{equation}
\label{app:eq:m}
\begin{aligned}
\bar{p}_{d,t} &= \frac{\sum_{j\le t} \xi^{\,r_{dt}-r_{dj}}\, k_{d,j}/n_{d,j}}{\sum_{j\le t} \xi^{\,r_{dt}-r_{dj}}} \\
m_{d,t} &= \textstyle\sum_{j\le t} \xi^{\,r_{dt}-r_{dj}}\, n_{d,j} \\
\xi &= 0.5^{1/h}
\end{aligned}
\end{equation}
where the sums run over the district's surveyed months and $r_{dj}$ is the rank of month $j$ among them, so the half-life is in survey rounds.
The neighborhood level $\bar{p}^{\mathcal{N}}_{d,t}$ is the $m$-weighted mean of the first-order neighbors' latest $\bar{p}$ at or before $t$, if it is at most 12 months old. Without such a neighbor, the province's other districts are used, then the country's. The small-area anchor $a_{d,t}$ of Eq.~(\ref{eq:anchor}) shrinks $\bar{p}_{d,t}$ toward $\bar{p}^{\mathcal{N}}_{d,t}$ with an empirical-Bayes prior weight $k_{\mathrm{sae}}$. We choose $k_{\mathrm{sae}}$ on a log grid to maximize the Binomial likelihood of the training targets ($k_{\mathrm{sae}}{\approx}56$ households at $h{=}2$). Because $\bar{p}_{d,t}$ weights rounds equally rather than by $n_{d,j}$, $m_{d,t}$ acts as a credibility-type sample-size weight rather than the exact variance-equivalent effective sample size of $\bar{p}_{d,t}$, and $a_{d,t}$ enters deterministically without propagating anchor estimation uncertainty. The anchor is updated at every origin, test origins included, from observations up to the origin only. With the province level $\bar{p}^{\mathcal{P}}_{d,t}$, the level features are
\begin{equation}
\label{app:eq:levels}
\begin{aligned}
\mathbf{L}_{d,t} &= \bigl(\ell_{d,t},\ \operatorname{logit}\bar{p}^{\mathcal{N}}_{d,t}-\ell_{d,t},\ \operatorname{logit}\bar{p}^{\mathcal{P}}_{d,t}-\ell_{d,t},\ \operatorname{logit}a_{d,t}-\ell_{d,t}\bigr) \\
\ell_{d,t} &= \operatorname{logit}\bar{p}_{d,t}
\end{aligned}
\end{equation}
Shares are clipped to $[0.005, 0.995]$ before the logit; without own history $\ell_{d,t}=\operatorname{logit}\bar{p}^{\mathcal{N}}_{d,t}$, and without province data $\bar{p}^{\mathcal{P}}_{d,t}=\bar{p}^{\mathcal{N}}_{d,t}$.
They are standardized on training rows. They enter the encoder's third sub-network and, in the selected configuration, linear skip terms with normal priors of standard deviation 0.25. Under cold-start spatial holdout, held-out districts contribute no data to any pool, and their anchor is their neighborhood level ($m{=}0$).

\subsection{Selection protocol}
\label{app:subsec:selection}
Before scoring the test window, we fixed three things.
\begin{itemize}
\item \textbf{Validation design.} In three earlier windows, each district's six-month test window is shifted back by 6, 12, or 18 months, and every model is refit on data before the window.
\item \textbf{Selection rule.} A BYM-N candidate is eligible if, on each of F1, PR-AUC, and MP over the pooled windows, the 95\% interval of its paired difference from frozen-anchor BYM-N (district-and-window block bootstrap) does not lie entirely on the worse side. The eligible candidate with the highest step-wise AP is selected, and ties are broken by the lowest MP${}+{}$EP. Because the reference uses $\lambda_{\mathrm{tw}}{=}5$, the one-sided MP gate structurally excludes lower-$\lambda_{\mathrm{tw}}$ candidates that trade higher MP for lower EP and better calibration (Table~\ref{app:tab:selection}).
\item \textbf{Information parity.} BayesNF, LightGBM, and TimesFM receive the same level features, and EWMA-S the same per-origin update of its own anchor.
\end{itemize}
Beta-Binomial generalized linear models (GLMs) that extend EWMA-S screened the candidates first. On the validation windows, replacing EWMA-S's own anchor with the small-area anchor raised F1 by 2.4pp [1.3, 3.6], PR-AUC by 0.027, and AP by 0.020. An origin-updated own anchor alone helped AP ($+0.020$) but not F1. Shorter half-lives raised AP steadily, from 0.491 at 12 rounds to 0.507 at 2 rounds (with level features). Weighting months by household counts, country- or province-specific harmonics, and the current deviation of the own share did not help. Country harmonics cost 0.007 AP. Table~\ref{app:tab:selection} lists the ten BYM-N candidates and the comparators. The selection script also scored ten BYM-0 and BYM-L variants with candidate anchors. Five of them were eligible. The best, BYM-L with gG's anchor (validation AP 0.495), is just below gK (0.497), so the selection is unchanged. The test runs were launched in parallel but read only after the selection was recorded.

\subsection{Selection results}
\label{app:subsec:selection_results}
\begin{table}[!htbp]
\centering
\scriptsize
\setlength{\tabcolsep}{2.8pt}
\caption{Selection of the reported configuration. The table lists the ten BYM-N candidates and the comparators on the three earlier windows (validation, pooled, $N{=}15{,}547$) and on the test window ($N{=}5{,}278$, read after the selection). An eligible candidate passes the selection rule of Appendix~\ref{app:subsec:selection} in validation. hl is the anchor half-life in survey rounds, L marks the level features, +lin the linear skip terms, and $\lambda_{\mathrm{tw}}$ the crisis weight. MP and EP are per 100k. $^{*}$Single-origin TimesFM protocol, which forecasts all six test rows of a district from its last training origin. The per-origin TimesFM of Table~\ref{tab:results} has test F1 33.6\%, PR-AUC 0.344, AP 0.339, MP 6{,}996, and EP 6{,}480. $^{\dagger}$Not run on all three windows. $^{\ddagger}$Ablation scored with the same rule. It is not a BYM-N candidate.}
\label{app:tab:selection}
\begin{tabular}{llcccrrrrrrrrrrc}
\toprule
 & & & & & \multicolumn{5}{c}{Validation (earlier windows)} & \multicolumn{5}{c}{Test window} & \\
\cmidrule(lr){6-10}\cmidrule(lr){11-15}
Model & Anchor & L & hl & $\lambda_{\mathrm{tw}}$ & F1\% & PR-AUC & AP & MP & EP & F1\% & PR-AUC & AP & MP & EP & Eligible \\
\midrule
BYM-N, frozen anchor & own, frozen & -- & 6 & 5 & 43.6 & 0.464 & 0.455 & 4{,}721 & 8{,}719 & 42.0 & 0.465 & 0.371 & 4{,}566 & 12{,}229 & ref. \\
gA & own, updated & L & 6 & 5 & 44.4 & 0.474 & 0.482 & 4{,}265 & 9{,}264 & 43.0 & 0.461 & 0.387 & 4{,}232 & 12{,}867 & \checkmark \\
gF & small-area & -- & 6 & 5 & 44.8 & 0.477 & 0.481 & 4{,}306 & 9{,}152 & 42.9 & 0.464 & 0.387 & 4{,}169 & 13{,}234 & \checkmark \\
gB & small-area & L & 6 & 5 & 44.8 & 0.478 & 0.482 & 4{,}292 & 9{,}160 & 43.1 & 0.465 & 0.387 & 4{,}183 & 13{,}178 & \checkmark \\
gG & small-area & L & 2 & 5 & 44.9 & 0.481 & 0.483 & 3{,}956 & 9{,}922 & 41.7 & 0.446 & 0.395 & 4{,}495 & 11{,}879 & \checkmark \\
\textbf{gK (selected)} & small-area & L+lin & 2 & 5 & 45.3 & 0.484 & 0.497 & 4{,}303 & 8{,}956 & 43.3 & 0.452 & 0.399 & 4{,}630 & 11{,}365 & \checkmark \\
gC & small-area & L & 6 & 2 & 43.1 & 0.477 & 0.491 & 5{,}204 & 7{,}117 & 42.5 & 0.463 & 0.397 & 4{,}974 & 10{,}120 & -- \\
gH & small-area & L & 2 & 2 & 43.3 & 0.477 & 0.494 & 4{,}845 & 7{,}727 & 41.0 & 0.449 & 0.412 & 5{,}370 & 8{,}953 & -- \\
gM & small-area & L+lin & 2 & 2 & 42.8 & 0.480 & 0.504 & 5{,}132 & 7{,}144 & 41.9 & 0.454 & 0.417 & 5{,}508 & 8{,}559 & -- \\
gD & small-area & L & 6 & 0 & 41.1 & 0.477 & 0.494 & 5{,}844 & 6{,}139 & 42.5 & 0.460 & 0.401 & 5{,}561 & 8{,}664 & -- \\
gJ & small-area & L & 2 & 0 & 41.3 & 0.479 & 0.500 & 5{,}478 & 6{,}619 & 40.7 & 0.441 & 0.419 & 6{,}005 & 7{,}614 & -- \\
\midrule
BYM-0 & small-area & -- & 2 & 5 & 44.8 & 0.483 & 0.480 & 3{,}949 & 9{,}926 & 41.9 & 0.450 & 0.399 & 4{,}428 & 12{,}009 & \checkmark$^{\ddagger}$ \\
BYM-L & small-area & L & 2 & 5 & 46.1 & 0.491 & 0.495 & 3{,}985 & 9{,}720 & 39.5 & 0.431 & 0.399 & 5{,}977 & 7{,}997 & \checkmark$^{\ddagger}$ \\
EWMA-S & own, updated & -- & 6 & -- & 38.5 & 0.429 & 0.472 & 5{,}934 & 6{,}172 & 41.0 & 0.381 & 0.371 & 5{,}768 & 8{,}510 & \\
GLM, anchor only & small-area & L & 2 & -- & 41.1 & 0.462 & 0.507 & 5{,}683 & 6{,}277 & 41.1 & 0.405 & 0.425 & 6{,}133 & 7{,}299 & \\
BayesNF & -- & L & 6 & -- & 42.8 & 0.490 & 0.525 & 5{,}431 & 6{,}557 & 39.1 & 0.436 & 0.409 & 6{,}675 & 6{,}596 & \\
BayesNF & -- & L & 2 & -- & \multicolumn{5}{c}{--$^{\dagger}$} & 39.0 & 0.433 & 0.427 & 6{,}903 & 6{,}096 & \\
LightGBM & -- & L & 6 & -- & 36.7 & 0.449 & 0.449 & 6{,}551 & 5{,}194 & 25.9 & 0.377 & 0.377 & 7{,}858 & 4{,}877 & \\
TimesFM$^{*}$ & -- & L & 6 & -- & 38.3 & 0.377 & 0.312 & 5{,}330 & 10{,}910 & 35.6 & 0.362 & 0.281 & 7{,}735 & 12{,}384 & \\
Historical & -- & -- & -- & -- & 28.9 & 0.411 & 0.406 & 8{,}527 & 3{,}461 & 31.4 & 0.332 & 0.330 & 8{,}268 & 5{,}284 & \\
\bottomrule
\end{tabular}
\end{table}

\paragraph{Selection.} The selected configuration, gK, has an anchor half-life of two rounds, level features with linear skip terms, and crisis weight $\lambda_{\mathrm{tw}}{=}5$. In validation, it improves on frozen-anchor BYM-N in F1 ($+1.7$pp [0.6, 2.8]), PR-AUC ($+0.020$ [0.012, 0.028]), and AP ($+0.041$ [0.032, 0.052]). It also misses 417 [333, 504] fewer people per 100k, at 238 [63, 418] more over-predicted. Two of the five candidates with $\lambda_{\mathrm{tw}}\in\{0, 2\}$, gM (0.504) and gJ (0.500), had a higher validation AP than gK. However, all five missed more people, with the 95\% interval of the MP difference entirely on the worse side, so they were not eligible.

\paragraph{Test window.} BYM-N (gK) reaches F1 43.3\%, against 42.0\% for frozen-anchor BYM-N ($+1.3$pp [$-0.4$, 2.8]). Its AP is 0.399 ($+0.028$ [0.015, 0.043]), and its EP is 11{,}365 per 100k (864 [265, 1{,}356] fewer people over-predicted). Its PR-AUC is 0.452 ($-0.013$ [$-0.026$, 0.000]), and its MP is unchanged (4{,}630 vs.\ 4{,}566).

\paragraph{Parity.} The level features also help the comparators. With them, BayesNF is the strongest comparator. Its validation AP is 0.525, above BYM-N's 0.497. Within single windows, BayesNF leads in the most recent one, and the two tie in the other two. On the test window, BYM-N is significantly better than every comparator, with or without level features, and than both baselines on median-trigger F1, PR-AUC, and MP. Its AP is not significantly different from BayesNF's, it over-predicts more, and BayesNF leads on F1 at a matched alert rate (Appendix~\ref{app:subsec:ranking}). BayesNF with half-life-2 level features was worse than with half-life 6 on the two validation windows where both finished (F1 $-1.5$pp [$-2.5$, $-0.5$], AP $-0.010$ [$-0.015$, $-0.005$], 299 more people missed per 100k). Its run for the most recent window did not finish, so the half-life-6 variant is the comparator. On the test window, however, the half-life-2 variant has the highest AP of all models (0.427), and BYM-N's AP is lower by 0.028 [0.012, 0.045]. It has lower F1 (39.0\%) and PR-AUC (0.433) and higher MP (6{,}903) than BYM-N. The anchor-only GLM, with the small-area anchor and level features, also has a higher test AP (0.425) but lower F1 (41.1\%) and PR-AUC (0.405) and higher MP (6{,}133).

\paragraph{Crisis weight.} No single crisis weight is best on every metric. At $\lambda_{\mathrm{tw}}{=}5$ (gK), BYM-N leads every comparator and baseline on median-trigger F1 and MP. At $\lambda_{\mathrm{tw}}{=}0$ (gJ, without the linear skip), it has the highest test AP of the BYM-N candidates (0.419, above BayesNF's 0.409 but below the half-life-2 variant's 0.427) and over-predicts far less. However, it then loses its F1 and MP lead over EWMA-S.

\paragraph{Static adjacency.} Static adjacency still adds little. BYM-N with the BYM2 effect differs from IID-N, which uses independent district effects, by $+0.1$pp [$-0.7$, 0.8] in F1 and $+0.004$ [0.000, 0.007] in AP (Table~\ref{app:tab:diffs}).

\paragraph{Spatial holdout.} Table~\ref{app:tab:spatial_sel} repeats the spatial holdout of Appendix~\ref{app:subsec:spatial} for the selected configuration. Judged by point estimates, BYM-N beats frozen-anchor BYM-N in every setting on F1 ($+1.1$ to $+2.7$pp, with the 95\% interval above zero in three of four settings) and on AP ($+0.036$ to $+0.062$). It also over-predicts 650--1{,}379 fewer people per 100k, with no significant MP difference. For districts whose surveys are never used (cold start), sharing current levels raises AP by 0.031--0.036 and cuts EP by about 2{,}000 per 100k, compared with an own-only anchor that falls back to the country level. However, it misses about 600 more people per 100k and lowers PR-AUC. The reason is that the country-level fallback over-predicts. In the selected configuration, BYM-0 misses 26--151 fewer people per 100k than BYM-N in all four settings (Appendix~\ref{app:subsec:spatial}).

\begin{table}[!htbp]
\centering
\scriptsize
\setlength{\tabcolsep}{3.5pt}
\caption{Spatial holdout of BYM-N (five folds, held-out forecasts pooled and scored on the evaluation cohort, $N{=}5{,}278$). In cold start, no survey data of held-out districts are used. The small-area anchor of a held-out district is then its neighborhood level, and the own-only anchor falls back to the country level. F1 is the first model's F1. Differences are the first minus the second model, with paired 95\% intervals. $\Delta$MP and $\Delta$EP are per 100k, and negative values mean fewer people missed or over-predicted. The frozen-anchor reference is refit from the same build as Table~\ref{app:tab:adjacency}.}
\label{app:tab:spatial_sel}
\begin{tabular}{lcccccc}
\toprule
Setting & F1\% & $\Delta$F1 (pp) & $\Delta$PR-AUC & $\Delta$AP & $\Delta$MP & $\Delta$EP \\
\midrule
\multicolumn{7}{l}{\textit{BYM-N minus frozen-anchor BYM-N}} \\
Province, warm & 44.3 & 2.1 \appci{0.1, 4.2} & $-$0.002 \appci{$-$0.020, 0.016} & 0.062 \appci{0.041, 0.083} & 81 \appci{$-$97, 269} & $-$1{,}102 \appci{$-$1{,}570, $-$658} \\
District, warm & 44.6 & 2.6 \appci{0.8, 4.4} & $-$0.003 \appci{$-$0.019, 0.013} & 0.052 \appci{0.035, 0.071} & 108 \appci{$-$56, 274} & $-$1{,}379 \appci{$-$1{,}839, $-$942} \\
Province, cold & 41.4 & 1.1 \appci{$-$0.4, 2.5} & $-$0.061 \appci{$-$0.080, $-$0.042} & 0.036 \appci{0.015, 0.058} & 122 \appci{$-$42, 293} & $-$650 \appci{$-$1{,}065, $-$228} \\
District, cold & 43.8 & 2.7 \appci{0.6, 4.8} & $-$0.028 \appci{$-$0.048, $-$0.006} & 0.038 \appci{0.021, 0.055} & 100 \appci{$-$120, 304} & $-$1{,}059 \appci{$-$1{,}583, $-$540} \\
\midrule
\multicolumn{7}{l}{\textit{BYM-N minus BYM-N without sharing (own-only anchor with country fallback, no level features)}} \\
Province, cold & 41.4 & 0.7 \appci{$-$0.7, 2.2} & $-$0.047 \appci{$-$0.066, $-$0.029} & 0.036 \appci{0.017, 0.059} & 637 \appci{463, 818} & $-$1{,}958 \appci{$-$2{,}372, $-$1{,}524} \\
District, cold & 43.8 & 1.2 \appci{$-$0.9, 3.2} & $-$0.023 \appci{$-$0.040, $-$0.004} & 0.031 \appci{0.016, 0.045} & 598 \appci{435, 751} & $-$2{,}130 \appci{$-$2{,}528, $-$1{,}737} \\
\midrule
\multicolumn{7}{l}{\textit{BYM-0 minus BYM-0 without sharing}} \\
Province, cold & 40.7 & 0.2 \appci{$-$1.4, 1.6} & $-$0.047 \appci{$-$0.065, $-$0.030} & 0.021 \appci{$-$0.002, 0.045} & 532 \appci{277, 802} & $-$1{,}046 \appci{$-$1{,}612, $-$470} \\
District, cold & 43.4 & 2.0 \appci{$-$0.2, 4.2} & $-$0.040 \appci{$-$0.062, $-$0.019} & 0.032 \appci{0.010, 0.052} & 490 \appci{233, 731} & $-$1{,}681 \appci{$-$2{,}331, $-$1{,}012} \\
\bottomrule
\end{tabular}
\end{table}

\FloatBarrier
\section{Dataset Details}
\label{sec:app_data}

\subsection{Surveys, consent, and governance}
\label{app:subsec:surveys}
The World Food Programme (WFP) runs remote household surveys as monthly computer-assisted telephone interviews (CATI). They record the Food Consumption Score (FCS), the reduced Coping Strategies Index (rCSI), and household characteristics, including displacement. A household is in crisis if $\text{FCS}\le 42$ and $\text{rCSI}\ge 19$ (Sec.~\ref{subsec:food_crisis_def}). Each wave is a stratified random phone sample, drawn by random digit dialing or from subscriber lists and run as a rotating panel. Waves are designed for Admin-1 estimates (about 100--300 households per region-month) or national estimates, so Admin-2 samples are small and shift between waves. We aggregate the records into unweighted Admin-2--month counts $(k_{dt}, n_{dt})$. WFP obtains informed consent before each interview. We received anonymized records under a data-sharing agreement, handle them under WFP's data protection policies, and restrict access to authorized researchers. All model inputs and outputs are Admin-2 aggregates, and no household-level data appear in this paper. The surveys reach only households with phones and cover priority areas rather than every district. The target is therefore crisis prevalence as measured by these surveys (Appendix~\ref{app:subsec:bias}).

\subsection{From raw panel to evaluation cohort}
\label{app:subsec:cohort}
Table~\ref{app:tab:dataflow} traces the data counts of the main paper. A row exists only for a surveyed district-month. The analysis window runs from July 2022 to each country's last survey month, which is December 2025 in Nigeria and February 2026 in Cameroon and Yemen. A forecast origin needs a training window and a target three survey rounds later.

\paragraph{Monitoring coverage.} Surveys cover all 58 districts in Cameroon and almost all districts in Yemen (332 in the panel, where surveys from Az Zahir in Al Bayda are merged with those of its namesake in Al Jawf; keying by Admin-1 and Admin-2 P-codes would keep them separate). In Nigeria, only 577 of the 774 local government areas (LGAs) are in the modelled panel. Of the 764 Nigerian LGAs in the raw panel, 582 were surveyed in the analysis window. Five of these were surveyed in the analysis window only in 2025 (12 district-months, 108 surveys) and have no forecast origin with a training window; one additional LGA has test origins but zero training rows (967 modelled vs.\ 966 training districts in Table~\ref{app:tab:dataflow}). The modelled panel therefore has 38{,}170 district-months, the base of the coverage figures in Table~\ref{app:tab:covariates}. Before July 2022, the 182 LGAs that were not surveyed afterwards had a mean district-month crisis prevalence of 3.7\%, against 11.5\% in those that remained. Monitoring thus narrowed to higher-need areas. Results describe the monitored districts, where forecasts would be used. The missed-population figures use the population of the evaluated districts (257.0M), not national totals.

\begin{table}[!htbp]
\centering
\footnotesize
\setlength{\tabcolsep}{4pt}
\caption{From the raw panel to the evaluation cohort. A row is a surveyed Admin-2--month. For a forecast origin, the target is the third subsequent survey round. CMR, NGA, and YEM are Cameroon, Nigeria, and Yemen. The 967 modelled districts hold 609{,}510 of the 609{,}618 surveys in the analysis window. Nigeria's 582 and 577 districts are among its 774 LGAs, 764 of which appear in the raw panel. $^{a}$Households surveyed in the row's month.}
\label{app:tab:dataflow}
\begin{tabular}{L{2.35in}rrrrr}
\toprule
Stage & Rows & Districts & Districts CMR/NGA/YEM & Rows CMR/NGA/YEM & Surveys$^{a}$ \\
\midrule
Raw panel (Jan 2019--Feb 2026) & 63{,}886 & 1{,}154 & 58/764/332 & 2{,}802/35{,}781/25{,}303 & 932{,}692 \\
Analysis window (Jul 2022--Feb 2026) & 38{,}182 & 972 & 58/582/332 & 2{,}454/22{,}097/13{,}631 & 609{,}618 \\
Forecast origins with a training window & 35{,}269 & 967 & 58/577/332 & 2{,}280/20{,}354/12{,}635 & 549{,}894 \\
\quad of which training rows & 29{,}757 & 966 & 58/576/332 & 1{,}950/17{,}135/10{,}672 & 429{,}792 \\
\quad of which test rows (origins in the last six calendar months) & 5{,}512 & 967 & 58/577/332 & 330/3{,}219/1{,}963 & 120{,}102 \\
Evaluation cohort (baseline at $t{-}3$ available) & 5{,}278 & 957 & 58/569/330 & 310/3{,}027/1{,}941 & 118{,}760 \\
\bottomrule
\end{tabular}
\end{table}

\subsection{Schema and descriptive statistics}
\label{app:subsec:schema}
\begin{figure}[!htbp]
\centering
\includegraphics[width=0.9\linewidth]{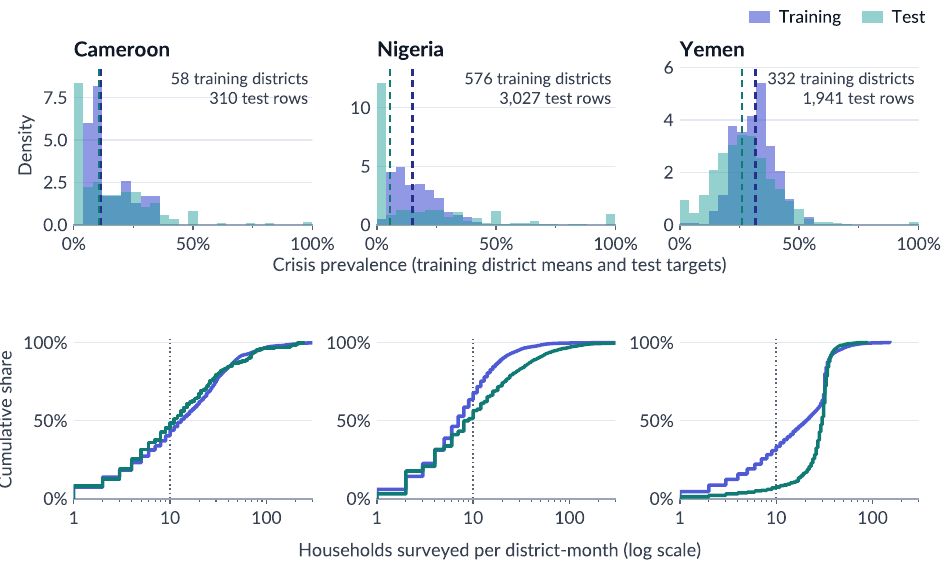}
\caption{Data overview by country. The top panels show the district-level mean crisis prevalence over training rows and the target prevalence in the evaluation cohort, with medians as dashed lines. The bottom panels show the cumulative distribution of the households surveyed per district-month for training and test targets, with 10 households as a dotted line. The median is 13 households for training vs.\ 11 for test in Cameroon, 7 vs.\ 9 in Nigeria, and 20 vs.\ 30 in Yemen. District and row counts match Table~\ref{app:tab:dataflow}.}
\label{app:fig:data_overview}
\end{figure}

Table~\ref{app:tab:schema} gives the area-level schema. Each row is a district-month. The lags of the time-varying covariates, at the previous one and two survey rounds, are omitted. The previous survey round is the previous calendar month for 95\% of forecast origins (94--97\% by country). Table~\ref{app:tab:raw_stats} summarizes the raw panel (January 2019--February 2026), and Table~\ref{app:tab:country_data} breaks it down by country. In the raw panel, the median district-month sample is 9 households, with an interquartile range (IQR) of 4--20. In the modelled panel, it is 10 (IQR 4--24), the value in Sec.~\ref{subsec:hierarchical}. For evaluated test targets, it is 18 (IQR 6--32), because later surveys are larger, especially in Yemen (Figure~\ref{app:fig:data_overview}). The raw panel has a mean prevalence of 0.194, with a standard deviation (SD) of 0.214. In 34\% of its district-months, no surveyed household is in crisis, and the distribution has a heavy right tail up to 1.0. Yemen has the highest mean prevalence (0.276), and Nigeria and Cameroon are similar (0.140 and 0.150). Nigeria's raw panel has the highest food inflation (mean 39.6\%, peak 228.6\%). Cameroon's has the highest mean log-fatalities (0.33) and a mean 3-month standardized precipitation index (SPI-3) of $-0.17$.

\begin{table}[!htbp]
\centering
\footnotesize
\caption{Area-level data schema. Each row is a district-month. Lags of the time-varying covariates at the previous one and two survey rounds are omitted. SPI-3 is the 3-month standardized precipitation index, VCI the vegetation condition index, NDVI the normalized difference vegetation index, RTFP the World Bank Real-Time Food Prices, and IDP internally displaced persons. Sources and coverage are in Table~\ref{app:tab:covariates}.}
\label{app:tab:schema}
\begin{tabular}{llll}
\toprule
Feature & Type & Category & Description \\
\midrule
admin0 & categorical & ID & Country code (CMR, NGA, YEM) \\
admin1 & categorical & ID & Admin-1 (province or state) code \\
admin2 & categorical & ID & Admin-2 (district) code \\
date & datetime & Index & Month of observation \\
time\_idx & integer & Index & Chronological time step \\
\midrule
$n_{dt}$ (n\_total) & integer & Target & Number of households surveyed \\
$k_{dt}$ (n\_crisis) & integer & Target & Number of households in crisis \\
$\hat{y}_{dt}$ (prevalence) & real & Target & Empirical prevalence $k_{dt}/n_{dt}$ \\
\midrule
SPI-3 & real & Climate & 3-month CHIRPS rainfall total, z-scored by district and calendar month \\
SPI-3$^{2}$ & real & Climate & Squared SPI-3 \\
VCI & real & Climate & Monthly NDVI, rescaled by the district's 2002--2026 range \\
$\log(1{+}\text{fat.})$ & real & Conflict & Log fatalities, exponentially weighted over survey rounds (half-life 2) \\
IDP share & real & Conflict & Share of surveyed households reporting displacement (zero in Nigeria) \\
Food price & real & Economic & RTFP food price index (mean of open, high, low, and close) \\
Inflation & real & Economic & Year-on-year inflation of the food price index \\
Population & real & Covariate & District population (WorldPop, log as encoder input) \\
$\cos_1, \sin_1$ & real & Seasonality & Annual first-order harmonics of the month \\
\bottomrule
\end{tabular}
\end{table}

\begin{table}[!htbp]
\centering
\footnotesize
\caption{Descriptive statistics of the raw panel, all 63{,}886 district-months from January 2019 to February 2026. The modelled panel is a subset (Table~\ref{app:tab:dataflow}). SD is the standard deviation.}
\label{app:tab:raw_stats}
\begin{tabular}{lrrrrrrr}
\toprule
Raw panel & Mean & SD & Min & 25\% & 50\% & 75\% & Max \\
\midrule
Prevalence & 0.194 & 0.214 & 0.000 & 0.000 & 0.150 & 0.313 & 1.000 \\
$n_{dt}$ (households surveyed) & 14.6 & 17.9 & 1 & 4 & 9 & 20 & 510 \\
$k_{dt}$ (households in crisis) & 3.1 & 5.2 & 0 & 0 & 1 & 4 & 166 \\
Population ($\times 10^3$) & 260 & 305 & 0.4 & 101 & 201 & 317 & 3{,}709 \\
SPI-3 & 0.282 & 1.148 & $-$2.85 & $-$0.53 & 0.07 & 0.94 & 5.74 \\
VCI & 0.486 & 0.293 & 0.000 & 0.227 & 0.461 & 0.762 & 1.000 \\
$\log(1{+}\text{fat.})$ & 0.110 & 0.327 & 0.000 & 0.000 & 0.000 & 0.029 & 4.292 \\
Inflation (\%) & 29.2 & 34.8 & $-$54.6 & 7.0 & 19.0 & 41.7 & 228.6 \\
Food price & 2.576 & 1.295 & 0.465 & 1.548 & 2.113 & 3.253 & 8.265 \\
IDP share & 0.150 & 0.240 & 0.000 & 0.000 & 0.000 & 0.250 & 1.000 \\
\bottomrule
\end{tabular}
\end{table}

\begin{table}[!htbp]
\centering
\footnotesize
\setlength{\tabcolsep}{4pt}
\caption{Crisis prevalence and sample sizes by country. The first four numeric columns describe the raw panel (January 2019--February 2026), with the mean and SD of the crisis prevalence. The others describe the modelled districts and the evaluation cohort. Median $n$ is the median number of households per evaluated target survey, with the interquartile range (IQR) in parentheses. Population is the summed population of the evaluated districts, each at its mean over its holdout months.}
\label{app:tab:country_data}
\begin{tabular}{lrrrrrrrrr}
\toprule
 & \multicolumn{4}{c}{Raw panel} & \multicolumn{5}{c}{Modelled and evaluated} \\
\cmidrule(lr){2-5}\cmidrule(lr){6-10}
Country & Districts & Mean & SD & Households & Modelled & Evaluated & Rows (events) & Median $n$ (IQR) & Population \\
\midrule
Cameroon & 58 & 0.150 & 0.159 & 70{,}490 & 58 & 58 & 310 (41) & 11 (4--26) & 30.1M \\
Nigeria & 764 & 0.140 & 0.198 & 414{,}044 & 577 & 569 & 3{,}027 (671) & 9 (4--21) & 185.1M \\
Yemen & 332 & 0.276 & 0.214 & 448{,}158 & 332 & 330 & 1{,}941 (223) & 30 (24--33) & 41.8M \\
All & 1{,}154 & 0.194 & 0.214 & 932{,}692 & 967 & 957 & 5{,}278 (935) & 18 (6--32) & 257.0M \\
\bottomrule
\end{tabular}
\end{table}

\subsection{Covariate sources, derivation, and coverage}
\label{app:subsec:covariates}
Covariates are aggregated to Admin-2 and month (Table~\ref{app:tab:covariates}), z-scored with training-row statistics, and enter at the origin and at the two previous survey rounds. SPI-3 is the 3-month rainfall total from the Climate Hazards Group InfraRed Precipitation with Station data (CHIRPS), z-scored by district and calendar month over 1981--2026. It is a simplified standardized precipitation index (SPI) without the gamma transform \citep{mckee1993spi}, and it also enters squared. The vegetation condition index (VCI) is the monthly mean normalized difference vegetation index (NDVI) from the Moderate Resolution Imaging Spectroradiometer (MODIS), rescaled to $[0,1]$ by the district's minimum and maximum over 2002--2026. It is a simplified version of the VCI of \citet{kogan1995vci}, which rescales by the extremes for the same period of the year. Both come from WFP's Admin-2 series on the Humanitarian Data Exchange (HDX). Their normalizing constants span the full record, so they use later covariate values but no target information. Fatalities from the Armed Conflict Location \& Event Data project (ACLED) are summed by district and month and transformed to $\log(1+x)$. They are then averaged over survey rounds with exponential weights (half-life two rounds). A month without a recorded event counts as zero. The food price index and its year-on-year inflation come from the World Bank Real-Time Food Prices (RTFP), which are estimated from market prices collected by WFP and others \citep{andree2021estimating}. Population is the WorldPop district total for a single year \citep{tatem2017worldpop}. Log population is an encoder input. Population also weights the threshold-weighted Bayesian inference (twBI) penalty of Eq.~(\ref{eq:twbi}) and converts prevalence into people. The encoder also receives four products of z-scores. They pair SPI-3 with log-fatalities and with inflation, and log-fatalities with inflation and with the IDP share.

Before imputation, SPI-3 and VCI are observed in 96.4\% of the 38{,}170 modelled district-months, and the food price index and inflation in 99.6\%. Missing values are filled with the district's last observed value (0.3\% of district-months), then with the province mean of the same month (3.3\% for the climate variables, 0.1\% for prices). The overall-mean fallback is never needed. Most imputed climate values belong to 30 modelled districts (15 in Nigeria, 15 in Yemen) whose place codes are missing from the HDX climate tables. All covariates are public except the survey-derived IDP share.

\begin{table}[!htbp]
\centering
\footnotesize
\setlength{\tabcolsep}{3.5pt}
\caption{Covariate sources, derivation, and coverage before imputation. Coverage is the percentage of the 38{,}170 modelled Admin-2--months with an observed value. It differs by at most 0.2 points for the forecast origins and the lags. $^{a}$A month without ACLED events counts as zero fatalities. $^{b}$Field IDP\_YN is blank in all Nigerian records from 2021 (Appendix~\ref{app:subsec:idp}). $^{c}$Log population enters the encoder. Population also weights twBI and converts prevalence into people.}
\label{app:tab:covariates}
\begin{tabular}{L{1.6cm}L{4.0cm}L{6.0cm}rrrr}
\toprule
 & & & \multicolumn{4}{c}{Observed (\%)} \\
\cmidrule(lr){4-7}
Variable & Source (resolution) & Derivation to Admin-2 and month & CMR & NGA & YEM & All \\
\midrule
SPI-3, SPI-3$^{2}$ & CHIRPS v2 rainfall \citep{funk2015chirps} (0.05$^{\circ}$, 10-day), WFP Admin-2 series & Monthly total. The 3-month total is z-scored by district and calendar month over 1981--2026 & 100.0 & 96.6 & 95.3 & 96.4 \\
VCI & MODIS C6.1 NDVI \citep{didan2021mod13q1} (250\,m, 16-day composites), WFP dekadal Admin-2 series & Monthly mean NDVI, rescaled to $[0,1]$ by the district's minimum and maximum over 2002--2026 (simplified VCI) & 100.0 & 96.6 & 95.3 & 96.4 \\
$\log(1{+}\text{fat.})$ & ACLED \citep{raleigh2010acled} (geolocated events) & Fatalities summed by district and month, $\log(1{+}x)$, exponentially weighted over survey rounds (half-life 2) & 100.0$^{a}$ & 100.0$^{a}$ & 100.0$^{a}$ & 100.0$^{a}$ \\
IDP share & Household phone survey \citep{WFP_mVAM_2016} & Share of surveyed households reporting displacement & 100.0 & 0.0$^{b}$ & 100.0 & 42.1 \\
Food price & World Bank RTFP \citep{andree2021estimating} (market, monthly) & Mean of the open, high, low, and close food price index & 100.0 & 99.3 & 100.0 & 99.6 \\
Food inflation & World Bank RTFP (market, monthly) & Year-on-year change of the food price index, as published & 100.0 & 99.3 & 100.0 & 99.6 \\
$\cos_1, \sin_1$ & Calendar & Annual harmonics of the month index & 100.0 & 100.0 & 100.0 & 100.0 \\
Population$^{c}$ & WorldPop \citep{tatem2017worldpop} (100\,m) & District total for a single year & 100.0 & 100.0 & 100.0 & 100.0 \\
\bottomrule
\end{tabular}
\end{table}

\subsection{Why Nigeria's IDP share is zero}
\label{app:subsec:idp}
The IDP share is the share of surveyed households reporting displacement, that is, internally displaced persons (IDP). Our pipeline read it from the survey field IDP\_YN, which is blank in all Nigerian records from 2021. These households were therefore coded as not displaced, and Nigeria's IDP share is zero in every modelled row. Nigeria records displacement in another field, IDPstatus. That field implies 2--11\% displaced households per year in the analysis window, but the pipeline did not read it. Only 42.1\% of district-months therefore measure displacement, and the IDP share carries no information within Nigeria. Moreover, because covariates are z-scored globally across all three countries (Table~\ref{app:tab:raw_stats}), Nigeria's constant 0.0 maps to a constant negative z-score, which acts as a country-level shift and reverses the sign of the z-score product \texttt{log-fatalities $\times$ IDP share} within Nigeria. Reading IDPstatus would require refitting every model, so we disclose the issue and leave the fix to future work (and prior to prospective deployment).

\FloatBarrier
\section{Model Specification Details}
\label{sec:app_model}

Equation~(\ref{app:eq:full}) gives BYM-N as implemented, with one relation per line. Rows are indexed by the forecast origin $t$: $Y_{dt}$ and $N_{dt}$ are the crisis count and sample size of the third subsequent survey round ($k_{d,t+3}$ and $n_{d,t+3}$), $\hat{y}_{dt}=Y_{dt}/N_{dt}$ in Eq.~(\ref{eq:twbi}), and every input on the right-hand side is known at $t$. The anchor offset $\tilde{\eta}_{d,t} = \operatorname{clip}_{[-6, 2]}(\operatorname{logit} a_{d,t})$ is clipped to $[-6, 2]$ (as is the frozen anchor), $\mathbf{L}_{d,t}$ is standardized on training rows in the linear skip, and $g_{dt}$ evaluates the probability-scale clipped anchor $\tilde{a}_{d,t} = \operatorname{logit}^{-1}(\tilde{\eta}_{d,t})$. Equation~(\ref{app:eq:priors}) gives its priors and the parameterization of its hierarchical effects, and Table~\ref{app:tab:settings} gives its fixed settings. $\mathcal{N}(m, s)$ denotes a normal distribution with mean $m$ and standard deviation $s$. Penalized complexity priors $\mathrm{PC}(U, \alpha)$ on the scale parameters satisfy $P(\sigma > U) = \alpha$. They favor simpler models unless the data support more structure. The frozen-anchor reference model uses its frozen EWMA in place of $a_{d,t}$ and has no level features $\mathbf{L}_{d,t}$.
\begin{equation}
\label{app:eq:full}
\begin{aligned}
Y_{dt} &\sim \operatorname{BetaBinomial}\bigl(N_{dt},\ \mu_{dt}\kappa_{dt},\ (1-\mu_{dt})\kappa_{dt}\bigr) \\
\operatorname{logit}(\mu_{dt}) &= \alpha_0 + \alpha_{c(d)} + \sigma_p\,\alpha_{p(d)} + g_{dt}\,s_d + \beta_{\cos}\cos\tfrac{2\pi t}{12} + \beta_{\sin}\sin\tfrac{2\pi t}{12} \\
&\qquad + f_{\mathrm{DAG}}(\mathbf{Z}_{d,t}, \mathbf{L}_{d,t}) + \boldsymbol{\beta}^{\top}\mathbf{L}_{d,t} + \tilde{\eta}_{d,t} \\
\kappa_{dt} &= \kappa_d \exp\bigl(\delta_\kappa\, e^{-(\mu_{dt}-c^{*})^2/(2\cdot 0.15^2)}\bigr) \\
g_{dt} &= 1 - \rho\, e^{-(\tilde{a}_{d,t}-c^{*})^2/(2\cdot 0.10^2)} \\
s_d &= \tau_{c(d)}\bigl(\sqrt{\lambda_{c(d)}}\,\tilde{\phi}_d + \sqrt{1-\lambda_{c(d)}}\,\theta_d\bigr) \\
\tilde{\phi}_d &= \phi_d\sqrt{s_{g(d)}} \\
p(\boldsymbol{\phi}, w_2) &\propto \operatorname{Beta}(w_2\mid 2,2)\,\mathcal{N}(\boldsymbol{\phi}\mid\mathbf{0},\mathbf{I})\,
  \exp\Bigl(-\tfrac12\textstyle\sum_{i\sim j}(\phi_i-\phi_j)^2 - \tfrac{w_2}{2}\sum_{(i,j)\in\mathcal{E}_2} s_2\,(\phi_i-\phi_j)^2 - \tfrac{(\sum_i \phi_i)^2}{2\,(0.001\,n_{\mathcal{G}})^2}\Bigr)
\end{aligned}
\end{equation}
\begin{equation}
\label{app:eq:priors}
\begin{aligned}
\alpha_0 &\sim \mathcal{N}(\operatorname{logit}\bar{y},\ 0.5) && \text{global intercept}\\
\alpha_c &= \sigma_{\alpha_c}(z_c - \bar{z}) && \text{country effects}\\
z_c &\sim \mathcal{N}(m_c,\ 1) && \text{country effects before scaling}\\
\sigma_{\alpha_c} &\sim \mathrm{PC}(1,\ 0.05) && \text{scale of the country effects}\\
\sigma_p &\sim \mathrm{PC}(1,\ 0.05) && \text{scale of the province effects}\\
\alpha_p &\sim \operatorname{ZeroSumNormal}(1) && \text{province effects (non-centered)}\\
\tau_c &\sim \mathrm{PC}(1,\ 0.05) && \text{BYM2 standard deviation, per country}\\
\operatorname{logit}\lambda_c &\sim \mathcal{N}(0,\ 0.1) && \text{BYM2 mixing parameter, per country}\\
\theta_d &\sim \mathcal{N}(0,\ 1) && \text{unstructured district effect}\\
\beta_{\cos} &\sim \mathcal{N}(0,\ 0.25) && \text{harmonic coefficient (global, origin month)}\\
\beta_{\sin} &\sim \mathcal{N}(0,\ 0.25) && \text{harmonic coefficient (global, origin month)}\\
\beta_k &\sim \mathcal{N}(0,\ 0.25) && \text{linear skip on level feature } k=1,\ldots,4\\
\log\kappa_d &= \mu_\kappa + \sigma_\kappa z_d && \text{district concentration}\\
z_d &\sim \mathcal{N}(0,\ 1) && \text{district deviation}\\
\mu_\kappa &\sim \mathcal{N}(1.6,\ 0.5) && \text{mean log concentration}\\
\sigma_\kappa &= \operatorname{softplus}(\eta) + 0.05 && \text{spread of the log concentrations}\\
\eta &\sim \mathcal{N}(-1,\ 0.5) && \text{input of the softplus}\\
\delta_\kappa &\sim \mathcal{N}(0,\ 0.5) && \text{concentration modulation near } c^{*}\\
\rho &\sim \operatorname{Beta}(2,\ 5) && \text{spatial damping near } c^{*}\\
w_2 &\sim \operatorname{Beta}(2,\ 2) && \text{factor on the unnormalized two-hop penalty (see text)}\\
W &= \tau_k W_{\mathrm{raw}} && \text{encoder weights of sub-network } k\\
W_{\mathrm{raw}} &\sim \mathcal{N}(0,\ 1) && \text{non-centered weights}\\
\mathbf{b} &= \tau_k \mathbf{b}_{\mathrm{raw}},\ \mathbf{b}_{\mathrm{raw}}\sim\mathcal{N}(0,1) && \text{hidden-layer biases (no output bias)}\\
\log\tau_k &\sim \mathcal{N}(\log 1.5,\ 0.5) && \text{weight scale per sub-network}
\end{aligned}
\end{equation}
Here $c^{*}{=}0.20$ is the crisis threshold of Sec.~\ref{subsec:full_model}. $\bar{y}{=}0.248$ is the pooled training crisis rate $\sum k/\sum n$, and $m_c$ is country $c$'s empirical logit deviation from it (Cameroon $-0.37$, Nigeria $-0.46$, Yemen $+0.36$). The province effects sum to zero over the 69 provinces of the raw panel, 62 of which have data in the analysis window. $\mathcal{E}_2$ holds the two-hop neighbor pairs, with graph Laplacian $\mathbf{Q}_2$ and scaling factor $s_2$. $s_g$ is the geometric mean of the nonzero eigenvalues of the graph Laplacian $\mathbf{Q}$ on connected component $g$ of the adjacency graph (1 for isolated districts). The prior on $\boldsymbol{\phi}$ is a soft version of the intrinsic conditional autoregressive (ICAR) prior. This $s_g$ (3.8--4.6) is not the generalized-variance scaling of \citet{riebler2016intuitive} (2.0--2.4 on our components), though combined with the $\mathbf{I}$ term it yields a marginal variance close to one. The prior has precision $\mathbf{I}+\mathbf{Q}$, plus the two-hop term, and a soft global sum-to-zero penalty $\sum_i\phi_i\sim\mathcal{N}(0,(0.001\,n_{\mathcal{G}})^2)$ with $n_{\mathcal{G}}{=}1{,}154$ (SD 0.001 for the mean of $\boldsymbol{\phi}$). It is therefore a proper Gaussian Markov random field, not an intrinsic one with one sum-to-zero constraint per component. Moreover, the two-hop term enters without its $w_2$-dependent normalizer $|\mathbf{I}+\mathbf{Q}+w_2 s_2 \mathbf{Q}_2|^{1/2}$, so the implied prior of $w_2$ concentrates near zero (mean $\approx 1.2\times 10^{-4}$ on our graph, $s_2\approx 11.8$). The two-hop smoothing is therefore negligible, consistent with Table~\ref{app:tab:crisis}, and the scaled marginal variance of $\tilde{\phi}_d$ is about 0.90 (it would be about 0.08 at $w_2{=}0.5$). The ICAR$(\mathbf{W})$ of Sec.~\ref{subsec:spatial} refers to this implementation. With $\operatorname{logit}\lambda_c \sim \mathcal{N}(0, 0.1)$, the mixing parameter is effectively fixed near 0.5, with 95\% prior mass in $[0.45, 0.55]$. This is not the PC prior of \citet{riebler2016intuitive}. Because the anchor already carries each district's level, centering $\alpha_0$ at $\operatorname{logit}\bar{y}$ shifts the prior predictive by about $-1.1$ logits. The posterior absorbs this through $\alpha_0$ and the country effects, but a zero-centered $\alpha_0$ would be cleaner. The twBI penalty of Eq.~(\ref{eq:twbi}) acts on the posterior, not on the linear predictor (Appendix~\ref{app:subsec:crisis}). In the frozen-anchor posterior, the median district $\kappa_d$ is about 10.3 (5th--95th percentiles 3.3--21.5), $\kappa_{dt}$ has a median of 40.8 on test rows, and $\delta_\kappa$ is about 1.97 (90\% interval 1.84--2.08); for the selected BYM-N, the median $\kappa_{dt}$ on test rows is 67.2. In the encoder, $W_{\mathrm{raw}}$ has no $1/\sqrt{d_{\mathrm{in}}}$ fan-in scaling, and $\tau_k$ multiplies both hidden and output weights (scaling sub-network $k$'s ReLU output as $\tau_k^2$).

\begin{table}[!htbp]
\centering
\footnotesize
\caption{Settings of the selected BYM-N. The constants of the crisis components ($c^{*}$, the slopes, the margin, and the bandwidths) are fixed in the code and identical across configurations, ablations, and windows. The half-life $h$ and the crisis weight $\lambda_{\mathrm{tw}}$ vary across the candidates of Table~\ref{app:tab:selection}, and $k_{\mathrm{sae}}$ is fitted.}
\label{app:tab:settings}
\begin{tabular}{ll@{\hspace{1.5em}}ll}
\toprule
Setting & Value & Setting & Value \\
\midrule
Crisis threshold $c^{*}$ & 0.20 & Anchor half-life $h$ & 2 survey rounds \\
Crisis weight $\lambda_{\mathrm{tw}}$ & 5 & Anchor prior weight $k_{\mathrm{sae}}$ & ${\approx}56$ households (fitted) \\
Slope of $\psi$ & 20 & Encoder & 3 sub-networks, width 64, ReLU \\
Slope of the gate $\gamma$ & 50 & SVI guide & AutoLowRankMultivariateNormal \\
Margin of the gate $\gamma$ & 5pp & Optimizer & Adam, learning rate $10^{-3}$ \\
Bandwidth in $\kappa_{dt}$ & 0.15 & SVI steps & 10{,}000 \\
Bandwidth in $g_{dt}$ & 0.10 & ELBO particles & 4, full batch \\
 & & Posterior draws of $\mu$ & 4{,}000, summarized as 19 quantiles \\
 & & Inference seed & 42, plus four more (Appendix~\ref{app:subsec:seeds}) \\
\bottomrule
\end{tabular}
\end{table}

\subsection{Crisis-sensitive components}
\label{app:subsec:crisis}
Let $\hat{y}_{dt} = Y_{dt}/N_{dt}$ be the observed target prevalence and $\mathcal{D}_{\mathrm{train}}$ the training rows. All BYM models (BYM-N, BYM-0, and BYM-L) include three threshold-sensitive components near $c^{*}{=}0.20$ plus a threshold-independent two-hop ICAR penalty.
\begin{itemize}
\item \textbf{Threshold-weighted Bayesian inference (twBI).} Following generalized Bayesian updating \citep{bissiri2016general}, the log-likelihood is penalized as in Eq.~(\ref{eq:twbi}), with $\lambda_{\mathrm{tw}}{=}5$ and
\begin{equation*}
\begin{aligned}
\psi(x) &= \log(1+e^{20x})/20 \\
\gamma(\hat{y}) &= \operatorname{sigmoid}\bigl(50(\hat{y}-c^{*}+0.05)\bigr)
\end{aligned}
\end{equation*}
$\psi$ smoothly approximates $\max(x, 0)$ ($\psi(0)=\ln 2/20\approx 0.035$), so the penalty acts mainly on under-prediction. The gate $\gamma$ switches the penalty on within 5pp of $c^{*}$ or above. The weight $\omega_{dt}$ is the district population divided by the mean population over all training rows. The penalty applies to training rows only, and $\lambda_{\mathrm{tw}}{=}0$ recovers the standard posterior. $\omega_{dt}$ is not scaled by $n_{dt}$, so small samples from populous districts carry large weight when $\hat{y}_{dt}$ is near $c^{*}$.
\item \textbf{Concentration modulation.} Each district has its own $\kappa_d$ under the hierarchical log-normal prior of Eq.~(\ref{app:eq:priors}), and $\kappa_{dt}$ follows Eq.~(\ref{app:eq:full}). In the frozen-anchor posterior, $\delta_\kappa\approx1.97>0$, so the concentration rises by up to about $7\times$ near $c^{*}$. The predictive distribution is therefore tighter there, not wider.
\item \textbf{Spatial damping.} The spatial effect enters as $g_{dt}\,s_d$, which reduces spatial smoothing where the anchor is near $c^{*}$. In the frozen-anchor reference model, the anchor is the frozen EWMA.
\item \textbf{Second-order ICAR.} The ICAR prior adds the two-hop penalty $-\tfrac{w_2}{2}\sum_{(i,j)\in\mathcal{E}_2} s_2\,(\phi_i-\phi_j)^2$.
\end{itemize}
Log population is a covariate (an encoder input), not a crisis component. BYM-N and BYM-L use it, and BYM-0 does not. Appendix~\ref{app:subsec:crisis_ablation} reports the effect of each component.

\subsection{Temporal components, inference, and comparators as implemented}
\label{app:subsec:impl}

\paragraph{Horizon and baseline.} The target of origin $t$ is the district's third subsequent survey round. It falls exactly three calendar months later for 88.0\% of test rows. The raw panel has no zero-count rows and 3{,}866 gaps longer than a month (1{,}788 in the modelled panel). The change baseline $y_{d,t-3}$ is the three-round-ahead target of the district's forecast origin three calendar months earlier. Each outcome is thus compared with the value that the model would have been scored on three months before. The baseline equals the origin-month observation for 93.2\% of evaluated rows. For the other 6.8\% (359 rows), it is a later observation, one to five months after the origin. Test rows without such an origin are excluded from the cohort.

\paragraph{Anchor and look-ahead.} In the frozen-anchor reference model, the offset is an EWMA (half-life six rounds) of training outcomes lagged one round behind the target, clipped to $[-6, 2]$ on the logit scale. Districts without history fall back to the global mean. For training rows, the offset therefore averages outcomes up to two rounds after the origin, and for test rows it is frozen at its last training value. The small-area anchor of BYM-N is computed for every row from observations up to the origin, so the anchor itself does not look ahead. The last training targets still lie up to two rounds after the first test origin (two months for 869 of 966 districts). This creates a look-ahead overlap for test months 1--2 through the fitted parameters. On test months 3--6 only ($N{=}3{,}446$, of which 40 rows follow survey gaps that extend the overlap), BYM-N has F1 42.2\% [38.6, 45.6] and MPSS 0.435, ahead of BYM-0 (41.5\%) and EWMA-S (39.3\%), so the conclusions are unchanged (Table~\ref{app:tab:robust}).

\paragraph{Encoder inputs.} NN1 maps SPI-3, SPI-3$^2$, VCI, and their two lags (9 inputs) to a two-dimensional embedding $\mathbf{C}$. NN2 maps $\mathbf{C}$, the food price, inflation, and their two lags (6 inputs) to a two-dimensional embedding $\mathbf{E}$. NN3 maps $\mathbf{C}$, $\mathbf{E}$, log-fatalities and the IDP share with two lags (6 inputs), log population, the four interactions, six prevalence lags, and the four level features $\mathbf{L}_{d,t}$ to $f_{\mathrm{DAG}}$. Each sub-network has one hidden layer of width 64 with ReLU activation, non-centered weights, and no output bias. The six target prevalence lags are raw survey shares $k/n$ at the origin and previous five survey rounds; missing early-round lags are filled with zero before training-row z-scoring. The harmonics do not enter the encoder. BYM-0 has no covariates, lags, or level features, but it keeps the anchor.

\paragraph{Adjacency.} The graph is first-order geoBoundaries contiguity within each country. It has 1{,}154 nodes, 3{,}296 edges (mean degree 5.7, maximum 17), and six connected components, including two isolated districts, and no cross-border edges. It includes 187 districts that are not modelled (197 not evaluated). The second-order penalty uses the two-hop pairs of the same graph.

\paragraph{Inference.} The AutoLowRankMultivariateNormal guide uses NumPyro's default rank, $\operatorname{round}(\sqrt{D})$ for $D$ latent parameters, and is initialized at the prior median with scale 0.5. Adam runs with a constant learning rate of $10^{-3}$ for 10{,}000 steps, with 4 evidence-lower-bound (ELBO) particles and full batches. We draw 4{,}000 samples of the latent $\mu$. The Beta-Binomial posterior predictive of the count uses the realized $n$ and $\kappa_{dt}$. Appendix~\ref{app:subsec:ranking} gives AP without the realized $n$, and Appendix~\ref{sec:app_repro} the compute.

\paragraph{BYM variants and EWMA-S.} BYM-L replaces $f_{\mathrm{DAG}}$ with a linear term $\mathbf{Z}\boldsymbol{\beta}$ on the same 32 inputs plus $\mathbf{L}_{d,t}$ (without the separate linear skip). Its coefficients have an R2D2-M2 shrinkage prior \citep{aguilar2023intuitive}, placing $R^2\sim\operatorname{Beta}(2, 8)$ on total variance explained, $\tau^2=R^2/(1-R^2)$, a flat symmetric $\boldsymbol{\phi}\sim\operatorname{Dirichlet}(\mathbf{1}_{36})$ allocation, and $\beta_j = \sqrt{\phi_j\tau^2}\,z_j$ with $z_j\sim\mathcal{N}(0, 1)$. BYM-0 and BYM-L keep the crisis components. IID-0 and IID-N are BYM-0 and BYM-N with $s_d=\tau_c\theta_d$, without adjacency or ICAR penalties. All their other components, including damping, are kept. EWMA-S is a Beta-Binomial GLM,
\begin{equation}
\label{app:eq:ewmas}
\operatorname{logit}\mu_{dt} = \operatorname{logit}p^{\mathrm{EWMA}}_{d,t} + \alpha_{c(d)} + \beta_{\cos}\cos\tfrac{2\pi t}{12} + \beta_{\sin}\sin\tfrac{2\pi t}{12},
\end{equation}
with a country-level concentration, fitted by penalized maximum likelihood with weak normal priors. It has no covariates, spatial effects, or crisis components. $p^{\mathrm{EWMA}}_{d,t}$ is the district's own EWMA of observed shares up to the origin, updated at every origin. Its half-life is six rounds, which gave a higher validation F1 and AP than two rounds.

\paragraph{BayesNF, LightGBM, and Historical.} BayesNF is \texttt{BayesianNeuralFieldVI} with a normal likelihood on prevalence. Its inputs are the time index, latitude and longitude, the 32 inputs, the harmonics, and the four level features. It runs for 1{,}000 epochs with learning rate $10^{-3}$, an ensemble of 4 with 250 posterior samples each, and mini-batches of 1{,}024. We keep 1{,}000 draws of the network mean, without observation noise. LightGBM uses the 32 inputs, the harmonics, the level features, and district and country codes (as integers), with target $k/n$. Its hyperparameters come from a randomized search (50 draws, unshuffled 3-fold cross-validation, root mean squared error). It then fits 19 quantile models, whose predictions are sorted. For both models, the level features use half-life six. For BayesNF, half-life six beat half-life two on the validation windows where both finished. For LightGBM, half-life six gave the higher validation F1 (36.7 vs.\ 35.0\%), while half-life two led on validation AP and MP. In single-origin TimesFM runs, the two half-lives were nearly identical (F1 38.3 vs.\ 38.2\%, AP 0.312 for both). Historical forecasts the median of the district's monthly training shares, with quantiles from 500 bootstrap draws of its monthly values. Its posterior-mean rows in Table~\ref{app:tab:pop} use the training mean.

\paragraph{TimesFM.} We use zero-shot TimesFM 1.0 (200M parameters). Like the other models, it forecasts each test row three rounds ahead from that row's own origin. Its context is the district's observed shares from the start of its window up to the origin, mapped via the empirical logit $\log\bigl((k+0.5)/(n-k+0.5)\bigr)$ (finite at $k{=}0$ and $k{=}n$) without padding. Covariates follow the direct-forecast alignment, which pairs the target of row $r$ with the origin covariates of row $r$. The linear covariate model of TimesFM's ``xreg + timesfm'' mode is fitted once on the training rows of all districts and then frozen. Its covariates include the level features, with half-life six. TimesFM forecasts the residual series, and the forecast adds the covariate term to TimesFM's nine decile heads ($q_{0.10}$--$q_{0.90}$), draws pseudo-samples by piecewise-linear inverse-CDF interpolation (\texttt{np.interp}) mapped back with the inverse logit, and summarizes them into 19 quantiles ($q_{0.05}$--$q_{0.95}$). Two analyses use a single-origin TimesFM protocol, which forecasts all six test rows of a district from its last training origin. They are the spatial holdout of the frozen-anchor reference model (on the probability and the logit scale) and the TimesFM row of Table~\ref{app:tab:selection}. Appendix~\ref{app:subsec:country} compares the two protocols in Cameroon.

\FloatBarrier
\section{Domain-Inspired DAG}
\label{sec:app_dag}

The domain-informed pathways of the encoder (Sec.~\ref{subsec:dag_bnn}) follow a domain-inspired directed acyclic graph (DAG) over four groups of variables, namely Climate (C), Conflict (K), Economics (E), and Food Crisis (Y). The edges summarize mechanisms described in the food-security literature, such as the conflict, weather, and economic drivers tracked by the Global Report on Food Crises \citep{fsin_gnafc_grfc_2025}. They were agreed with WFP analysts. The graph is a modular design prior for the encoder. It was not learned from data and was not tested, and we claim no causal effects. The pathways that it encodes are summarized below.
\begin{itemize}
\item \textbf{Climate $\rightarrow$ Economics.} Climate shocks such as droughts and floods can reduce agricultural yields. Lower yields can lower rural incomes and wages and raise staple food prices.
\item \textbf{Climate $\rightarrow$ Conflict.} Competition over scarce water, arable land, or pasture can heighten local tensions, and it is associated with more conflict fatalities in some settings.
\item \textbf{Climate $\rightarrow$ Food Crisis.} Sudden-onset disasters can destroy food stocks and infrastructure. This can raise food insecurity beyond any path through prices or conflict.
\item \textbf{Conflict $\rightarrow$ Economics.} Armed conflict can destroy capital, fragment markets, and weaken currencies.
\item \textbf{Conflict $\rightarrow$ Food Crisis.} Conflict can lead to acute food insecurity by displacing people, damaging food systems, and restricting humanitarian access.
\item \textbf{Economics $\rightarrow$ Food Crisis.} Even when food is available, shocks such as high inflation or a currency collapse can make adequate diets unaffordable.
\end{itemize}

\paragraph{Feedback and acyclicity.} Food crises can also feed back into conflict and markets, for example when food insecurity fuels unrest or raises prices. Drawn without time indices, such feedback would create cycles. In the forecasting problem, however, every input is measured at or before the origin $t$, and the outcome three survey rounds later. The relevant graph is therefore indexed by time. Feedback acts only forward in time ($Y_s \to K_t$ and $Y_s \to E_t$ for $s<t$), so the time-indexed graph is acyclic. Lagged prevalence enters as an input alongside the drivers.

\paragraph{Mapping to the network.} NN1 maps the climate inputs to an embedding $\mathbf{C}$. NN2 maps $\mathbf{C}$ and the economic inputs to an embedding $\mathbf{E}$, which encodes the Climate $\to$ Economics edge. NN3 combines $\mathbf{C}$, $\mathbf{E}$, the conflict inputs, log population, the four interactions, the prevalence lags, and the level features $\mathbf{L}_{d,t}$ into $f_{\mathrm{DAG}}$. This corresponds to the edges into Food Crisis. The level features also enter directly through the linear skip $\boldsymbol{\beta}^{\top}\mathbf{L}_{d,t}$, next to the small-area anchor $\operatorname{logit} a_{d,t}$. Conflict enters only NN3. No sub-network is dedicated to the Climate $\to$ Conflict or Conflict $\to$ Economics edges. They are represented only implicitly, through NN3's joint inputs and interaction terms. Appendix~\ref{app:subsec:encoder} reports what the encoder adds to the forecasts.

\section{Additional Results}
\label{sec:app_results}

Unless stated otherwise, results refer to the evaluation cohort ($N{=}5{,}278$) at $\theta{=}15$pp, with the intervals and significance rule of Appendix~\ref{sec:app_protocol}.

\subsection{Full results}
\label{app:subsec:full}
Table~\ref{app:tab:full} reports all models, including the ablations, the variants with independent district effects, and EWMA-S, with precision, recall, and the share of district-months flagged. Across thresholds from 0 to 20pp (21 values), BYM-N's F1 point estimate exceeds those of BayesNF, TimesFM, LightGBM, and Historical at 19 thresholds. BayesNF is higher at 7 and 8pp. Of the 84 paired comparisons, 77 are significant under the one-sided rule of Appendix~\ref{sec:app_protocol}. The exceptions are LightGBM at 3pp and BayesNF at 4, 5, 7, 8, 9, and 10pp. Against EWMA-S, BYM-N's F1 is significantly higher at every threshold except 3 and 4pp. LightGBM is the most conservative model. It flags 7.3\% of district-months with high precision (44.3\%) but low recall (18.3\%), and it misses 1.7 times as many people per 100k as BYM-N.

\begin{table}[!htbp]
\centering
\footnotesize
\setlength{\tabcolsep}{3.3pt}
\caption{All models on the evaluation cohort ($N{=}5{,}278$, 957 districts, 935 events, $\theta{=}15$pp), with 95\% intervals. PR-AUC is the trapezoidal latent-quantile summary (Appendix~\ref{app:subsec:ranking}), and AP is the step-wise average precision of Table~\ref{tab:results}. MP is per 100k with the posterior median. Alerts is the share of district-months with a median-trigger alert. IID-0 and IID-N replace the BYM2 effect with independent district effects. Best value in each of the columns F1 to MPSS in \textbf{bold}.}
\label{app:tab:full}
\begin{tabular}{lcccccrrr}
\toprule
Model & F1\% $\uparrow$ & PR-AUC $\uparrow$ & AP $\uparrow$ & MP $\downarrow$ & MPSS $\uparrow$ & Prec.\% & Rec.\% & Alerts\% \\
\midrule
BYM-N (proposed) & \textbf{43.3} \appci{40.6, 46.1} & 0.452 & 0.399 \appci{0.367, 0.436} & 4{,}630 \appci{4{,}105, 5{,}237} & 0.440 & 38.1 & 50.2 & 23.3 \\
\quad BYM-0 (no covariates) & 41.9 \appci{39.1, 44.7} & 0.450 & 0.399 \appci{0.368, 0.434} & 4{,}428 \appci{3{,}937, 4{,}993} & 0.464 & 37.2 & 47.9 & 22.8 \\
\quad BYM-L (linear covariates) & 39.5 \appci{36.5, 42.6} & 0.431 & 0.399 \appci{0.369, 0.433} & 5{,}977 \appci{5{,}356, 6{,}673} & 0.277 & 43.1 & 36.5 & 15.0 \\
\quad IID-0 (BYM-0, no adjacency) & 41.8 \appci{39.1, 44.5} & 0.450 & 0.394 \appci{0.363, 0.429} & \textbf{4{,}400} \appci{3{,}903, 4{,}960} & \textbf{0.468} & 37.0 & 48.0 & 23.0 \\
\quad IID-N (BYM-N, no adjacency) & 43.2 \appci{40.5, 46.0} & \textbf{0.455} & 0.395 \appci{0.364, 0.432} & 4{,}627 \appci{4{,}097, 5{,}230} & 0.440 & 37.6 & 50.8 & 23.9 \\
\midrule
BayesNF & 39.1 \appci{36.0, 42.1} & 0.436 & \textbf{0.409} \appci{0.376, 0.445} & 6{,}675 \appci{6{,}012, 7{,}388} & 0.193 & 43.0 & 35.8 & 14.8 \\
TimesFM & 33.6 \appci{30.3, 36.6} & 0.344 & 0.339 \appci{0.310, 0.373} & 6{,}996 \appci{6{,}341, 7{,}713} & 0.154 & 40.5 & 28.7 & 12.5 \\
LightGBM & 25.9 \appci{22.4, 29.2} & 0.377 & 0.377 \appci{0.347, 0.411} & 7{,}858 \appci{7{,}147, 8{,}617} & 0.050 & 44.3 & 18.3 & 7.3 \\
EWMA-S (own-EWMA recency) & 41.0 \appci{38.3, 43.9} & 0.381 & 0.371 \appci{0.342, 0.407} & 5{,}768 \appci{5{,}167, 6{,}449} & 0.302 & 39.4 & 42.8 & 19.2 \\
Historical & 31.4 \appci{28.2, 34.6} & 0.332 & 0.330 \appci{0.302, 0.363} & 8{,}268 \appci{7{,}455, 9{,}141} & 0 (ref.) & 37.4 & 27.1 & 12.8 \\
\bottomrule
\end{tabular}
\end{table}

\subsection{Neural encoder ablation}
\label{app:subsec:encoder}
BYM-0 removes the encoder, covariates, lags, and level features, and BYM-L replaces the encoder with linear terms on the same inputs. Both keep every other component of BYM-N. Table~\ref{app:tab:diffs} gives the paired differences.

\paragraph{The encoder and linear skip raise F1 but miss more people.} BYM-N beats BYM-0 on F1 ($+1.4$pp [0.1, 2.8]), with similar PR-AUC ($+0.001$ [$-0.008$, 0.011]) and AP. However, it misses 202 [122, 287] more people per 100k and over-predicts 644 [396, 873] fewer. Candidate gG feeds $\mathbf{L}_{d,t}$ into NN3 but has no linear skip. Its F1 (41.7\%) and AP (0.395) are close to BYM-0's (41.9\%, 0.399) (Table~\ref{app:tab:selection}). The F1 gain over BYM-0 therefore comes mainly from the four-parameter linear skip $\boldsymbol{\beta}^{\top}\mathbf{L}_{d,t}$, not from nonlinear covariate effects. BYM-0 with the same skip was not tested. Pooled over the four windows, BYM-N has $+0.7$pp [0.0, 1.4] F1 and $+0.011$ [0.006, 0.015] AP over BYM-0 but misses 316 more people per 100k (Appendix~\ref{app:subsec:rolling}). With a whole country left out of fitting, it misses 734 [539, 923] fewer people per 100k than BYM-0. Under 5-fold spatial holdout in the selected configuration, BYM-0 misses 26--151 fewer (Appendix~\ref{app:subsec:spatial}).

\paragraph{Linear covariates depend on the window.} In the test window, BYM-L is worse than both on F1, PR-AUC, and MP. Its MPSS is 0.277, against 0.464 for BYM-0, and BYM-N leads it by $+3.8$pp [1.9, 5.9] in F1 and $+0.020$ [0.008, 0.032] in PR-AUC. In the earlier windows, however, BYM-L has the highest F1 (41.2, 48.0, and 49.4\%, against 41.2, 46.7, and 48.3\% for BYM-N). We therefore do not conclude that linear covariate terms harm detection in general.

\paragraph{Ablation ladder.} The recency anchor with harmonics (EWMA-S) accounts for 9.6pp [7.2, 12.3] of BYM-N's 11.9pp F1 gain over Historical. It also accounts for 2{,}500 of BYM-N's 3{,}638 fewer missed people per 100k. The small-area anchor with pooling and the crisis components (IID-0 vs.\ EWMA-S) adds 0.8pp [$-1.3$, 2.9] F1 and 0.022 [0.004, 0.041] AP. It cuts MP by 1{,}368 per 100k, at the cost of 3{,}824 more over-predicted. Static adjacency adds little, with or without the encoder. BYM-0 and IID-0 differ by $+0.1$pp in F1 and $+0.005$ in AP, and BYM-0 misses 27 more people per 100k. BYM-N and IID-N differ by $+0.1$pp and $+0.004$, with no difference in MP. For districts withheld from fitting, static adjacency also adds little in the frozen-anchor reference model (Appendix~\ref{app:subsec:spatial}). Sharing current levels, in contrast, raises their AP (Table~\ref{app:tab:spatial_sel}).

\begin{table}[!htbp]
\centering
\scriptsize
\setlength{\tabcolsep}{3pt}
\caption{Paired differences at $\theta{=}15$pp, always the first minus the second model, with 95\% intervals. Positive $\Delta$F1 and $\Delta$AP favor the first model. Negative $\Delta$MP and $\Delta$EP mean that the first model misses or over-predicts fewer people (per 100k). IID variants replace the BYM2 effect with independent district effects, and frozen anchor is frozen-anchor BYM-N.}
\label{app:tab:diffs}
\begin{tabular}{llcccc}
\toprule
Comparison & What it isolates & $\Delta$F1 (pp) & $\Delta$AP & $\Delta$MP/100k & $\Delta$EP/100k \\
\midrule
\multicolumn{6}{l}{\textit{Ablation ladder}} \\
EWMA-S $-$ Historical & recency anchor and harmonics & 9.6 \appci{7.2, 12.3} & 0.042 \appci{0.022, 0.062} & $-$2{,}500 \appci{$-$2{,}846, $-$2{,}195} & 3{,}226 \appci{2{,}873, 3{,}577} \\
IID-0 $-$ EWMA-S & small-area anchor, pooling, crisis components & 0.8 \appci{$-$1.3, 2.9} & 0.022 \appci{0.004, 0.041} & $-$1{,}368 \appci{$-$1{,}587, $-$1{,}170} & 3{,}824 \appci{3{,}021, 4{,}857} \\
BYM-0 $-$ IID-0 & adjacency (BYM2 vs.\ IID), no encoder & 0.1 \appci{$-$0.4, 0.6} & 0.005 \appci{0.000, 0.009} & 27 \appci{5, 52} & $-$325 \appci{$-$536, $-$164} \\
BYM-N $-$ BYM-0 & encoder, covariates, lags, level features & 1.4 \appci{0.1, 2.8} & 0.001 \appci{$-$0.009, 0.011} & 202 \appci{122, 287} & $-$644 \appci{$-$873, $-$396} \\
BYM-N $-$ IID-N & adjacency, with encoder & 0.1 \appci{$-$0.7, 0.8} & 0.004 \appci{0.000, 0.007} & 3 \appci{$-$21, 31} & $-$258 \appci{$-$419, $-$128} \\
BYM-N $-$ BYM-L & neural vs.\ linear encoder & 3.8 \appci{1.9, 5.9} & 0.000 \appci{$-$0.011, 0.011} & $-$1{,}347 \appci{$-$1{,}486, $-$1{,}219} & 3{,}368 \appci{3{,}031, 3{,}741} \\
BYM-N $-$ frozen anchor & small-area anchor, level features & 1.3 \appci{$-$0.4, 2.8} & 0.028 \appci{0.015, 0.043} & 64 \appci{$-$42, 170} & $-$864 \appci{$-$1{,}356, $-$265} \\
BYM-N $-$ EWMA-S & all components beyond the recency anchor & 2.3 \appci{0.4, 4.3} & 0.028 \appci{0.011, 0.043} & $-$1{,}138 \appci{$-$1{,}318, $-$973} & 2{,}856 \appci{2{,}254, 3{,}598} \\
\midrule
\multicolumn{6}{l}{\textit{BYM-N against the comparators}} \\
BYM-N $-$ BayesNF & & 4.2 \appci{2.1, 6.5} & $-$0.010 \appci{$-$0.025, 0.005} & $-$2{,}045 \appci{$-$2{,}296, $-$1{,}805} & 4{,}769 \appci{4{,}103, 5{,}555} \\
BYM-N $-$ TimesFM & & 9.7 \appci{6.8, 12.7} & 0.060 \appci{0.033, 0.089} & $-$2{,}366 \appci{$-$2{,}625, $-$2{,}121} & 4{,}886 \appci{4{,}191, 5{,}659} \\
BYM-N $-$ LightGBM & & 17.4 \appci{14.3, 20.7} & 0.022 \appci{$-$0.002, 0.045} & $-$3{,}228 \appci{$-$3{,}533, $-$2{,}943} & 6{,}488 \appci{5{,}810, 7{,}290} \\
BYM-N $-$ Historical & full model & 11.9 \appci{9.1, 14.8} & 0.069 \appci{0.047, 0.094} & $-$3{,}638 \appci{$-$4{,}102, $-$3{,}232} & 6{,}082 \appci{5{,}425, 6{,}848} \\
\bottomrule
\end{tabular}
\end{table}

\subsection{Crisis-sensitive component ablations}
\label{app:subsec:crisis_ablation}
To measure the crisis-sensitive components (Appendix~\ref{app:subsec:crisis}), we fit frozen-anchor BYM-N without any of them and without log population. We then add each one alone (Table~\ref{app:tab:crisis}). All other settings are those of the frozen-anchor reference model. twBI accounts for most of their effect. On its own, it raises the gap in missed people to Historical from 5.8 to 9.0M and recall from 45\% to 55\%. The cost is about three points of precision and more over-prediction (EP 11{,}621 vs.\ 8{,}281 per 100k). The other components and log population have little effect alone, but together they add about 0.5M on top of twBI (9.5 vs.\ 9.0M). Removing the harmonics worsens F1, PR-AUC, and MP but lowers EP (7{,}990 vs.\ 8{,}281). Without any crisis component, frozen-anchor BYM-N still has a higher F1 and PR-AUC and a lower MP than BayesNF, TimesFM, LightGBM, and Historical (point estimates). Its deterioration probabilities are also better calibrated than with all components (expected calibration error 0.095 vs.\ 0.152). Among the small-area candidates with half-life 2 and no linear skip, raising $\lambda_{\mathrm{tw}}$ from 0 to 2 to 5 (gJ, gH, gG) moves F1 from 40.7 to 41.0 to 41.7\%. MP falls from 6{,}005 to 5{,}370 to 4{,}495 per 100k, and EP rises from 7{,}614 to 8{,}953 to 11{,}879, while AP falls from 0.419 to 0.412 to 0.395. Adding the linear skip at $\lambda_{\mathrm{tw}}{=}2$ (gM) and 5 (gK) raises F1 to 41.9 and 43.3\% (MP 5{,}508 and 4{,}630, AP 0.417 and 0.399).

\begin{table}[!htbp]
\centering
\footnotesize
\setlength{\tabcolsep}{4pt}
\caption{Crisis-sensitive components in the frozen-anchor reference model ($\theta{=}15$pp, 95\% intervals). The base is frozen-anchor BYM-N without the four crisis components and without log population, which is a covariate, not a crisis component. Each indented row adds one of them to the base, or removes the harmonics from it. The gap is the reduction in missed people relative to Historical, in millions per average holdout month. MP, EP, and the gap use the posterior median.}
\label{app:tab:crisis}
\begin{tabular}{lccrcrrr}
\toprule
Variant & F1\% & PR-AUC & MP/100k & Gap (M) & EP/100k & Prec.\% & Rec.\% \\
\midrule
No crisis components, no log population & 40.7 \appci{38.0, 43.6} & 0.437 & 6{,}002 & 5.82 \appci{5.12, 6.59} & 8{,}281 & 37.0 & 45.3 \\
\quad + twBI penalty ($\lambda_{\mathrm{tw}}{=}5$) & 41.9 \appci{39.3, 44.6} & 0.461 & 4{,}748 & 9.05 \appci{8.12, 10.10} & 11{,}621 & 33.8 & 55.2 \\
\quad + concentration modulation & 40.5 \appci{37.8, 43.4} & 0.436 & 6{,}002 & 5.82 \appci{5.13, 6.60} & 8{,}284 & 36.9 & 44.9 \\
\quad + spatial damping & 40.9 \appci{38.1, 43.7} & 0.437 & 5{,}989 & 5.86 \appci{5.15, 6.63} & 8{,}280 & 37.3 & 45.1 \\
\quad + second-order ICAR & 40.6 \appci{37.9, 43.4} & 0.436 & 5{,}999 & 5.83 \appci{5.13, 6.60} & 8{,}273 & 36.9 & 45.1 \\
\quad + log population (covariate) & 40.9 \appci{38.3, 43.8} & 0.436 & 6{,}011 & 5.80 \appci{5.10, 6.57} & 8{,}262 & 37.1 & 45.7 \\
\quad $-$ harmonics & 39.6 \appci{36.8, 42.6} & 0.433 & 6{,}165 & 5.40 \appci{4.72, 6.17} & 7{,}990 & 36.6 & 43.2 \\
\midrule
All components (frozen-anchor BYM-N) & 42.0 \appci{39.5, 44.6} & 0.465 & 4{,}566 & 9.51 \appci{8.53, 10.60} & 12{,}229 & 33.6 & 56.0 \\
\bottomrule
\end{tabular}
\end{table}

\subsection{Seed variability}
\label{app:subsec:seeds}
We refitted BYM-N with four more inference seeds. Across the five seeds, its F1 ranges from 43.04 to 43.55\%, its AP from 0.398 to 0.400, and its MP from 4{,}618 to 4{,}660 per 100k. These changes are small compared with the bootstrap intervals. BYM-0 and BYM-L use the canonical seed only.

\subsection{Rolling-origin evaluation}
\label{app:subsec:rolling}
The three earlier windows served to select the configuration (Appendix~\ref{sec:app_anchor}), so comparisons on them are not independent of the selection. Table~\ref{app:tab:rolling} reports all models on the test window and the three earlier windows. BYM-N has a higher F1 than every comparator and baseline in each window. The strongest of them in the earlier windows are EWMA-S (38.4\%), TimesFM (42.6\%), and BayesNF (47.3\%). Pooled over the four windows ($N{=}20{,}825$, 3{,}827 events), BYM-N's F1 is 44.8\% [43.2, 46.3]. The comparators and baselines reach 41.8\% (BayesNF), 39.8\% (TimesFM), 39.2\% (EWMA-S), 34.2\% (LightGBM), and 29.6\% (Historical), and BYM-N leads EWMA-S by $+5.5$pp [4.3, 6.8]. BYM-N misses 4{,}386 people per 100k, fewer than every comparator and baseline but more than BYM-0 (4{,}070). BayesNF has the highest pooled AP (0.495, against 0.467 for BYM-N). Within the BYM family, BYM-L has the highest F1 in each earlier window and ties BYM-N at 41.2\% in the window shifted back 6 months. Pooled, BYM-N and BYM-L differ by $+0.1$pp [$-0.6$, 0.9] in F1, and BYM-N misses 103 [68, 141] fewer people per 100k. The level of every metric varies across windows (Historical's F1 ranges from 22.8 to 32.4\%), so single-window comparisons should be read with care.

\begin{table}[!htbp]
\centering
\scriptsize
\setlength{\tabcolsep}{3pt}
\caption{Rolling-origin evaluation ($\theta{=}15$pp). In the three earlier windows, each district's six-month test window is shifted back by 6, 12, or 18 months, and all models are refit on earlier data. Pooled combines the four windows, with the district-block bootstrap. The windows have 5{,}278 (935 events), 5{,}495 (883), 4{,}730 (855), and 5{,}322 (1{,}154) rows, and the pool 20{,}825 (3{,}827). MP is per 100k with the posterior median. Best value per column and metric in \textbf{bold}. BYM-0 and BYM-L are ablations. TimesFM forecasts each row from its own origin in every window.}
\label{app:tab:rolling}
\begin{tabular}{l*{15}{r}}
\toprule
 & \multicolumn{5}{c}{F1\%} & \multicolumn{5}{c}{AP} & \multicolumn{5}{c}{MP/100k} \\
\cmidrule(lr){2-6}\cmidrule(lr){7-11}\cmidrule(lr){12-16}
Model & Test & $-6$ & $-12$ & $-18$ & Pooled & Test & $-6$ & $-12$ & $-18$ & Pooled & Test & $-6$ & $-12$ & $-18$ & Pooled \\
\midrule
BYM-N & \textbf{43.3} & \textbf{41.2} & 46.7 & 48.3 & \textbf{44.8} & 0.399 & 0.403 & 0.527 & \textbf{0.598} & 0.467 & 4{,}630 & 3{,}432 & 4{,}774 & 4{,}774 & 4{,}386 \\
BYM-0 & 41.9 & 39.8 & 46.6 & 48.3 & 44.0 & 0.399 & 0.387 & 0.514 & 0.579 & 0.456 & \textbf{4{,}428} & \textbf{3{,}139} & \textbf{4{,}331} & \textbf{4{,}435} & \textbf{4{,}070} \\
BYM-L & 39.5 & \textbf{41.2} & \textbf{48.0} & \textbf{49.4} & 44.6 & 0.399 & 0.400 & 0.527 & 0.593 & 0.472 & 5{,}977 & 3{,}218 & 4{,}358 & \textbf{4{,}435} & 4{,}489 \\
EWMA-S & 41.0 & 38.4 & 37.8 & 39.1 & 39.2 & 0.371 & 0.388 & 0.508 & 0.572 & 0.436 & 5{,}768 & 4{,}707 & 6{,}777 & 6{,}443 & 5{,}892 \\
BayesNF & 39.1 & 38.2 & 41.2 & 47.3 & 41.8 & \textbf{0.409} & \textbf{0.441} & \textbf{0.528} & 0.591 & \textbf{0.495} & 6{,}675 & 4{,}940 & 6{,}445 & 5{,}060 & 5{,}746 \\
TimesFM & 33.6 & 37.8 & 42.6 & 44.3 & 39.8 & 0.339 & 0.337 & 0.407 & 0.462 & 0.388 & 6{,}996 & 4{,}644 & 6{,}336 & 5{,}472 & 5{,}833 \\
LightGBM & 25.9 & 37.8 & 34.5 & 37.4 & 34.2 & 0.377 & 0.386 & 0.475 & 0.528 & 0.431 & 7{,}858 & 5{,}185 & 7{,}744 & 6{,}903 & 6{,}882 \\
Historical & 31.4 & 29.7 & 22.8 & 32.4 & 29.6 & 0.330 & 0.355 & 0.400 & 0.475 & 0.378 & 8{,}268 & 7{,}490 & 10{,}021 & 8{,}294 & 8{,}462 \\
\bottomrule
\end{tabular}
\end{table}

\subsection{Spatial generalization}
\label{app:subsec:spatial}

\paragraph{Motivation.} In the main evaluation, every district contributes training data before its holdout, so the results measure temporal forecasting for monitored districts. WFP's surveys cover priority areas rather than every district (Appendix~\ref{app:subsec:cohort}). The realistic expansion cases are therefore districts in monitored provinces whose surveys are not used for fitting, and newly monitored provinces. We emulate both with 5-fold cross-validation. Leave-one-country-out (LOCO) testing, which models a country without fitted surveys, is further from WFP's deployment setting.

\paragraph{Protocol.} Folds are drawn within each country (seed 20261027) among the 966 districts with training rows (Cameroon 58, Nigeria 576, Yemen 332). The district holdout withholds a random fifth of each country's districts per fold. The province holdout withholds whole provinces (60 eligible provinces, 10 in Cameroon, 28 in Nigeria, and 22 in Yemen). It is the stricter test, because neither the province effect nor same-province neighbors are estimated for held-out districts. Each district is held out exactly once per unit, and each fold holds 187--198 districts and 1{,}072--1{,}125 test rows. Pooling the five folds gives one out-of-sample forecast per test row, scored as in Table~\ref{tab:results}. In warm start, held-out districts contribute nothing to fitting, but their past surveys feed the anchor, level features, and lags at forecast time. In cold start, they contribute no survey data. Their small-area anchor is then the neighborhood level (for the frozen-anchor reference, the country mean of the fit rows, which are the training rows of districts that are not held out). In cold start, their lagged prevalence and displacement share are also replaced by the country mean of the fit rows, and Historical and TimesFM use the country's history. In both modes, covariate standardization and intercept centering use only the fit rows. A held-out district's concentration then comes from the prior, its BYM2 effect from its neighbors and the prior, and, under province holdout, its province effect from the prior. Two traces of held-out surveys remain in cold start. Rows exist only for surveyed district-months, so survey timing is implicit. Province-month gap-filling of covariates can also include held-out displacement shares (district holdout only). Both effects are second order.

\paragraph{Selected configuration.} In Table~\ref{app:tab:spatial}, BYM-N's F1 is 41.4--44.6\%, and its gap to Historical in the same setting is 7.9--9.4M. Historical uses the district's own history in warm start and the country's history in cold start. Against own-history Historical, the cold-start gaps are 7.1 and 8.7M. Historical's global F1 falls to about 16\% in cold start, where it alerts on 0.6\% or fewer of district-months in Cameroon and Nigeria. Nigeria carries most of the gap (7.3--8.3M). In Yemen, cold-start Historical misses fewer people than its warm-start version, so BYM-N's gap there shrinks to 0.10--0.33M. In Cameroon (41 events), province cold start is hardest (F1 27.8\%). Judged by point estimates, BYM-0 misses 26--151 fewer people per 100k than BYM-N in all four settings. In the selected configuration, the covariates therefore do not reduce missed people under spatial holdout. BYM-N keeps a higher F1 ($+0.3$ to $+2.1$pp) and AP ($+0.008$ to $+0.015$) and over-predicts 233--865 fewer people per 100k, the same trade-off as in the temporal holdout. Calibration under spatial holdout is in Appendix~\ref{app:subsec:calibration}.

\begin{table}[!htbp]
\centering
\footnotesize
\setlength{\tabcolsep}{3.4pt}
\caption{Spatial cross-validation of BYM-N in the selected configuration ($\theta{=}15$pp, five folds pooled). The table gives BYM-N's F1 and AP and the gaps of BYM-N and BYM-0, in millions of people missed relative to Historical in the same setting. Each stratum uses its own population base. Historical's global F1 is 31.4\% in warm start, and 16.5\% (province) and 15.9\% (district) in cold start, where it uses the country's history.}
\label{app:tab:spatial}
\begin{tabular}{lrrrrrrrrrrrrr}
\toprule
 & \multicolumn{4}{c}{All countries ($N{=}5{,}278$)} & \multicolumn{3}{c}{Cameroon ($N{=}310$)} & \multicolumn{3}{c}{Nigeria ($N{=}3{,}027$)} & \multicolumn{3}{c}{Yemen ($N{=}1{,}941$)} \\
\cmidrule(lr){2-5}\cmidrule(lr){6-8}\cmidrule(lr){9-11}\cmidrule(lr){12-14}
 & F1\% & AP & Gap & Gap & F1\% & Gap & Gap & F1\% & Gap & Gap & F1\% & Gap & Gap \\
Setting & \multicolumn{3}{c}{BYM-N} & BYM-0 & \multicolumn{2}{c}{BYM-N} & BYM-0 & \multicolumn{2}{c}{BYM-N} & BYM-0 & \multicolumn{2}{c}{BYM-N} & BYM-0 \\
\midrule
Province, warm & 44.3 & 0.428 & 7.9 & 8.1 & 46.3 & 0.38 & 0.28 & 44.2 & 7.44 & 7.53 & 44.2 & 0.22 & 0.38 \\
District, warm & 44.6 & 0.414 & 9.0 & 9.4 & 42.2 & 0.48 & 0.43 & 44.6 & 8.19 & 8.69 & 45.1 & 0.44 & 0.40 \\
Province, cold & 41.4 & 0.352 & 7.9 & 8.0 & 27.8 & 0.64 & 0.48 & 41.5 & 7.27 & 7.36 & 44.1 & 0.10 & 0.24 \\
District, cold & 43.8 & 0.413 & 9.4 & 9.7 & 41.9 & 0.92 & 0.78 & 43.9 & 8.32 & 8.73 & 43.5 & 0.33 & 0.30 \\
\bottomrule
\end{tabular}
\end{table}

\paragraph{Frozen-anchor reference with every comparator.} Table~\ref{app:tab:spatial_frozen} repeats the four settings for the frozen-anchor reference model, with the single-origin TimesFM protocol. Here BayesNF, LightGBM, and TimesFM have no level features. BYM-N and BYM-0 lead nearly every column. In all four spatial settings, BYM-N has the best or tied-best F1 (40.3--42.2\%) and the lowest MP. In this configuration, BYM-N misses significantly fewer people than BYM-0 in all four settings, by 67--213 per 100k (0.2--0.5M people-equivalents). In the temporal holdout, it trails BYM-0 by 58 per 100k. TimesFM on the logit scale is the strongest of the other comparators. It is within 0.5pp of BYM-N on F1 in province cold start (39.8\% vs.\ 40.3\%, Table~\ref{app:tab:spatial_frozen}), but its gap is 5.6--6.7M, against 8.1--9.7M for BYM-N. BayesNF and LightGBM close only 0.7--2.5M of Historical's shortfall. By country, Nigeria (72\% of the events and of the population base) drives the pooled results. In Yemen, BYM-0 misses slightly fewer people than BYM-N in all four settings (by 0.02--0.07M). In Cameroon, the intervals are wide.

\begin{table}[!htbp]
\centering
\footnotesize
\setlength{\tabcolsep}{4pt}
\caption{Spatial holdout of the frozen-anchor reference model with all comparators ($\theta{=}15$pp). TimesFM uses the single-origin protocol, on the probability and the logit scale. BayesNF, LightGBM, and TimesFM have no level features. TimesFM and Historical use each district's own history in the temporal holdout and in warm start, and the country's history in cold start. The gap is the reduction in missed people relative to Historical in the same setting, in millions per average holdout month.}
\label{app:tab:spatial_frozen}
\begin{tabular}{lrrrrrrrrrr}
\toprule
 & \multicolumn{5}{c}{F1\%} & \multicolumn{5}{c}{Gap to Historical (M)} \\
\cmidrule(lr){2-6}\cmidrule(lr){7-11}
Model & Temporal & \apphead{Province}{warm} & \apphead{District}{warm} & \apphead{Province}{cold} & \apphead{District}{cold} & Temporal & \apphead{Province}{warm} & \apphead{District}{warm} & \apphead{Province}{cold} & \apphead{District}{cold} \\
\midrule
BYM-N & 42.0 & 42.2 & 41.9 & 40.3 & 41.2 & 9.5 & 8.1 & 9.3 & 8.1 & 9.7 \\
BYM-0 & 41.9 & 41.7 & 40.9 & 40.3 & 41.1 & 9.7 & 7.7 & 9.1 & 7.6 & 9.3 \\
BayesNF & 34.9 & 34.9 & 33.9 & 33.8 & 35.0 & 1.8 & 1.5 & 1.9 & 1.8 & 1.9 \\
LightGBM & 19.6 & 18.9 & 19.1 & 30.9 & 28.1 & 0.9 & 0.7 & 0.7 & 2.1 & 2.5 \\
TimesFM & 35.5 & 35.5 & 35.5 & 32.5 & 32.1 & 1.0 & 1.0 & 1.0 & 3.1 & 3.2 \\
TimesFM, logit scale & 39.9 & 39.9 & 39.9 & 39.8 & 39.3 & 6.7 & 6.7 & 6.7 & 6.5 & 5.6 \\
Historical & 31.4 & 31.4 & 31.4 & 16.5 & 15.9 & 0 & 0 & 0 & 0 & 0 \\
\bottomrule
\end{tabular}
\end{table}

\paragraph{Adjacency under spatial holdout.} In the temporal holdout, BYM2 adds little over independent district effects (Table~\ref{app:tab:diffs}), but there every district contributes its own surveys. We therefore refitted the frozen-anchor BYM-0 and BYM-N with BYM2 and with independent district effects in the four spatial settings, from one build and on the same folds (Table~\ref{app:tab:adjacency}). The BYM2 refits reproduce Table~\ref{app:tab:spatial_frozen}, BYM-0 exactly and BYM-N within 0.13pp F1 and 39 missed people per 100k. This shows the size of the SVI run-to-run variation. In cold start, a held-out district's effect can come only from its neighbors (BYM2) or from the prior (IID). Adjacency nevertheless changes F1 by at most 0.3pp and PR-AUC by at most 0.006. Its effect on MP ranges from 59 fewer to 30 more people per 100k, of the same order as the seed variation. Under province holdout, only 56\% of evaluated districts border a fitted district, and BYM-0's small warm-start gains (PR-AUC $+0.007$, 38 fewer missed per 100k) come from these border districts. Most of what neighbors carry already enters through the province effect, because 72\% of first-order neighbor pairs among monitored districts lie in the same province. The district effect is also constant over time. It can pass on neighbors' levels but not spatially correlated shocks. The small-area anchor addresses this by passing on neighbors' current levels (Appendix~\ref{sec:app_anchor}).

\begin{table}[!htbp]
\centering
\footnotesize
\setlength{\tabcolsep}{4pt}
\caption{Adjacency under spatial holdout in the frozen-anchor reference model ($\theta{=}15$pp). Each entry is the BYM2 model minus the same model with independent (IID) district effects, with 95\% intervals for F1 and MP. All models are refit from the same build on the same folds, and the held-out forecasts of the five folds are pooled. Negative $\Delta$MP means that BYM2 misses fewer people per 100k. Neighbors is the share of evaluated districts with at least one first-order neighbor among the fitted districts.}
\label{app:tab:adjacency}
\begin{tabular}{llccccc}
\toprule
Setting & Neighbors & $\Delta$F1 (pp) & $\Delta$PR-AUC & $\Delta$AP & $\Delta$MP/100k & $\Delta$EP/100k \\
\midrule
\multicolumn{7}{l}{\textit{Without encoder: BYM-0 minus IID-0}} \\
Temporal holdout & all & 0.0 \appci{$-$0.5, 0.5} & 0.001 & 0.005 & 34 \appci{16, 53} & $-$228 \\
Province, warm & 56\% & 0.1 \appci{$-$0.4, 0.5} & 0.004 & 0.000 & $-$15 \appci{$-$38, 6} & $-$66 \\
District, warm & 99.6\% & 0.2 \appci{$-$0.3, 0.6} & 0.003 & 0.001 & $-$59 \appci{$-$95, $-$32} & 25 \\
Province, cold & 56\% & $-$0.1 \appci{$-$0.4, 0.1} & $-$0.001 & 0.002 & 21 \appci{14, 28} & $-$49 \\
District, cold & 99.6\% & 0.3 \appci{0.1, 0.5} & 0.002 & 0.001 & 30 \appci{19, 39} & $-$94 \\
\midrule
\multicolumn{7}{l}{\textit{With encoder: BYM-N minus IID-N}} \\
Temporal holdout & all & 0.5 \appci{0.2, 0.9} & 0.003 & 0.004 & $-$3 \appci{$-$20, 15} & $-$79 \\
Province, warm & 56\% & 0.1 \appci{$-$0.2, 0.5} & 0.004 & 0.001 & $-$20 \appci{$-$27, $-$13} & 25 \\
District, warm & 99.6\% & 0.3 \appci{$-$0.1, 0.7} & 0.004 & $-$0.002 & $-$24 \appci{$-$32, $-$16} & 50 \\
Province, cold & 56\% & $-$0.1 \appci{$-$0.4, 0.1} & 0.006 & $-$0.001 & $-$40 \appci{$-$48, $-$33} & 64 \\
District, cold & 99.6\% & $-$0.1 \appci{$-$0.4, 0.1} & 0.003 & $-$0.004 & $-$1 \appci{$-$6, 4} & 5 \\
\bottomrule
\end{tabular}
\end{table}

\paragraph{Leave-one-country-out.} We refitted BYM-N and BYM-0 three times, each time on two countries, and forecast the third (Table~\ref{app:tab:loco}). The held-out country's history enters only as input, through its anchor, level features, lags, and the prior center of its country intercept. None of its surveys enter the likelihood. BYM-N's F1 falls from 43.3 to 41.1\% ($-2.2$pp [$-4.3$, $-0.3$]). It misses 922 [684, 1{,}178] more people per 100k (gap to Historical 7.0M [6.0, 8.0]) while over-predicting 2{,}596 fewer. BYM-0's F1 changes by $-1.0$pp [$-3.3$, 1.2], and it misses 1{,}858 more people per 100k. Under transfer, BYM-N and BYM-0 differ by $+0.2$pp [$-2.4$, 2.8] in F1 and $+0.014$ [$-0.003$, 0.032] in AP, and BYM-N misses 734 [539, 923] fewer people per 100k. Transfer differs by country. BYM-N beats BYM-0 in Cameroon and Nigeria but transfers poorly to Yemen (F1 30.7\%, against 47.7\% for BYM-0). One possible reason is that covariate weights learned in Cameroon and Nigeria do not carry over to Yemen. The two models, however, also differ in lags, level features, and the linear skip. Transferred BYM-N's F1 is 10.0pp [7.5, 12.5] above that of transferred BayesNF, which uses the frozen-anchor feature set without level features. Its AP is 0.192 [0.161, 0.223] higher, and it misses 322 fewer people per 100k. BayesNF's AP falls to 0.218 when its neural field over space and time must extrapolate to an unseen country.

\begin{table}[!htbp]
\centering
\footnotesize
\setlength{\tabcolsep}{4pt}
\caption{Leave-one-country-out ($\theta{=}15$pp, 95\% intervals). Each country is forecast by a model fitted on the other two countries, and the held-out country's history is used only as input. $\Delta$ is the transferred forecast minus the matched fit on all three countries, and positive $\Delta$MP means more people missed. BYM-N and BYM-0 use the selected configuration. $^{*}$BayesNF and LightGBM use the frozen-anchor feature set without level features, and their $\Delta$ columns are paired against matched fits without level features.}
\label{app:tab:loco}
\begin{tabular}{llrccc}
\toprule
Model & Held-out stratum & F1\% & $\Delta$F1 (pp) & $\Delta$AP & $\Delta$MP/100k \\
\midrule
BYM-N & All countries & 41.1 & $-$2.2 \appci{$-$4.3, $-$0.3} & 0.011 \appci{$-$0.005, 0.028} & 922 \appci{684, 1{,}178} \\
 & Cameroon & 45.0 & $-$2.1 \appci{$-$14.7, 11.2} & $-$0.059 \appci{$-$0.156, 0.051} & 989 \appci{346, 1{,}899} \\
 & Nigeria & 42.9 & 1.0 \appci{$-$1.1, 2.9} & 0.018 \appci{$-$0.002, 0.039} & 683 \appci{389, 999} \\
 & Yemen & 30.7 & $-$17.0 \appci{$-$23.2, $-$11.4} & $-$0.002 \appci{$-$0.027, 0.022} & 1{,}846 \appci{1{,}536, 2{,}255} \\
\midrule
BYM-0 & All countries & 40.9 & $-$1.0 \appci{$-$3.3, 1.2} & $-$0.002 \appci{$-$0.019, 0.016} & 1{,}858 \appci{1{,}627, 2{,}096} \\
 & Cameroon & 32.1 & $-$14.6 \appci{$-$33.4, 0.6} & $-$0.022 \appci{$-$0.099, 0.064} & 1{,}491 \appci{872, 2{,}371} \\
 & Nigeria & 38.6 & $-$2.9 \appci{$-$5.5, $-$0.3} & 0.018 \appci{0.001, 0.036} & 2{,}486 \appci{2{,}203, 2{,}790} \\
 & Yemen & 47.7 & 5.0 \appci{1.2, 9.0} & 0.006 \appci{$-$0.010, 0.022} & $-$441 \appci{$-$535, $-$349} \\
\midrule
BayesNF$^{*}$ & All countries & 31.1 & $-$3.8 \appci{$-$6.8, $-$0.6} & $-$0.188 \appci{$-$0.217, $-$0.160} & $-$1{,}699 \appci{$-$2{,}004, $-$1{,}368} \\
LightGBM$^{*}$ & All countries & 36.7 & 17.1 \appci{13.6, 20.6} & $-$0.039 \appci{$-$0.064, $-$0.016} & $-$2{,}152 \appci{$-$2{,}404, $-$1{,}898} \\
\bottomrule
\end{tabular}
\end{table}

\subsection{Label noise, sample size, and evaluation design}
\label{app:subsec:robust}
Table~\ref{app:tab:robust} re-scores the existing forecasts, and no model is refit.

\paragraph{Evaluation design.} Among the models of Table~\ref{app:tab:robust}, BYM-N keeps the highest F1, and BayesNF the highest AP, on three subsets. The first is test months 3--6, which avoid the look-ahead overlap of Appendix~\ref{app:subsec:impl} for all but 40 rows that follow survey gaps. The second is rows with an exact three-month horizon and the baseline at the origin month. The third drops the 752 outcomes after December 2025. It leaves 4{,}526 rows (all 3{,}027 in Nigeria, 1{,}294 in Yemen, and 205 in Cameroon). On the filtered cohort with baseline prevalence in $[0.05, 0.95]$ (3{,}510 rows, 852 districts, 432 events, no zero-origin rows), every model's F1 and AP fall. BYM-N keeps the highest F1 (30.4\%), significantly ahead of every model except EWMA-S. BayesNF has the highest AP (0.282, against 0.252 for BYM-N), a significant difference. BYM-0 misses the fewest people (3{,}394 vs.\ 3{,}631 per 100k for BYM-N).

\paragraph{Zero origin shares.} The 1{,}596 rows with a zero origin share (30.2\% of the cohort) hold 492 of the 935 events (52.6\%). Their event rate is 30.8\%, against 12.0\% after a positive origin share. They draw 67.5\% of BYM-N's alerts and 81.6\% of BayesNF's. After a positive origin share (3{,}682 rows), AP falls to 0.23--0.28 for every model. There, LightGBM (0.280) and BayesNF (0.277) rank events better than BYM-N (0.255) and EWMA-S (0.252).

\paragraph{Label noise.} The observed change $\Delta_{dt}=y_{dt}-y_{d,t-3}$ is noisy. Its median sampling standard error is 11.6pp, and 30\% of evaluated rows have a standard error above 15pp. For 488 of the 935 events (52\%), the change is not significantly different from zero (one-sided 5\% test). Binomial sampling noise around an unchanged prevalence would alone generate about 657 events (90\% range 623--693). Skill falls as labels become cleaner. With at least 20 households at both ends of the change, BYM-N's F1 is 33.0\%, against 28.0\% for Historical, 32.6\% for EWMA-S, and 27.5\% for BYM-0. With at least 30 households, EWMA-S (32.4\%) edges BYM-N (32.1\%). With events defined on empirical-Bayes smoothed prevalence (341 events), BYM-N, BYM-0, EWMA-S, and BayesNF cluster at 21.1--23.4\% F1. They stay ahead of Historical (17.3\%), LightGBM (16.8\%), and TimesFM (17.3\%). With soft labels that weight each row by its posterior event probability, the AP of these seven models lies between 0.185 and 0.212.

\begin{table}[!htbp]
\centering
\scriptsize
\setlength{\tabcolsep}{2.8pt}
\caption{Robustness and sensitivity at $\theta{=}15$pp. Existing forecasts are re-scored on subsets and alternative labels, and no model is refit. $n\geq20$ keeps district-months with at least 20 households at both ends of the change. Smoothed events use empirical-Bayes prevalence at both ends, while model alerts still reference the raw origin share.}
\label{app:tab:robust}
\begin{tabular}{lrr|rrrrrrr|rrr}
\toprule
 & & & \multicolumn{7}{c|}{F1\%} & \multicolumn{3}{c}{AP} \\
Rows & $N$ & Events & BYM-N & BYM-0 & EWMA-S & BayesNF & TimesFM & LightGBM & Historical & BYM-N & BayesNF & LightGBM \\
\midrule
All evaluated rows (Table~\ref{tab:results}) & 5{,}278 & 935 & 43.3 & 41.9 & 41.0 & 39.1 & 33.6 & 25.9 & 31.4 & 0.399 & 0.409 & 0.377 \\
\midrule
\multicolumn{13}{l}{\textit{Evaluation design}} \\
Test months 3--6 (almost no look-ahead overlap) & 3{,}446 & 572 & 42.2 & 41.5 & 39.3 & 38.6 & 30.8 & 24.1 & 29.8 & 0.388 & 0.396 & 0.362 \\
Exact horizon, baseline at the origin month & 4{,}463 & 745 & 44.3 & 42.2 & 41.3 & 40.0 & 31.8 & 25.1 & 32.6 & 0.403 & 0.414 & 0.385 \\
Outcomes up to December 2025 & 4{,}526 & 857 & 43.6 & 42.1 & 41.8 & 39.6 & 34.0 & 25.3 & 31.9 & 0.404 & 0.416 & 0.385 \\
Filtered cohort, baseline in $[0.05, 0.95]$ & 3{,}510 & 432 & 30.4 & 26.6 & 29.0 & 21.1 & 12.4 & 10.9 & 23.9 & 0.252 & 0.282 & 0.277 \\
Zero origin share ($y_{d,t-3}{=}0$) & 1{,}596 & 492 & 51.5 & 51.1 & 49.1 & 48.2 & 43.1 & 34.9 & 37.0 & 0.495 & 0.503 & 0.445 \\
Positive origin share & 3{,}682 & 443 & 30.4 & 27.2 & 29.2 & 21.5 & 13.6 & 12.0 & 24.1 & 0.255 & 0.277 & 0.280 \\
\midrule
\multicolumn{13}{l}{\textit{Label noise and sample size}} \\
$n\geq20$ at both ends & 2{,}123 & 223 & 33.0 & 27.5 & 32.6 & 26.3 & 14.2 & 17.1 & 28.0 & 0.254 & 0.263 & 0.256 \\
$n\geq30$ at both ends & 1{,}083 & 108 & 32.1 & 24.0 & 32.4 & 20.5 & 13.1 & 13.5 & 26.6 & 0.238 & 0.238 & 0.237 \\
Events on smoothed prevalence & 5{,}278 & 341 & 22.8 & 23.4 & 22.1 & 21.1 & 17.3 & 16.8 & 17.3 & 0.136 & 0.126 & 0.135 \\
\bottomrule
\end{tabular}
\end{table}

\subsection{Population metrics: posterior mean and over-prediction}
\label{app:subsec:pop}
\begin{figure}[!htbp]
\centering
\includegraphics[width=0.9\linewidth]{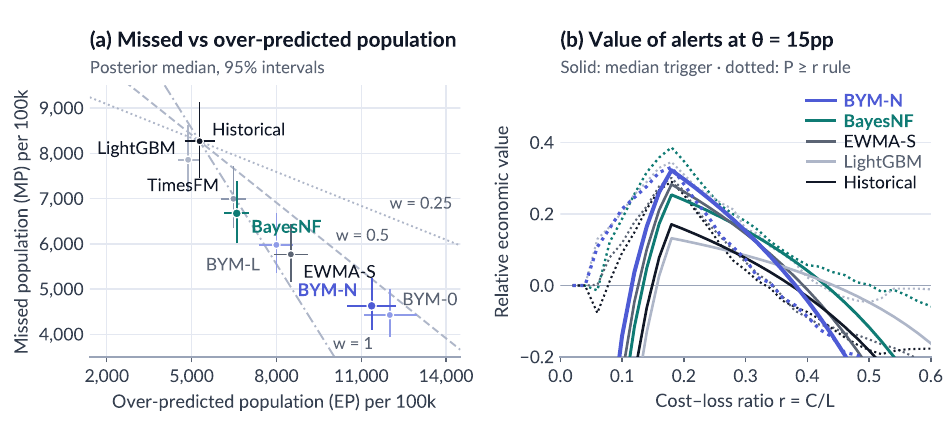}
\caption{(a) Missed (MP) against over-predicted (EP) population per 100k from the posterior median, with 95\% intervals. Grey lines mark the points with the same MP${}+w\,$EP as Historical for $w = 0.25$, 0.5, and 1. Models below a line beat Historical at that weight. (b) Relative economic value of median-trigger alerts (solid) and of probability triggers (dotted) against the cost--loss ratio $r = C/L$. Panel~(b) shows five models; Table~\ref{app:tab:value} lists all eight.}
\label{app:fig:tradeoff}
\end{figure}

MP counts only under-prediction, so a model that forecasts high everywhere scores well on it. Table~\ref{app:tab:pop} therefore reports the over-predicted population (EP) and both point forecasts. With the posterior median, BYM-N misses 9.3M [8.3, 10.5] fewer people than Historical per average holdout month but over-predicts 15.6M [13.9, 17.6] more. With the posterior mean, these are 5.8M [5.1, 6.5] and 11.5M [9.9, 13.4]. The point forecast matters mostly for Historical, whose monthly shares are right-skewed with many zeros (MP 8{,}268 with the median, 6{,}839 with the mean). The medians and means of the BYM models are close. BYM-N's weighted error MP${}+w\,$EP is below Historical's only if $w<0.60$ [0.52, 0.69] with the median (0.50 with the mean). In other words, a missed person must count for at least about 1.7 over-predicted ones (Figure~\ref{app:fig:tradeoff}a).

\paragraph{Noise floor and equity.} MP is scored against noisy survey shares (median target $n{=}18$). Even a forecaster that knew the true prevalence would incur an MP of about 4{,}359--4{,}884 per 100k from Binomial noise alone. This range comes from taking BayesNF's, EWMA-S's, or BYM-N's medians as the true prevalence and simulating outcomes at the realized sample sizes. BYM-N's MP (4{,}630) lies within this range, but it gets there while over-predicting far more than Historical (EP 11{,}365 vs.\ 5{,}284 per 100k) or gJ (7{,}614). MP weights districts by population, and so does twBI. This can favor populous districts. BYM-N's unweighted MP is 5{,}006 per 100k, against 4{,}630 weighted. Its recall is 52.2\% in the most populous quartile of district-months and 44.1\% in the least populous. EWMA-S, which has no population-weighted penalty, shows the reverse (37.8\% vs.\ 43.6\%).

\paragraph{Value of alerts.} Consider a user who pays a cost $C$ to act on an alert and loses $L$ from an unanticipated deterioration. The relative economic value $V(r)$, with $r=C/L$, compares acting on a model's alerts with never acting, always acting, and perfect foresight \citep{richardson2000skill}. $V{=}1$ is perfect, and $V\le 0$ is no better than the better of never or always acting. With median-trigger alerts, BYM-N has the highest value (0.32 at $r\approx0.18$, positive for $r$ from 0.12 to 0.38). It is ahead of EWMA-S (0.28), BayesNF (0.25), TimesFM (0.19), Historical (0.17), and LightGBM (0.13) (Table~\ref{app:tab:value} and Figure~\ref{app:fig:tradeoff}b). Used as probability triggers, which act when the exceedance probability is at least $r$, BayesNF (0.39) and LightGBM (0.35) give more value than BYM-N (0.33). BYM-N's probabilities are too high (Appendix~\ref{app:subsec:calibration}). With the best probability threshold for each $r$, BYM-N reaches 0.38, against 0.39 for BayesNF and LightGBM.

\begin{table}[!htbp]
\centering
\footnotesize
\setlength{\tabcolsep}{4pt}
\caption{Population-weighted errors with the posterior median (as in Table~\ref{tab:results}) and the posterior mean as point forecast ($N{=}5{,}278$, 95\% intervals). MP and EP are the missed and over-predicted population per 100k, and MPSS is relative to Historical.}
\label{app:tab:pop}
\begin{tabular}{lcccccc}
\toprule
 & \multicolumn{2}{c}{MP/100k $\downarrow$} & \multicolumn{2}{c}{MPSS $\uparrow$} & \multicolumn{2}{c}{EP/100k $\downarrow$} \\
\cmidrule(lr){2-3}\cmidrule(lr){4-5}\cmidrule(lr){6-7}
Model & median & mean & median & mean & median & mean \\
\midrule
BYM-N (proposed) & 4{,}630 \appci{4{,}105, 5{,}237} & 4{,}589 \appci{4{,}065, 5{,}191} & 0.440 & 0.329 & 11{,}365 \appci{10{,}500, 12{,}212} & 11{,}472 \appci{10{,}605, 12{,}322} \\
\quad BYM-0 (no covariates) & 4{,}428 \appci{3{,}937, 4{,}993} & 4{,}399 \appci{3{,}909, 4{,}961} & 0.464 & 0.357 & 12{,}009 \appci{11{,}110, 12{,}958} & 12{,}082 \appci{11{,}183, 13{,}031} \\
\quad BYM-L (linear covariates) & 5{,}977 \appci{5{,}356, 6{,}673} & 5{,}937 \appci{5{,}319, 6{,}630} & 0.277 & 0.132 & 7{,}997 \appci{7{,}396, 8{,}585} & 8{,}069 \appci{7{,}467, 8{,}660} \\
\midrule
BayesNF & 6{,}675 \appci{6{,}012, 7{,}388} & 6{,}673 \appci{6{,}010, 7{,}386} & 0.193 & 0.024 & 6{,}596 \appci{6{,}160, 7{,}047} & 6{,}600 \appci{6{,}163, 7{,}051} \\
TimesFM & 6{,}996 \appci{6{,}341, 7{,}713} & 6{,}103 \appci{5{,}494, 6{,}760} & 0.154 & 0.108 & 6{,}480 \appci{6{,}052, 6{,}915} & 7{,}870 \appci{7{,}398, 8{,}357} \\
LightGBM & 7{,}858 \appci{7{,}147, 8{,}617} & 6{,}574 \appci{5{,}932, 7{,}260} & 0.050 & 0.039 & 4{,}877 \appci{4{,}532, 5{,}245} & 6{,}695 \appci{6{,}268, 7{,}141} \\
Historical & 8{,}268 \appci{7{,}455, 9{,}141} & 6{,}839 \appci{6{,}147, 7{,}627} & 0 (ref.) & 0 (ref.) & 5{,}284 \appci{4{,}758, 5{,}833} & 7{,}011 \appci{6{,}453, 7{,}554} \\
\bottomrule
\end{tabular}
\end{table}

\begin{table}[!htbp]
\centering
\footnotesize
\caption{Relative economic value of deterioration alerts at $\theta{=}15$pp \citep{richardson2000skill}. The table gives the maximum value over cost--loss ratios $r=C/L$ and the range of $r$ with positive value. Rules are median-trigger alerts, ``act if the exceedance probability of the observed share is at least $r$'', and the best probability threshold at each $r$ (envelope). The event rate is 0.177.}
\label{app:tab:value}
\begin{tabular}{lccccc}
\toprule
 & \multicolumn{2}{c}{Median trigger} & \multicolumn{2}{c}{$P\geq r$ rule} & Envelope \\
\cmidrule(lr){2-3}\cmidrule(lr){4-5}\cmidrule(lr){6-6}
Model & max $V$ & $V{>}0$ for $r$ in & max $V$ & $V{>}0$ for $r$ in & max $V$ \\
\midrule
BYM-N & \textbf{0.32} & 0.12--0.38 & 0.33 & 0.06--0.34 & 0.38 \\
BYM-0 & 0.30 & 0.12--0.36 & 0.34 & 0.06--0.34 & 0.38 \\
BYM-L & 0.26 & 0.14--0.42 & 0.34 & 0.06--0.42 & 0.36 \\
EWMA-S & 0.28 & 0.14--0.38 & 0.30 & 0.06--0.34 & 0.34 \\
BayesNF & 0.25 & 0.14--0.42 & \textbf{0.39} & 0.08--0.50 & \textbf{0.39} \\
TimesFM & 0.19 & 0.16--0.40 & 0.29 & 0.08--0.36 & 0.32 \\
LightGBM & 0.13 & 0.16--0.44 & 0.35 & 0.06--0.42 & \textbf{0.39} \\
Historical & 0.17 & 0.16--0.36 & 0.29 & 0.08--0.32 & 0.32 \\
\bottomrule
\end{tabular}
\end{table}

\FloatBarrier
\subsection{Alert burden}
\label{app:subsec:alerts}
No single alert-burden cap applies across WFP operations, because acceptable burdens and deterioration thresholds vary by country. Table~\ref{app:tab:alerts} therefore reports every model by country at 5, 10, 15, and 20pp, and Table~\ref{app:tab:alert_rates} gives the alert volume at every threshold from 0 to 20pp. At 15pp, BYM-N flags 23.3\% of district-months (1{,}231 of 5{,}278), with precision 38.1\% and recall 50.2\%. Historical flags 12.8\% (precision 37.4\%, recall 27.1\%). Lowering the threshold to 10pp raises BYM-N's recall to 63.6\% and its alert share to 37.4\%. At 20pp, it flags 14.9\% with recall 39.4\%. By country at 15pp, BYM-N flags 14.2\% of district-months in Cameroon, 31.9\% in Nigeria, and 11.4\% in Yemen, against 5.2\%, 14.5\%, and 11.4\% for Historical. If all 957 districts were forecast every month, BYM-N would raise about 223 [207, 240] alerts a month at 15pp, 85 of them true. Historical would raise about 123 [110, 135], 46 of them true.

\begin{table}[!htbp]
\centering
\scriptsize
\setlength{\tabcolsep}{4.5pt}
\caption{Alert burden of the median trigger by country and threshold $\theta$. Al.\ is the share of district-months with an alert, Pr.\ the precision, and Re.\ the recall, all in \%. The numbers of events at 5, 10, 15, and 20pp are given in parentheses.}
\label{app:tab:alerts}
\begin{tabular}{l*{12}{r}}
\toprule
 & \multicolumn{3}{c}{$\theta{=}5$pp} & \multicolumn{3}{c}{$\theta{=}10$pp} & \multicolumn{3}{c}{$\theta{=}15$pp} & \multicolumn{3}{c}{$\theta{=}20$pp} \\
\cmidrule(lr){2-4}\cmidrule(lr){5-7}\cmidrule(lr){8-10}\cmidrule(lr){11-13}
Model & Al. & Pr. & Re. & Al. & Pr. & Re. & Al. & Pr. & Re. & Al. & Pr. & Re. \\
\midrule
\multicolumn{13}{l}{\textit{All countries ($N{=}5{,}278$, events 1{,}598/1{,}241/935/683)}} \\
BYM-N & 55.8 & 42.4 & 78.0 & 37.4 & 39.9 & 63.6 & 23.3 & 38.1 & 50.2 & 14.9 & 34.1 & 39.4 \\
BYM-0 & 54.8 & 42.9 & 77.7 & 36.5 & 39.6 & 61.5 & 22.8 & 37.2 & 47.9 & 15.3 & 33.7 & 39.7 \\
BYM-L & 46.6 & 44.9 & 69.2 & 26.8 & 44.6 & 50.9 & 15.0 & 43.1 & 36.5 & 8.5 & 40.0 & 26.4 \\
BayesNF & 47.5 & 44.3 & 69.5 & 24.9 & 46.3 & 49.0 & 14.8 & 43.0 & 35.8 & 7.0 & 42.7 & 23.1 \\
TimesFM & 42.8 & 44.3 & 62.6 & 24.4 & 43.4 & 45.1 & 12.5 & 40.5 & 28.7 & 4.9 & 35.8 & 13.5 \\
LightGBM & 30.5 & 51.7 & 52.2 & 17.5 & 49.2 & 36.7 & 7.3 & 44.3 & 18.3 & 1.6 & 51.8 & 6.3 \\
EWMA-S & 50.8 & 42.6 & 71.5 & 30.9 & 42.0 & 55.1 & 19.2 & 39.4 & 42.8 & 10.9 & 36.0 & 30.5 \\
Historical & 32.9 & 47.2 & 51.3 & 20.7 & 43.9 & 38.8 & 12.8 & 37.4 & 27.1 & 6.0 & 38.1 & 17.7 \\
\midrule
\multicolumn{13}{l}{\textit{Cameroon ($N{=}310$, events 91/65/41/28)}} \\
BYM-N & 52.9 & 42.7 & 76.9 & 32.6 & 44.6 & 69.2 & 14.2 & 45.5 & 48.8 & 5.8 & 38.9 & 25.0 \\
BYM-0 & 48.1 & 45.6 & 74.7 & 26.5 & 50.0 & 63.1 & 11.6 & 50.0 & 43.9 & 5.2 & 43.8 & 25.0 \\
BYM-L & 51.0 & 43.7 & 75.8 & 29.7 & 46.7 & 66.2 & 11.9 & 51.4 & 46.3 & 4.5 & 42.9 & 21.4 \\
BayesNF & 43.5 & 45.2 & 67.0 & 21.0 & 50.8 & 50.8 & 4.2 & 61.5 & 19.5 & 2.6 & 50.0 & 14.3 \\
TimesFM & 42.3 & 47.3 & 68.1 & 27.7 & 43.0 & 56.9 & 17.4 & 37.0 & 48.8 & 6.8 & 23.8 & 17.9 \\
LightGBM & 18.1 & 64.3 & 39.6 & 6.1 & 73.7 & 21.5 & 2.3 & 71.4 & 12.2 & 0.6 & 50.0 & 3.6 \\
EWMA-S & 40.0 & 50.0 & 68.1 & 18.4 & 52.6 & 46.2 & 8.7 & 44.4 & 29.3 & 5.2 & 37.5 & 21.4 \\
Historical & 25.2 & 53.8 & 46.2 & 11.9 & 54.1 & 30.8 & 5.2 & 62.5 & 24.4 & 3.5 & 45.5 & 17.9 \\
\midrule
\multicolumn{13}{l}{\textit{Nigeria ($N{=}3{,}027$, events 937/796/671/527)}} \\
BYM-N & 63.5 & 38.3 & 78.5 & 46.3 & 36.9 & 65.1 & 31.9 & 35.5 & 51.1 & 22.3 & 32.5 & 41.6 \\
BYM-0 & 64.1 & 38.8 & 80.4 & 47.5 & 36.2 & 65.3 & 32.9 & 34.7 & 51.6 & 23.3 & 32.2 & 43.1 \\
BYM-L & 51.4 & 40.3 & 66.9 & 31.5 & 40.9 & 49.0 & 19.2 & 41.2 & 35.8 & 11.8 & 38.2 & 25.8 \\
BayesNF & 55.6 & 39.0 & 70.0 & 29.4 & 43.0 & 48.1 & 19.5 & 40.6 & 35.8 & 9.4 & 40.8 & 22.0 \\
TimesFM & 49.1 & 39.0 & 61.8 & 30.2 & 39.9 & 45.9 & 16.2 & 38.3 & 28.0 & 6.0 & 33.5 & 11.6 \\
LightGBM & 30.0 & 47.5 & 46.0 & 20.0 & 45.7 & 34.8 & 8.8 & 41.6 & 16.5 & 1.5 & 50.0 & 4.2 \\
EWMA-S & 54.7 & 38.6 & 68.3 & 35.4 & 39.7 & 53.4 & 24.0 & 38.6 & 41.7 & 15.0 & 34.5 & 29.8 \\
Historical & 31.7 & 42.3 & 43.3 & 21.0 & 41.5 & 33.2 & 14.5 & 35.8 & 23.4 & 6.8 & 38.8 & 15.2 \\
\midrule
\multicolumn{13}{l}{\textit{Yemen ($N{=}1{,}941$, events 570/380/223/128)}} \\
BYM-N & 44.2 & 51.4 & 77.4 & 24.3 & 47.9 & 59.5 & 11.4 & 47.7 & 47.5 & 4.9 & 44.8 & 33.6 \\
BYM-0 & 41.4 & 52.4 & 73.9 & 21.0 & 49.5 & 53.2 & 8.8 & 49.1 & 37.7 & 4.3 & 44.6 & 28.9 \\
BYM-L & 38.5 & 54.9 & 71.9 & 19.2 & 53.5 & 52.4 & 8.9 & 47.7 & 36.8 & 4.1 & 47.5 & 29.7 \\
BayesNF & 35.3 & 57.3 & 68.9 & 18.4 & 53.6 & 50.5 & 9.0 & 49.7 & 39.0 & 4.0 & 48.7 & 29.7 \\
TimesFM & 33.1 & 55.8 & 63.0 & 14.8 & 54.9 & 41.6 & 6.0 & 51.3 & 26.9 & 2.8 & 48.1 & 20.3 \\
LightGBM & 33.4 & 56.5 & 64.4 & 15.4 & 54.8 & 43.2 & 5.8 & 49.1 & 24.7 & 1.9 & 54.1 & 15.6 \\
EWMA-S & 46.3 & 48.9 & 77.2 & 25.8 & 45.7 & 60.3 & 13.5 & 41.1 & 48.4 & 5.5 & 42.5 & 35.2 \\
Historical & 36.1 & 53.1 & 65.3 & 21.7 & 46.7 & 51.8 & 11.4 & 38.7 & 38.6 & 5.2 & 35.6 & 28.1 \\
\bottomrule
\end{tabular}
\end{table}

\begin{table}[!htbp]
\centering
\scriptsize
\setlength{\tabcolsep}{2.6pt}
\caption{Alert volume of the median trigger at every threshold $\theta$ from 0 to 20pp. Each entry is the percentage of the 5{,}278 evaluated district-months with an alert. The last row gives the percentage with an observed change above $\theta$.}
\label{app:tab:alert_rates}
\begin{tabular}{l*{21}{r}}
\toprule
 & \multicolumn{21}{c}{Threshold $\theta$ (pp)} \\
\cmidrule(lr){2-22}
Model & 0 & 1 & 2 & 3 & 4 & 5 & 6 & 7 & 8 & 9 & 10 & 11 & 12 & 13 & 14 & 15 & 16 & 17 & 18 & 19 & 20 \\
\midrule
BYM-N & 70.0 & 67.4 & 64.8 & 62.1 & 59.0 & 55.8 & 51.9 & 48.7 & 44.8 & 40.8 & 37.4 & 34.0 & 30.8 & 28.0 & 25.6 & 23.3 & 21.0 & 19.3 & 17.9 & 16.3 & 14.9 \\
BYM-0 & 71.5 & 68.6 & 65.4 & 61.9 & 58.2 & 54.8 & 51.3 & 47.2 & 43.6 & 39.8 & 36.5 & 33.4 & 29.8 & 27.5 & 25.0 & 22.8 & 20.7 & 19.0 & 17.4 & 16.3 & 15.3 \\
BYM-L & 62.7 & 60.1 & 56.8 & 53.9 & 50.2 & 46.6 & 42.3 & 38.1 & 33.9 & 30.0 & 26.8 & 24.0 & 21.3 & 18.8 & 16.9 & 15.0 & 13.6 & 11.9 & 10.5 & 9.6 & 8.5 \\
BayesNF & 60.1 & 57.5 & 55.0 & 52.5 & 50.1 & 47.5 & 44.8 & 39.6 & 33.9 & 28.8 & 24.9 & 21.7 & 19.4 & 17.5 & 16.0 & 14.8 & 13.5 & 11.9 & 10.0 & 8.5 & 7.0 \\
TimesFM & 59.7 & 56.5 & 53.3 & 49.7 & 46.1 & 42.8 & 39.2 & 35.5 & 31.7 & 27.9 & 24.4 & 21.2 & 18.4 & 16.6 & 14.6 & 12.5 & 10.8 & 9.0 & 7.6 & 6.0 & 4.9 \\
LightGBM & 56.7 & 51.0 & 45.9 & 40.1 & 34.6 & 30.5 & 27.0 & 24.2 & 21.7 & 19.7 & 17.5 & 15.5 & 13.4 & 11.4 & 9.1 & 7.3 & 5.9 & 4.2 & 2.9 & 2.3 & 1.6 \\
EWMA-S & 67.1 & 64.5 & 61.5 & 58.2 & 54.4 & 50.8 & 46.5 & 42.4 & 37.9 & 34.2 & 30.9 & 28.3 & 25.8 & 23.3 & 21.2 & 19.2 & 17.3 & 15.6 & 14.1 & 12.3 & 10.9 \\
Historical & 43.1 & 41.9 & 39.6 & 37.4 & 35.4 & 32.9 & 30.5 & 27.8 & 25.3 & 23.2 & 20.7 & 19.7 & 18.0 & 16.2 & 14.9 & 12.8 & 11.8 & 9.4 & 8.8 & 7.9 & 6.0 \\
\midrule
Events & 38.0 & 36.8 & 35.1 & 33.7 & 32.2 & 30.3 & 28.7 & 27.6 & 26.4 & 24.8 & 23.5 & 22.3 & 21.1 & 19.9 & 18.9 & 17.7 & 16.8 & 15.7 & 15.0 & 14.3 & 12.9 \\
\bottomrule
\end{tabular}
\end{table}

\subsection{Ranking with step-wise average precision and operating-point diagnostics}
\label{app:subsec:ranking}
Trapezoidal PR-AUC from each model's 19 latent quantiles produces many tied scores when the quantiles are narrow. For BYM-N, 64\% of rows receive the clipped minimum probability (0.05) and 15\% the clipped maximum (0.95). Trapezoidal interpolation credits these ties with optimistic area. On the same scores, step-wise AP is 0.323, against a trapezoidal PR-AUC of 0.452. We therefore report the step-wise AP of the exceedance probability of the observed share (Table~\ref{tab:results}). For every model, this probability is linearly interpolated from 19 predictive quantiles of the observed share and clipped to $[0.05, 0.95]$ (Appendix~\ref{sec:app_protocol}): the BYM models and EWMA-S use quantiles of their Beta-Binomial posterior predictive with the realized target $n$, BayesNF uses its network-mean draws plus Binomial$(n,p)$ noise, and the other models use their native quantiles. Among the models of Table~\ref{tab:results}, BayesNF ranks first under AP (0.409), ahead of BYM-N, BYM-L, and BYM-0 (all 0.399). The difference between BYM-N and BayesNF is not significant ($-0.010$ [$-0.025$, 0.005]). BYM-N ranks deteriorations significantly better than TimesFM, Historical, EWMA-S, and LightGBM. Against LightGBM, the two-sided interval includes zero (0.022 [$-0.002$, 0.045]). By country, BayesNF has the highest AP in Cameroon and Nigeria, and BYM-N in Yemen (Table~\ref{app:tab:country}). In the earlier windows, BayesNF has the highest AP in the windows shifted back 6 and 12 months (by 0.002 in the second) and BYM-N in the window shifted back 18 months.

\paragraph{Sensitivity to the realized sample size.} The predictive distribution of the observed share, and hence AP, uses the realized target sample size $n_{d,t+3}$. This size is unknown at the forecast origin and is not used by LightGBM, TimesFM, or Historical. Table~\ref{app:tab:opdiag} therefore recomputes AP with two proxies available at the origin. They are the sample size at the origin (median 17, close to the target median of 18) and the district's median sample size before its test window (median 8). For the BYM models, the approximation behind both proxies reproduces the pipeline AP when given the realized size (0.398 vs.\ 0.399 for BYM-N). With the origin size, AP falls for every model scored with (Beta-)Binomial noise (BYM-N 0.362, BYM-0 0.363, BayesNF 0.373, EWMA-S 0.344), and LightGBM ranks first (0.377). The BYM-N minus BayesNF difference is then $-0.011$ [$-0.026$, 0.004]. The training-median proxy gives the same picture. Part of the AP advantage of the models scored with (Beta-)Binomial noise therefore comes from knowing $n_{d,t+3}$.

\paragraph{Matched alert rate.} The crisis-weighted objective shifts BYM-N's predictive median upward. Its median-trigger alert rate is therefore 23.3\%, against 14.8\% for BayesNF and 7.3\% for LightGBM. Table~\ref{app:tab:opdiag} also compares F1 when every model flags its top 23.3\% of district-months. Ranked by exceedance probability, BayesNF reaches 45.3\% F1, against 43.2\% for BYM-N (BYM-N minus BayesNF $-2.0$pp [$-3.9$, $-0.2$]). LightGBM and BYM-L reach 44.0\% and EWMA-S 41.4\%, and BYM-N leads EWMA-S by $+1.9$pp [0.0, 3.7]. BYM-N's F1 lead in Table~\ref{tab:results} thus reflects a recall-oriented operating point built into its median trigger, rather than better event ranking than BayesNF or LightGBM.

\begin{table}[!htbp]
\centering
\footnotesize
\setlength{\tabcolsep}{4pt}
\caption{Operating-point control and sample-size sensitivity of AP at $\theta{=}15$pp ($N{=}5{,}278$). Matched F1 flags each model's top 23.3\% of rows, which is BYM-N's median-trigger alert rate (achieved rates 23.0--23.3\%). Rows are ranked by the exceedance probability of the observed share ($P$) or by the predicted median change ($\Delta$med). Oracle F1 maximizes F1 over alert rates from 2 to 60\%. P@R50 is the precision at 50\% recall. AP uses the realized target sample size $n_{d,t+3}$, the sample size at the origin ($n_{\mathrm{orig}}$), or the district's median sample size before its test window ($\hat{n}_d$). Models fitted to observed shares do not use $n$.}
\label{app:tab:opdiag}
\begin{tabular}{lrrrrrrrrr}
\toprule
 & & \multicolumn{4}{c}{F1\%} & & \multicolumn{3}{c}{AP} \\
\cmidrule(lr){3-6}\cmidrule(lr){8-10}
Model & Alerts\% & Median trigger & Matched ($P$) & Matched ($\Delta$med) & Oracle & P@R50\% & $n_{d,t+3}$ & $n_{\mathrm{orig}}$ & $\hat{n}_d$ \\
\midrule
BYM-N & 23.3 & 43.3 & 43.2 & 43.3 & 44.6 & 38.1 & 0.399 & 0.362 & 0.350 \\
BYM-0 & 22.8 & 41.9 & 42.3 & 41.9 & 44.4 & 37.4 & 0.399 & 0.363 & 0.350 \\
BYM-L & 15.0 & 39.5 & 44.0 & 43.6 & 44.0 & 39.1 & 0.399 & 0.368 & 0.341 \\
EWMA-S & 19.2 & 41.0 & 41.4 & 42.2 & 42.8 & 34.9 & 0.371 & 0.344 & 0.331 \\
BayesNF & 14.8 & 39.1 & 45.3 & 44.6 & 45.3 & 40.6 & 0.409 & 0.373 & 0.347 \\
LightGBM & 7.3 & 25.9 & 44.0 & 41.4 & 46.2 & 39.0 & 0.377 & 0.377 & 0.377 \\
TimesFM & 12.5 & 33.6 & 41.0 & 41.5 & 42.0 & 35.4 & 0.339 & 0.339 & 0.339 \\
Historical & 12.8 & 31.4 & 39.2 & 37.3 & 40.7 & 32.9 & 0.330 & 0.330 & 0.330 \\
\bottomrule
\end{tabular}
\end{table}

\subsection{Calibration diagnostics}
\label{app:subsec:calibration}
Table~\ref{app:tab:calib} reports the coverage of central intervals of BYM-N's posterior predictive distribution of the observed count $k_{dt}$. Coverage is computed by randomized probability integral transform (PIT), which is exact for counts, and by quantiles of the observed share $k/n$, which users see. The table also reports the PIT Kolmogorov--Smirnov (KS) distance. For the deterioration probability $P(\Delta{>}15\text{pp})$, it reports the expected calibration error (ECE, 10 bins) and the Brier score.

\begin{figure}[!htbp]
\centering
\includegraphics[width=0.857\linewidth]{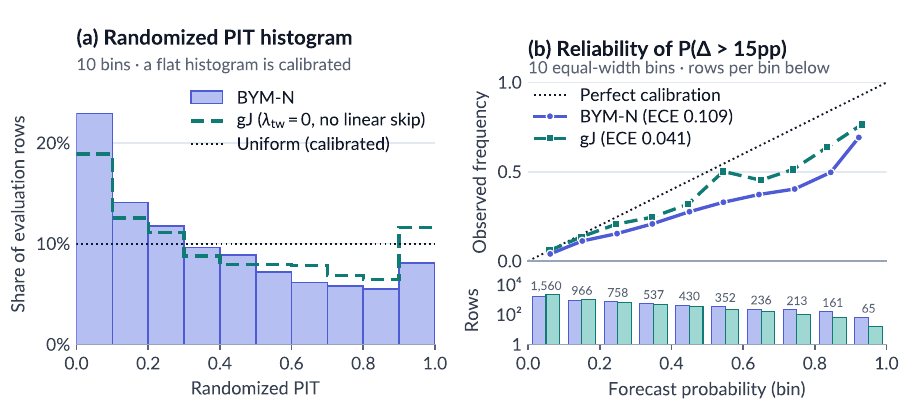}
\caption{Calibration of BYM-N on the evaluation cohort. (a) Randomized PIT histogram in 10 bins. Bars show BYM-N, the dashed line candidate gJ ($\lambda_{\mathrm{tw}}{=}0$, no linear skip), and the dotted line the uniform distribution. (b) Reliability of $P(\Delta{>}15\text{pp})$ in 10 equal-width bins, with the number of rows per bin below (printed counts are for BYM-N).}
\label{app:fig:calib}
\end{figure}

Nominal 90\% intervals cover 80.4\% of outcomes by randomized PIT and 88.7\% by quantiles of the observed share. The lowest PIT decile holds 22.9\% of outcomes (18.9\% for gJ), so observed counts fall below the predictive distribution too often (Figure~\ref{app:fig:calib}a). The deterioration probabilities are too high on average (0.29, against an event rate of 0.18). In every probability bin, the observed event frequency lies below the mean forecast, for example 0.330 against 0.545 in the 0.5--0.6 bin (Figure~\ref{app:fig:calib}b). The ECE of the probability that prevalence reaches the 20\% crisis threshold, $P(y{\ge}0.20)$, is 0.135.

twBI is the most likely main source of this upward bias, because it penalizes under-prediction near the threshold but not over-prediction. Without it (gJ, which also lacks the linear skip), ECE falls from 0.109 to 0.041 and the mean probability to 0.22, while F1 and MP worsen (Table~\ref{app:tab:selection}). The upward shift is not the only cause of under-coverage, because gJ's 90\% PIT coverage is still 80.9\%. The latent prevalence $\mu$ adds little predictive spread at fixed dispersion. Its median 90\% width is 0.08, against 0.40 for the observed share, so doubling the width of $\mu$ widens predictive intervals by only about 6\%. The remaining under-coverage may come from the tightening of $\kappa_{dt}$ near $c^{*}$, the plug-in small-area anchor, the lack of a temporal innovation, and SVI error in the dispersion parameters $(\kappa_d, \sigma_\kappa, \delta_\kappa)$ \citep{yao2018yes}. Checking this with Hamiltonian Monte Carlo (HMC) is future work. The SVI solution is stable across inference seeds (Appendix~\ref{app:subsec:seeds}).

\paragraph{Spatial holdout.} Under spatial holdout, 90\% PIT coverage is 79.7--83.3\% (88.3--91.4\% by quantiles of the observed share), and ECE is 0.099--0.135, close to the main test (Table~\ref{app:tab:calib}). In every setting, Nigeria has the lowest coverage (90\% PIT coverage of about 72--76\%), and Cameroon and Yemen the highest (about 82--94\%).

\paragraph{Recalibration.} For each model, we fitted an isotonic map from the exceedance probability to the observed event on the earlier window shifted back six months. Validation rows whose target coincides with a test target were removed. We then applied the map unchanged to the test window (Table~\ref{app:tab:isocal}). For BYM-N, it lowers the mean probability from 0.29 to 0.16, ECE from 0.109 to 0.026, and the Brier score from 0.148 to 0.128. The cost is a small loss in AP (0.399 to 0.384), because the monotone map creates ties. The value of probability triggers rises from 0.33 to 0.36. After recalibration, every model's ECE lies between 0.025 and 0.064, and BYM-0 and BayesNF tie for the highest probability-trigger value (0.38). Until recalibrated, BYM-N's probabilities should be read as risk rankings.

\begin{table}[!htbp]
\centering
\footnotesize
\setlength{\tabcolsep}{3.5pt}
\caption{Calibration of BYM-N's posterior predictive in the main test and under spatial holdout (pooled folds). PIT coverage is the randomized-PIT coverage of central intervals, and share coverage the 90\% coverage by quantiles of the observed share. Mean $P$, ECE, and Brier refer to $P(\Delta{>}15\text{pp})$, whose event rate is 0.177. KS is the PIT Kolmogorov--Smirnov distance. Intervals use 500 resamples. Deterioration probabilities are interpolated from 19 predictive quantiles of the observed share and clipped to $[0.05, 0.95]$; setting clipped values to 0 or 1 changes BYM-N's mean $P$ by at most 0.009 and ECE by at most 0.004. $^{\dagger}$Isotonic map fitted on the earlier window shifted back six months. $^{\ddagger}$Candidate gJ ($\lambda_{\mathrm{tw}}{=}0$, no linear skip).}
\label{app:tab:calib}
\begin{tabular}{lcccccc}
\toprule
 & PIT coverage 50/80/90 (\%) & Share coverage 90 (\%) & Mean $P$ & ECE & Brier & KS \\
\midrule
Main test & 40.0 / 69.0 / 80.4 & 88.7 & 0.286 [0.277, 0.296] & 0.109 [0.095, 0.121] & 0.148 & 0.188 \\
Main test, gJ ($\lambda_{\mathrm{tw}}{=}0$)$^{\ddagger}$ & 41.2 / 69.5 / 80.9 & 88.6 & 0.218 & 0.041 & 0.130 & 0.126 \\
Main test, recalibrated$^{\dagger}$ & -- & -- & 0.162 & 0.026 & 0.128 & -- \\
\midrule
Province, warm & 44.0 / 72.5 / 83.3 & 91.4 & 0.276 [0.269, 0.283] & 0.099 [0.088, 0.110] & 0.137 & 0.154 \\
District, warm & 41.9 / 70.1 / 81.6 & 90.1 & 0.296 [0.287, 0.305] & 0.119 [0.107, 0.130] & 0.147 & 0.196 \\
Province, cold & 40.8 / 68.0 / 79.7 & 88.3 & 0.312 [0.303, 0.322] & 0.135 [0.122, 0.149] & 0.164 & 0.170 \\
District, cold & 41.9 / 69.9 / 81.6 & 89.7 & 0.304 [0.294, 0.314] & 0.126 [0.114, 0.139] & 0.151 & 0.186 \\
\bottomrule
\end{tabular}
\end{table}

\begin{table}[!htbp]
\centering
\footnotesize
\setlength{\tabcolsep}{4pt}
\caption{Out-of-sample isotonic recalibration of the deterioration probability $P(\Delta{>}15\text{pp})$ of the observed share. The map is fitted on the earlier window shifted back six months and applied unchanged to the test rows (event rate 0.177). Value is the maximum relative economic value of the rule ``act if $P\geq r$''.}
\label{app:tab:isocal}
\begin{tabular}{lcccccccccc}
\toprule
 & \multicolumn{2}{c}{Mean $P$} & \multicolumn{2}{c}{ECE} & \multicolumn{2}{c}{Brier} & \multicolumn{2}{c}{AP} & \multicolumn{2}{c}{Value} \\
\cmidrule(lr){2-3}\cmidrule(lr){4-5}\cmidrule(lr){6-7}\cmidrule(lr){8-9}\cmidrule(lr){10-11}
Model & raw & recal. & raw & recal. & raw & recal. & raw & recal. & raw & recal. \\
\midrule
BYM-N & 0.286 & 0.162 & 0.109 & 0.026 & 0.148 & 0.128 & 0.399 & 0.384 & 0.33 & 0.36 \\
BYM-0 & 0.285 & 0.152 & 0.107 & 0.031 & 0.149 & 0.128 & 0.399 & 0.384 & 0.34 & 0.38 \\
BYM-L & 0.221 & 0.113 & 0.046 & 0.064 & 0.133 & 0.132 & 0.399 & 0.382 & 0.34 & 0.35 \\
EWMA-S & 0.261 & 0.176 & 0.090 & 0.025 & 0.147 & 0.131 & 0.371 & 0.360 & 0.30 & 0.33 \\
BayesNF & 0.200 & 0.158 & 0.035 & 0.030 & 0.129 & 0.127 & 0.409 & 0.400 & 0.39 & 0.38 \\
TimesFM & 0.236 & 0.141 & 0.075 & 0.036 & 0.144 & 0.135 & 0.339 & 0.326 & 0.29 & 0.31 \\
LightGBM & 0.209 & 0.149 & 0.032 & 0.032 & 0.130 & 0.131 & 0.377 & 0.362 & 0.35 & 0.37 \\
Historical & 0.236 & 0.192 & 0.073 & 0.030 & 0.146 & 0.137 & 0.330 & 0.319 & 0.29 & 0.29 \\
\bottomrule
\end{tabular}
\end{table}

\subsection{Results by country}
\label{app:subsec:country}
Table~\ref{app:tab:country} gives all metrics by country. In every country, BYM-N has a higher F1 than every comparator and baseline. In Cameroon and Yemen, it has the lowest MP of the models in Table~\ref{app:tab:country}. BYM-0 misses significantly fewer people than BYM-N in Nigeria. BayesNF has the highest AP in Cameroon and Nigeria, and BYM-N in Yemen. Under the one-sided rule, BYM-N's F1 gain over EWMA-S is significant in Cameroon ($+11.8$pp [$-0.7$, 23.2], bootstrap win share 0.968), but not in Nigeria (win share 0.945) or Yemen (win share 0.946).

\paragraph{TimesFM in Cameroon.} We also ran TimesFM, with level features, under the single-origin protocol, which forecasts all six test rows of a district from its last training origin. This run has the lowest MP in Cameroon (775 per 100k, MPSS 0.80). It gets there only by alerting on 52\% of Cameroon's district-months. Its EP is 15{,}739 per 100k, against 7{,}482 for BYM-N, and its AP is 0.262. Forecast from each origin, as in Table~\ref{tab:results}, TimesFM misses 2{,}713 people per 100k in Cameroon (MPSS 0.30). BYM-N (1{,}916, MPSS 0.50) misses 797 [316, 1{,}394] fewer. Cameroon has only 310 test rows with 41 events, and its median evaluated survey has 11 households (18 overall), so its intervals are wide. There, BYM-N's F1 gain over per-origin TimesFM ($+5.0$pp [$-8.9$, 17.8]) is not significant.

\begin{table}[!htbp]
\centering
\footnotesize
\setlength{\tabcolsep}{3.5pt}
\caption{Results by country at $\theta{=}15$pp. MP is per 100k with the posterior median, and MPSS is relative to the country's Historical baseline. Best value per country in \textbf{bold}.}
\label{app:tab:country}
\begin{tabular}{l*{12}{r}}
\toprule
 & \multicolumn{4}{c}{Cameroon ($N{=}310$, 41 events)} & \multicolumn{4}{c}{Nigeria ($N{=}3{,}027$, 671 events)} & \multicolumn{4}{c}{Yemen ($N{=}1{,}941$, 223 events)} \\
\cmidrule(lr){2-5}\cmidrule(lr){6-9}\cmidrule(lr){10-13}
Model & F1\% & AP & MP & MPSS & F1\% & AP & MP & MPSS & F1\% & AP & MP & MPSS \\
\midrule
BYM-N & 47.1 & 0.549 & \textbf{1{,}916} & \textbf{0.50} & \textbf{41.9} & 0.395 & 5{,}819 & 0.44 & \textbf{47.6} & \textbf{0.440} & \textbf{1{,}692} & \textbf{0.42} \\
BYM-0 & 46.8 & 0.562 & 2{,}072 & 0.46 & 41.5 & 0.401 & \textbf{5{,}462} & \textbf{0.47} & 42.6 & 0.419 & 1{,}868 & 0.36 \\
BYM-L & \textbf{48.7} & 0.555 & 2{,}103 & 0.46 & 38.3 & 0.395 & 7{,}592 & 0.27 & 41.5 & 0.428 & 2{,}116 & 0.27 \\
\midrule
BayesNF & 29.6 & \textbf{0.584} & 3{,}048 & 0.21 & 38.0 & \textbf{0.404} & 8{,}281 & 0.20 & 43.7 & 0.431 & 2{,}676 & 0.08 \\
TimesFM & 42.1 & 0.379 & 2{,}713 & 0.30 & 32.4 & 0.346 & 8{,}746 & 0.15 & 35.3 & 0.371 & 2{,}872 & 0.02 \\
LightGBM & 20.8 & 0.483 & 4{,}198 & $-$0.09 & 23.7 & 0.374 & 9{,}716 & 0.06 & 32.8 & 0.377 & 2{,}861 & 0.02 \\
\midrule
EWMA-S & 35.3 & 0.529 & 2{,}872 & 0.26 & 40.1 & 0.372 & 7{,}215 & 0.30 & 44.4 & 0.403 & 1{,}907 & 0.35 \\
Historical & 35.1 & 0.451 & 3{,}864 & 0 (ref.) & 28.3 & 0.337 & 10{,}340 & 0 (ref.) & 38.7 & 0.350 & 2{,}917 & 0 (ref.) \\
\bottomrule
\end{tabular}
\end{table}

\subsection{Admin-2 hotspots, signals from sparse surveys, and stable rankings}
\label{app:subsec:hotspots}
\begin{figure}[!htbp]
\centering
\includegraphics[width=\linewidth]{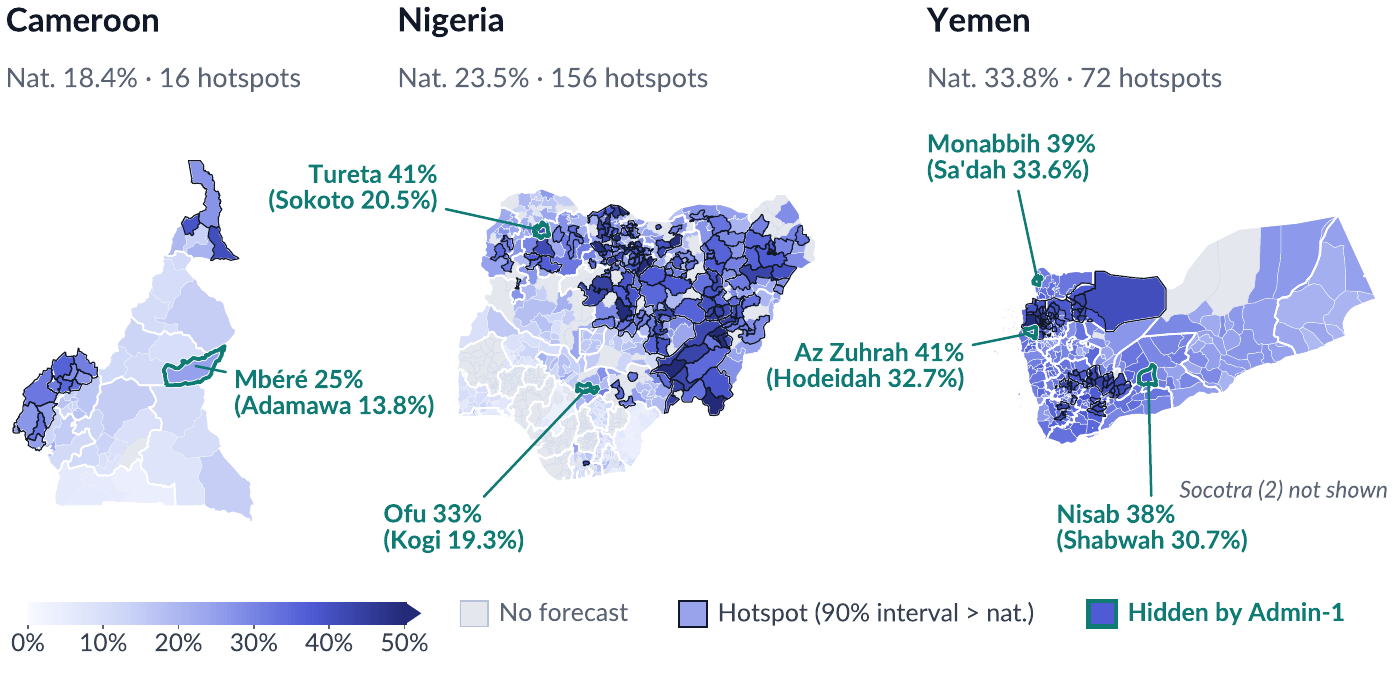}
\caption{Out-of-sample BYM-N forecasts of crisis prevalence by Admin-2 district for November 2025. Outlined districts are hotspots, whose 90\% forecast interval lies above the country's population-weighted national level (Nat.). Green outlines mark hotspots whose region (Admin-1) averages below the national level. Labels give the district forecast and, in parentheses, the regional average. Grey districts have no forecast that month, and Socotra (two districts) is not shown.}
\label{app:fig:hotspots}
\end{figure}

\begin{figure}[!htbp]
\centering
\includegraphics[width=\linewidth]{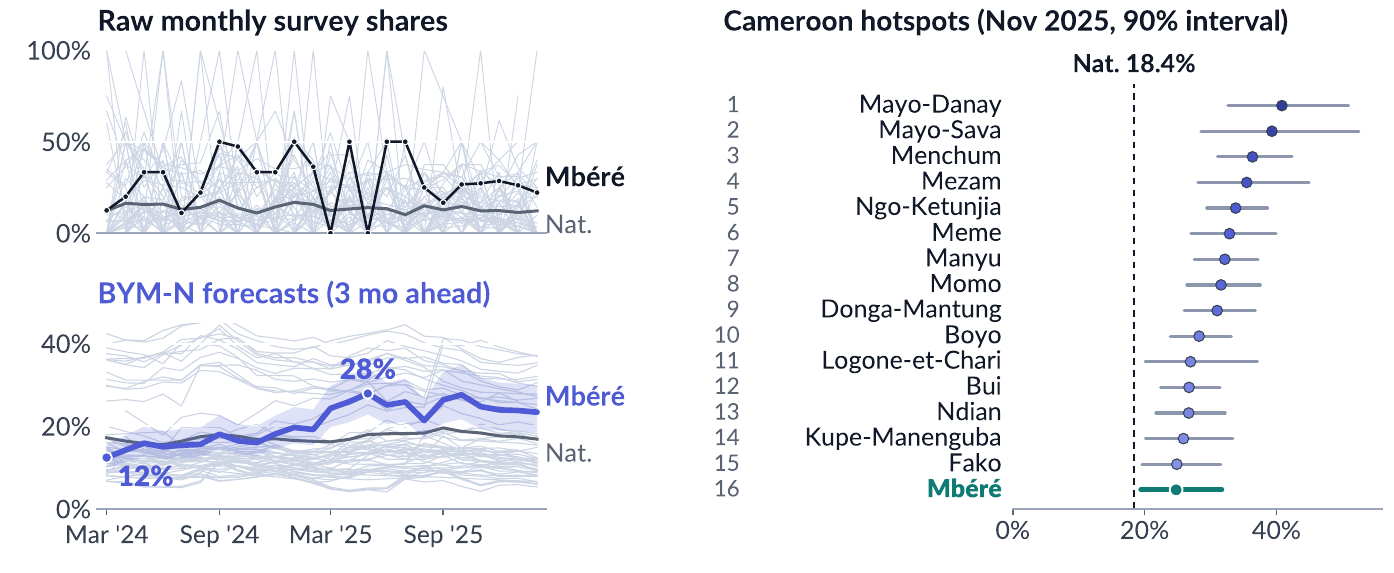}
\caption{Left: monthly survey shares (top) and three-month-ahead BYM-N forecasts with 90\% intervals (bottom) for Mb\'er\'e, Cameroon, against all Cameroonian districts (grey) and the population-weighted national mean of survey shares (top) or forecasts (bottom). Right: Cameroon's hotspots in November 2025, ranked by forecast, with 90\% intervals and the national level.}
\label{app:fig:signal}
\end{figure}

Figures~\ref{app:fig:hotspots} and~\ref{app:fig:signal} show what district-level forecasts add for analysts. They use out-of-sample BYM-N forecasts from the test window and the three earlier windows (Appendix~\ref{app:subsec:rolling}), each made by a model fitted on data before its window. Where windows overlap, we keep the later window's forecast.

\textbf{Hotspots hidden by region averages.} November 2025 is a test month in all three countries. For that month, we take each country's national level as the population-weighted mean of its district forecasts (Cameroon 18.4\%, Nigeria 23.5\%, Yemen 33.8\%). A district is a hotspot when the whole 90\% posterior interval of its latent forecast prevalence $\mu$ (not the noisier observed survey share) lies above the national level. This gives 16 hotspots in Cameroon (of 56 districts with a forecast that month), 156 in Nigeria (of 497), and 72 in Yemen (of 325). Six of these hotspots lie in regions whose average forecast is below the national level, so a regional summary would hide them. They are Mb\'er\'e in Cameroon (25\%, against 13.8\% for Adamawa region), Tureta (41\%, Sokoto 20.5\%) and Ofu (33\%, Kogi 19.3\%) in Nigeria, and Az Zuhrah (41\%, Hodeidah 32.7\%), Monabbih (39\%, Sa'dah 33.6\%, just below the 33.8\% national mean), and Nisab (38\%, Shabwah 30.7\%) in Yemen.

\textbf{Signals from sparse surveys.} Mb\'er\'e's monthly surveys reach a median of 9 households. Between March 2024 and February 2026, its raw crisis share swings between 0 and 50\%, with a median month-to-month jump of 11.1pp (Figure~\ref{app:fig:signal}, top left). Its BYM-N forecast moves by a median of 1.6pp a month and rises from 12\% to a peak of 28\% (bottom left), while realized late-2025/early-2026 raw survey shares also dip near the national mean amid small-sample noise. In November 2025, Mb\'er\'e ranks 16th among Cameroon's 16 hotspots, and its interval still lies above the national level (right).

\textbf{Stable rankings.} District rankings by forecast change little from month to month. The median Spearman correlation between consecutive months, over the districts observed in both (month pairs with at least 15 districts in common), is 0.98 in Cameroon, 0.99 in Nigeria, and 0.98 in Yemen, against 0.35, 0.26, and 0.27 for the raw survey shares. Stability alone does not show accuracy, because a constant forecast would also be stable. Together with the detection results, it indicates that the forecasts smooth out much of the sampling noise of small surveys while still tracking deteriorations such as Mb\'er\'e's rise.

\FloatBarrier
\section{Ethical Considerations and Safeguards}
\label{sec:app_ethics}

This work reports retrospective backtests on WFP survey data. BYM-N is not deployed. It was developed with WFP, which will review all results and evaluate the model before any deployment.

\subsection{Data bias and selection effects}
\label{app:subsec:bias}
Phone surveys exclude households without phones. In national phone surveys in sub-Saharan Africa, including Nigeria, phone access is uneven and respondents differ systematically from the general population \citep{brubaker2021representativeness}. Households without phones are likely to be poorer and more food insecure, so the households most likely to be in crisis may be the least likely to be sampled. Phone-survey prevalence can also differ markedly from representative face-to-face benchmarks \citep{ishida2025real}. Our target is therefore crisis prevalence as measured by the phone surveys, a biased proxy, and the forecasts inherit this bias. A model that forecasts the measured series well can still understate need where coverage is poor, and so under-alert in the hardest-hit communities. Three mitigations are possible. Outputs can flag districts with small or skewed samples. Phone-based estimates can be calibrated against face-to-face benchmarks, for example by multilevel regression and post-stratification. Satellite indicators such as VCI, night-time lights, and land surface temperature can triangulate outputs where survey coverage is low. Appendix~\ref{app:subsec:cohort} describes which districts are monitored.

\subsection{Population weighting, equity, and feedback}
\label{app:subsec:equity}
MP weights districts by population, and so does twBI. This can favor populous districts over sparsely populated ones. These are often rural or pastoralist areas, where food insecurity and survey sparsity can be severe. BYM-N's recall at 15pp is 52.2\% in the most populous quartile of district-months and 44.1\% in the least populous (Appendix~\ref{app:subsec:pop}), whereas EWMA-S shows the reverse (37.8\% vs.\ 43.6\%). This pattern is consistent with, but does not establish, an effect of the weighting. Deployment should therefore audit unweighted district-level recall. Early warning also creates feedback loops. When an alert triggers effective assistance that prevents a crisis, the averted crisis looks like a false alarm. It can then bias retraining unless interventions are recorded. Finally, BYM-N transferred poorly to Yemen when Yemen was left out of fitting (F1 30.7\%, against 47.7\% for BYM-0, Appendix~\ref{app:subsec:spatial}). New regions therefore need local validation.

\subsection{False negatives}
\label{app:subsec:fn}
Missed deteriorations are the most consequential error, because they delay assistance. At 15pp, BYM-N detects 469 of the 935 events and misses 466. Its false-negative rate of 49.8\% is the lowest among the models of Table~\ref{tab:results}. Its F1 of 43.3\% and AP of 0.399 reflect how hard it is to anticipate rare spikes from small surveys (a median of 10 households per district-month in the analysed panel). Lowering the threshold to 10pp raises recall to 63.6\%, at the cost of precision, with 37.4\% of district-months flagged (Table~\ref{app:tab:alerts}).

\subsection{False positives}
\label{app:subsec:fp}
False alarms divert scarce resources and can erode trust in the early warning system. At 15pp, BYM-N raises 762 false alarms, 1.6 times its 469 true alerts. It also over-predicts on average (EP 11{,}365 vs.\ 5{,}284 per 100k for Historical). Analysts can raise the threshold where resources are tight. A high exceedance probability should trigger investigation, not automatic deployment of resources.

\subsection{Deployment safeguards}
\label{app:subsec:safeguards}
BYM-N is a decision-support tool, not an allocation system. Food security analysts will review all outputs before decisions are made. They can override the outputs and will cross-check them with other sources, so no forecast alone can remove an area from assistance. Performance will be monitored for degradation. No forecast will inform the release of funds before a prospective shadow period has been completed and reported (Sec.~\ref{subsec:deployment}). In that period, forecasts run alongside existing early warning signals without triggering decisions.

\subsection{Dual use and privacy}
\label{app:subsec:dualuse}
Forecasts of food crisis locations could be misused, for example to divert aid or to exert control over affected communities. Outputs will be shared only within secure operational systems and with authorized partners, and they will not be public. As Admin-2 aggregates of anonymized, consented surveys, they give little granularity for targeting individuals. Similar information is largely available in public reports of the Integrated Food Security Phase Classification (IPC) and the Cadre Harmonis\'e, at a lower temporal resolution. Appendix~\ref{app:subsec:surveys} describes consent and data governance.

\section{Reproducibility}
\label{sec:app_repro}

\paragraph{Code.} The code, configurations, hyperparameters, and evaluation scripts for all models are available from the authors. Data preparation aggregates the household records into Admin-2--month counts and displacement shares. It then joins and gap-fills the covariates, forms the origins, targets, and split, and builds the adjacency graph. The model code implements the BYM family in NumPyro and wraps the comparators. One configuration file per run fixes every setting and seed. One evaluation script scores all models on the same cohort, with bootstrap intervals.

{\raggedright
\paragraph{Configurations.} The selected BYM-N sets \texttt{ewma\_anchor\_mode=sae}, \texttt{ewma\_halflife=2}, \texttt{sae\_k=0} (fit $k_{\mathrm{sae}}$), \texttt{level\_features=true}, \texttt{neural\_linear\_levels=true}, and \texttt{crisis\_alpha=5}. BYM-0 uses the same anchor settings with \texttt{level\_features=false} and no encoder or covariates; BYM-L uses the same anchor settings with \texttt{level\_features=true}, \texttt{neural\_linear\_levels=false}, and an R2D2-M2 linear predictor on all 36 inputs. Frozen-anchor BYM-N uses the frozen own anchor with half-life 6 and no level features. BayesNF, LightGBM, and TimesFM set \texttt{level\_features=true} with \texttt{ewma\_halflife=6}. TimesFM also sets \texttt{timesfm\_rolling=true} and \texttt{timesfm\_logit=true}. Canonical runs use inference seed 42. The bootstrap seed is 20261026, and the spatial folds use seed 20261027.\par}

\paragraph{Compute.} Runs used CPU-only machines with 16 vCPUs and 64\,GiB of RAM. A full test-window BYM-N fit took 34--61 min (48 min for the selected configuration), and a BYM-0 or BYM-L fit 8--35 min.

\paragraph{Data.} The WFP surveys are available on reasonable request, subject to WFP approval. All covariates are public except the survey-derived IDP share. Subject to WFP approval, we will release an aggregated Admin-2--month input table (counts, covariates including aggregated IDP share, pre-July-2022 history needed for EWMA anchors and lags, and adjacency graph) from which every model can be refit without household records.

\FloatBarrier

\end{document}